\documentclass{article}

\usepackage{microtype}
\usepackage{graphicx}
\usepackage{subcaption}
\usepackage{booktabs}
\usepackage{array}
\usepackage{multirow}
\usepackage{colortbl}
\usepackage{float}
\usepackage{hyperref}

\usepackage[preprint]{icml2026}
\ifdefined\ispreprint
  \hypersetup{pdfsubject={Preprint}}
\fi

\makeatletter
\renewcommand{\ICML@preprint}{\textit{Preprint.}}
\makeatother

\renewcommand{\algorithmiccomment}[1]{\hfill{\footnotesize$\triangleright$~\textit{#1}}}

\usepackage{amsmath}
\usepackage{amssymb}
\usepackage{mathtools}
\usepackage{amsthm}
\usepackage[nameinlink]{cleveref}

\crefname{figure}{Figure}{Figures}
\Crefname{figure}{Figure}{Figures}
\crefname{table}{Table}{Tables}
\Crefname{table}{Table}{Tables}
\crefname{algorithm}{Algorithm}{Algorithms}
\Crefname{algorithm}{Algorithm}{Algorithms}
\crefname{equation}{Equation}{Equations}
\Crefname{equation}{Equation}{Equations}
\crefname{section}{Section}{Sections}
\Crefname{section}{Section}{Sections}
\crefname{subsection}{Section}{Sections}
\Crefname{subsection}{Section}{Sections}
\crefname{subsubsection}{Section}{Sections}
\Crefname{subsubsection}{Section}{Sections}
\crefname{appendix}{Appendix}{Appendices}
\Crefname{appendix}{Appendix}{Appendices}
\crefname{subappendix}{Appendix}{Appendices}
\Crefname{subappendix}{Appendix}{Appendices}
\crefname{subsubappendix}{Appendix}{Appendices}
\Crefname{subsubappendix}{Appendix}{Appendices}

\graphicspath{{figures/}}

\newcommand{\methodname}{2DSD}
\newcommand{\tbd}[1]{\textcolor{red}{[TBD: #1]}}

\theoremstyle{plain}

\theoremstyle{definition}

\theoremstyle{remark}

\icmltitlerunning{\methodname: Two-Dimensional Speculative Decoding for Looped Language Models}

\begin{document}

\twocolumn[
  \icmltitle{\methodname: Two-Dimensional Speculative Decoding for Looped Language Models}

  \icmlsetsymbol{equalcontribution}{*}
  \icmlsetsymbol{equaladvising}{\ensuremath{\dagger}}
  \begin{icmlauthorlist}
    \renewcommand{\,}{\kern0.8pt}
    \icmlauthor{Minseo Kim}{equalcontribution,berkeley}
    \icmlauthor{Arnav Chavan}{equalcontribution,berkeley}
    \icmlauthor{Minhyuk Seo}{berkeley}
    \icmlauthor{Yuezhou Hu}{berkeley}
    \icmlauthor{Minjae Lee}{furiosa}
    \icmlauthor{Wonjun Kang}{furiosa}
    \icmlauthor{Michael W. Mahoney}{berkeley,icsi,lbnl}
    \icmlauthor{Kurt Keutzer}{berkeley}
    \icmlauthor{Coleman Hooper}{equaladvising,berkeley}
    \icmlauthor{Amir Gholami}{equaladvising,berkeley,icsi}
  \end{icmlauthorlist}
  \icmlaffiliation{berkeley}{University of California, Berkeley\hspace{0.5em}}
  \icmlaffiliation{furiosa}{FuriosaAI\hspace{0.5em}}
  \icmlaffiliation{icsi}{ICSI\hspace{0.5em}}
  \icmlaffiliation{lbnl}{LBNL}
  \icmlcorrespondingauthor{Minseo Kim}{minseo.kim@berkeley.edu}
  \icmlkeywords{Looped Language Models, Speculative Decoding, KV Cache Sharing, Efficient Inference}

  \vskip 0.3in
]

\printAffiliationsAndNotice{%
  \textsuperscript{*}Equal contribution.
  \textsuperscript{\ensuremath{\dagger}}Equal advising. }

\begin{abstract}
Looped language models (LMs) increase effective depth without increasing parameter count, but decoding latency and KV cache memory scale linearly with the number of loops.
Speculative decoding (SD) can reduce decoding latency by cheaply drafting multiple tokens and verifying them in parallel.
In looped LMs, recurrent depth provides an additional axis for speculation.
We exploit both the token and depth axes with \textbf{\methodname{}}, a practical and scalable SD framework for looped LMs.
It combines block drafting guided by early-loop predictions and overlapping loop execution, preserving the model's greedy outputs and sampling distribution.
To further improve throughput and reduce memory footprint, we integrate last-loop KV cache sharing and apply lightweight adaptation where needed to maintain model quality.
Across different looped LMs, \methodname{} achieves geometric mean speedups of up to $9.0\times$ for greedy decoding and $6.7\times$ for sampling over standard autoregressive decoding.
\methodname{} sustains speculation gains at long context lengths, across drafter architectures and hardware platforms, and at loop counts unseen during drafter training.
% Overall, \methodname{} solves two critical issues in looped LMs (KV cache memory and low throughput) and makes effective-depth scaling at a fixed parameter count practical for inference.
\end{abstract}
\section{Introduction}
\label{sec:introduction}

Looped language models (LMs) increase effective depth by repeatedly applying shared Transformer layers for $R$ loops~\citep{zhu2025scaling,geiping2025scaling,fishman2026dory1}.
This lets models scale depth at a fixed parameter count, using more compute per token to improve quality.
For example, with a loop count of $R=4$, Ouro's 1.4B and 2.6B models approach the benchmark performance of larger 4B--8B models~\citep{zhu2025scaling}.
More recently, looped mixture-of-experts (MoE) models have scaled to tens and even hundreds of billions of parameters~\citep{inkling2mini,glm5dot4,zeng2026scaling}.

The choice of scaling strategy depends on the memory and compute budgets at inference time.
Deployments with ample memory can improve model quality by simply serving larger models~\citep{kaplan2020scaling}.
In memory-constrained settings, such as on-device inference, limited hardware memory restricts the size of models that can be deployed.
Here, looping is an attractive scaling strategy because it uses available compute to increase effective depth while keeping the memory footprint of model weights fixed~\citep{geiping2025scaling,fishman2026dory1}.

\begin{figure}[t]
  \centering
  \captionsetup{skip=0.54mm}
  \includegraphics[width=\linewidth]{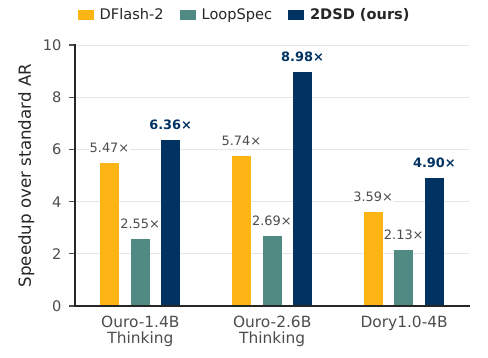}
  \caption{Greedy decoding speedup over standard AR decoding, averaged across seven benchmarks.
  \methodname{} achieves up to $3.34\times$ speedup over LoopSpec and $1.57\times$ over DFlash-2.
  Here, \methodname{} uses the DFlash-2 architecture and last-loop KV cache sharing.}
  \label{fig:teaser}
\end{figure}

However, increasing the loop count under standard autoregressive (AR) decoding incurs two costs that limit practical depth scaling.
First, each token requires $R$ sequential loops, each re-reading the shared weights and its own KV cache.
These repeated passes make memory traffic and decoding latency grow roughly $R$-fold.
Second, maintaining a distinct KV cache for each loop makes the KV cache footprint grow roughly $R$-fold as well.

Existing approaches partially address these costs through KV cache sharing and speculative decoding (SD).
KV cache sharing reduces the memory footprint~\citep{wu2025parallel, vendrell2026memory}, with no direct latency benefit under AR decoding because each loop still reads the weights and KV cache.
To reduce decoding latency, prior self-SD methods draft the next token from an early-loop prediction and overlap loop execution across tokens~\citep{hooper2025speed,cho2026loopspec,ha2026wavefront}.
However, their speedup is bounded by $R$, and per-loop KV cache traffic can limit their gains at long context.

\emph{Can looping use additional compute while keeping both decoding latency
and KV cache memory from growing proportionally?}
There are two complementary opportunities to reduce these costs.
First, looped LMs have two axes of speculation, \textbf{depth} and \textbf{token}.
Depth-axis speculation can use early-loop predictions to start processing future tokens~\citep{cho2026loopspec,ha2026wavefront}, while token-axis speculation can draft a block of future tokens for parallel verification~\citep{kim2026efficientrollout,chen2026dflash,cheng2026dspark,inco2026dflash2}.
We can take state-of-the-art block drafters and push their speedups further with depth speculation.
Second, under depth-concurrent execution, KV sharing saves memory and lets queries at different loops reuse the same cache entries in one attention call, reducing read traffic and sustaining SD gains at long context.

To this end, we propose \textbf{\methodname{}}, which combines two-dimensional SD and last-loop KV cache sharing for looped LMs.
It couples blockwise drafting at early-loop readouts with depth-concurrent execution, using later-loop readouts to promote retained drafts or fork new continuations.
We share a single last-loop KV cache across loop depths, while a lagged window retains per-loop KV entries for recent and in-flight tokens.
When needed, we adapt pretrained models through lightweight self-distillation.
Last-loop verification preserves the served model's greedy outputs and sampling distribution.
Our results show that \methodname{} achieves up to $3.34\times$ speedup over LoopSpec~\citep{cho2026loopspec} and $1.57\times$ over DFlash-2~\citep{inco2026dflash2} under greedy decoding (\cref{fig:teaser}).
It also sustains speculation gains at long context lengths and substantially reduces KV cache storage while preserving model quality.
We further demonstrate compatibility with different block drafter architectures and generalization across loop counts without drafter retraining.

Our contributions are:
\begin{itemize}
    \vspace{-2mm}
    \item We introduce a lossless two-dimensional SD mechanism that jointly exploits token and depth parallelism in looped LMs (\Cref{sec:two_dimensional_speculation}).
    \vspace{-1mm}
    \item We show how last-loop KV cache sharing improves throughput under depth-concurrent execution and provide a lightweight self-distillation method for models that require adaptation (\Cref{sec:kv_sharing}).
    \vspace{-1mm}
    \item We demonstrate throughput speedups of up to $9.0\times$ for greedy decoding and $6.7\times$ for sampling over standard AR decoding across different looped LMs (\Cref{sec:evaluation}).
    Our framework is effective on the latest looped LMs and can benefit from future block drafters, making looping a cheaper scaling axis.
    \footnote{\mbox{Code at: \href{https://github.com/SqueezeAILab/2DSD}{https://github.com/SqueezeAILab/2DSD}.}}
\end{itemize}

\section{Related Work}
\label{sec:related_work}

\subsection{Looped Language Models}

Looped LMs increase effective depth through repeated computation with shared parameters.
Earlier work reused a Transformer block to refine sequence representations~\citep{dehghani2018universal} or tied encoder-layer weights to improve parameter efficiency~\citep{lan2019albert}.
Recent looped LMs apply recurrence at different granularities.
Model-wise looped LMs repeat the full Transformer stack $R$ times between the token embedding layer and the LM head~\citep{zhu2025scaling,lab2026nanbeige4}.
Block-wise looped LMs repeat a middle block while keeping the first and last few layers outside the loop~\citep{geiping2025scaling,mcleish2025teaching,fishman2026dory1}.
The latest looped MoE models have scaled to tens and even hundreds of billions of parameters~\citep{inkling2mini,glm5dot4,zeng2026scaling}.
Under standard AR decoding, repeated loops increase decoding latency, while distinct per-loop KV caches increase memory footprint.

\subsection{KV Cache Sharing for Looped LMs}

Sharing a KV cache across loops can reduce the extra memory required for more loops.
Models such as Dory1.0-4B~\citep{fishman2026dory1} are robust to last-loop KV cache sharing without adaptation, while training-free sharing can degrade accuracy in other models~\citep{zhu2025scaling}.
MELT~\citep{vendrell2026memory} enables last-loop KV cache sharing through intensive chunk-wise post-training. It constructs the shared cache from a gated combination of hidden states across loops. BeNice!~\citep{prairie2026benice} also post-trains models to share a last-loop KV cache.
PLT~\citep{wu2025parallel} instead pretrains the model to share the first-loop KV cache across loops.
KV cache sharing has typically been used to save memory, but 2DSD combines it with depth-concurrent execution to also reduce KV reads.
We show that our lightweight adaptation largely preserves accuracy under sharing (\cref{tab:adaptation_quality}) and that sharing yields throughput gains at long context lengths (\cref{fig:context-sharing-main}).

\subsection{Speculative Decoding for Looped LMs}

SD uses a cheap drafter to generate future tokens and verifies them in parallel with the target model to reduce decoding latency~\citep{leviathan2023fast,chen2023accelerating}.
Block-diffusion drafters such as DFlash-2 predict tokens at multiple masked positions in a single forward pass~\citep{inco2026dflash2}.
We refer to speculation along the token axis as \emph{standard SD}.
In looped LMs, standard SD still requires $R$ sequential loops to verify each drafted block.
\emph{Depth-axis SD} instead uses the model's own early readouts to start processing future tokens before preceding tokens finish their loops~\citep{hooper2025speed,cho2026loopspec,ha2026wavefront}.
Because it drafts one token at a time, its ideal speedup is bounded by $R$.
In contrast, \methodname{} exploits both speculation axes by combining blockwise drafting with depth-concurrent execution under a unified rule.
It recovers standard SD when drafting occurs only after the last loop and depth-axis SD when the block size is one.

\paragraph{Contemporary work.}
Several contemporary works explore multi-token drafting at early loop depths.
LoopFill~\citep{zhu2026loopfill} and LoopSkim~\citep{xiao2026loopskim} use suffix-tree and n-gram lookup for training-free drafting, respectively, making it difficult to maintain high acceptance across workloads.
LoopMax~\citep{lu2026loopmax}, LoopD~\citep{yang2026loopd}, and Floodgates~\citep{suleymanzade2026looped} draft multiple tokens in a self-SD way using LoRA adapters or fine-tuned attention projections, requiring at least one full pass through the target backbone per draft block. This makes drafting increasingly expensive as model size increases.
Like \methodname{}, LoopAhead~\citep{liu2026loopahead} uses a separate drafter, a lightweight two-layer module called LAD.
However, 2DSD provides a common interface for multiple block-drafter architectures, letting us incorporate any strong block drafters without having to compete with them.

\section{Preliminaries}
\label{sec:prelim}

\paragraph{Looped computation and KV cache.}
A looped LM refines token hidden states by applying a shared module $f_\theta$ of $L$ Transformer layers $R$ times.
Let $h_t^{(r)}$ denote the hidden state of token $x_t$ after $r$ loops through $f_\theta$, and $\mathcal{C}_t^{(r)}$ the keys and values produced by that token at loop $r$ across layers.
For model-wise looping, $f_\theta$ is the full Transformer stack~\citep{zhu2025scaling,lab2026nanbeige4}, and we initialize $h_t^{(0)}=\mathrm{Emb}(x_t)$.
Each loop then computes
\begin{equation}
  \big(h_t^{(r)},\mathcal{C}_t^{(r)}\big)
  = f_\theta\big(h_t^{(r-1)};\mathcal{C}_{<t}^{(r)}\big),
  \qquad r=1,\ldots,R.
  \label{eq:looped_computation}
\end{equation}
The hidden state after the last loop is passed to the LM head to obtain the next-token distribution.
For block-wise looping, non-recurrent layers precede and follow $f_\theta$~\citep{fishman2026dory1,inkling2mini}.
Here, $h_t^{(0)}$ is the output of the preceding layers, and $h_t^{(R)}$ passes through the following layers before the LM head.

\paragraph{Depth-axis speculative decoding.}
A readout at loop $r$ maps the hidden state $h_t^{(r)}$ to a next-token distribution $p_r(\cdot\mid x_{\le t})$.
It applies the LM head directly in model-wise looped LMs, or applies the following non-recurrent layers and then the LM head in block-wise looped LMs.
An early-loop readout at $r_1<R$ can therefore draft the next token, whose computation can begin using already available KV cache entries.
A deeper readout at loop $r_2$, where $r_1<r_2<R$, can additionally generate a second proposal for the same next-token position.
After loop $R$, verification accepts or corrects proposals by rejection sampling, preserving the model's output distribution.
Depth-axis SD accelerates decoding by starting future tokens early, not by verifying multiple draft tokens in parallel.

\section{Methodology}
\label{sec:method}

\begin{figure*}[t]
  \centering
  \includegraphics[width=\textwidth]{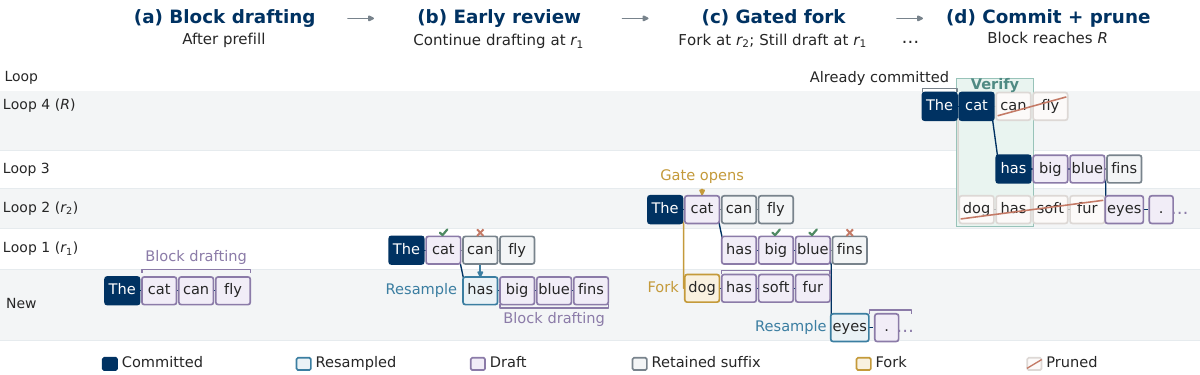}
  \caption{Four stages of \methodname{} (illustrative $R=4$, $r_1=1$, $r_2=2$, $k=4$):
  (a) block drafting after prefill;
  (b) at loop $r_1$, drafts are reviewed in order, resampling at the first rejection to continue drafting;
  (c) disagreement between the loop-$r_2$ argmax and the early-loop candidate opens the gate to fork an alternative continuation, while $r_1$ review and drafting continue;
  (d) candidates are verified using the preceding token's last-loop distribution, committing accepted tokens and pruning alternative branches.}
  \label{fig:scheduling}
\end{figure*}

We present \textbf{\methodname{}}, which combines speculation along the token and depth axes with last-loop KV cache sharing to reduce decoding latency and KV cache memory.

\subsection{Two-Dimensional Speculative Decoding}
\label{sec:two_dimensional_speculation}

\Cref{fig:scheduling} illustrates the drafting, branching, and verification stages of \methodname{}.
We use a block size $k$, with early drafting at loop $r_1$ and gated deeper branching at loop $r_2$, where $r_1<r_2<R$.
The formulation is lossless under both greedy decoding and sampling.
We describe these stages below, with the detailed algorithm given in \cref{app:2dsd_algorithm}.

\paragraph{Block drafting across loop depths.}
\methodname{} can incorporate different block-drafter architectures~\citep{chen2026dflash,cheng2026dspark,inco2026dflash2}.
Given an \emph{anchor} token and hidden states from target layers, the block drafter predicts the tokens at the following $k-1$ masked positions in a single forward pass.
We extract each token's features from a single loop, using fixed layer positions within $f_\theta$ and in non-recurrent blocks where applicable.
During training, we vary the drafting loop and use the target's final-loop predictions as supervision.
This lets a single drafter operate at multiple loop depths for a given target model and drafter architecture.
Further details are given in \cref{app:depth_conditioned_drafter}.

\paragraph{Early-loop proposals and block drafting.}
The initial block starts with the next token chosen after prefill as its \emph{anchor}.
A lightweight block drafter proposes the following $k-1$ tokens in parallel (\cref{fig:scheduling} (a)).
When a block reaches loop $r_1$, we review its drafts in order against the next-token distribution $p_{r_1}$ produced by each preceding token.
Each draft token $y$ is accepted with probability $\alpha(y)$ using its original proposal distribution $q_{d}$.
At the first rejection, we resample a token $a$ from the normalized residual:
\begin{equation}
  \begin{gathered}
    \alpha(y) = \min\left\{1,\frac{p_{r_1}(y)}{q_{d}(y)}\right\}, \\
    a \sim p_{r_1}\ominus q_{d}
      := \frac{[p_{r_1}-q_{d}]_+}
      {\sum_v[p_{r_1}(v)-q_{d}(v)]_+}.
  \end{gathered}
  \label{eq:2dsd_early_review}
\end{equation}
Here, $[\cdot]_+$ keeps only positive values.
Together, acceptance and residual correction select a \emph{main} next-token candidate according to $p_{r_1}$.
The resampled token becomes the anchor of a new block at that position (\cref{fig:scheduling} (b)).
In the greedy case, where the readout distribution is one-hot, the same procedure retains common-prefix tokens and uses the $r_1$ prediction at the first mismatch as the new anchor.
If all drafts are accepted, we select the next anchor using the last token's next-token distribution $p_{r_1}$.
The rejected suffix is kept \emph{frozen} and continues through its remaining loops as a fallback for final verification.

\paragraph{Deeper-loop promotion and forking.}
We use deeper-loop branching to prepare alternative continuations in case final verification rejects the early-loop draft.
Inspired by LoopSpec's gating mechanism~\citep{cho2026loopspec}, we use an argmax gate to decide whether to branch at loop $r_2$.
Let $y_{j}$ denote the early-loop main candidate token at position $j$.
The gate opens when the most likely token $z_j$ under the loop-$r_2$ distribution $p_{r_2}$ differs from $y_j$:
\begin{equation}
  z_j=\arg\max_y p_{r_2}(y\mid x_{<j}),\quad
  G_j=\mathbf 1[z_j\ne y_{j}].
  \label{eq:2dsd_gate}
\end{equation}
When the gate opens, we first check whether a draft token rejected at this position during the $r_1$ review equals $z_j$.
If so, we \emph{promote} the token and its previously drafted suffix to enable further drafting without recomputing completed loops.
We review the suffix against $p_{r_2}$ by rejection sampling to select the next anchor.
Otherwise, we \emph{fork} a new continuation (\cref{fig:scheduling} (c)) by sampling an anchor $a$ from tokens not yet proposed at this position, with probabilities
\begin{equation}
  \Pr(a=v)\propto[p_{r_2}(v)-p_{r_1}(v)]_+.
  \label{eq:2dsd_fork_proposal}
\end{equation}
Under greedy decoding, the anchor is $z_j$ for a fork and the $r_2$ prediction following the matching prefix for a promotion.
The drafter extends each new anchor with $k-1$ tokens, forming a new branch that starts computation from loop $0$.

\paragraph{Last-loop cascade verification.}
Once a token completes loop $R$, we use its output distribution $P=p_R$ to verify candidates for the next position.
If several branches propose tokens at that position, we apply \emph{cascade verification}, testing  their candidates in a fixed order and committing the first accepted one.
For verification, we accept a candidate $y$ with probability $\min\{1,P(y)/Q(y)\}$, using its recorded proposal distribution $Q$.
On rejection, we update $P\leftarrow P\ominus Q$ and verify the next candidate against this residual distribution.
Under greedy decoding, verification reduces to matching each candidate token against the argmax token.
If all candidates are rejected, we draw a new token from the remaining $P$ and start its computation from loop $0$.
We commit the selected token, retain its branch, and prune incompatible branches.
Verification continues while the committed token's $p_R$ is available.
In \cref{fig:scheduling}(d), the last-loop readouts of \texttt{The} and \texttt{cat} accept \texttt{cat} and \texttt{has}, pruning the branches starting with \texttt{dog} and \texttt{can}.

\paragraph{Losslessness.}
At a committed prefix $x$, we verify the $m$ candidates in order, $i=1,\ldots,m$.
Candidate $i$ is proposed from its recorded distribution $Q_i$ and verified against $P_{i-1}$.
We start with $P_0=p_R(\cdot\mid x)$ and update $P_i=P_{i-1}\ominus Q_i$ on rejection.
If all candidates are rejected, we sample a new token from the residual distribution $P_m$.
Working backward from $P_m$, we can combine acceptance at candidate $i$ with the remaining cascade (whose output follows $P_i$) to obtain the probability of returning token $v$:
\begin{equation}
  \begin{aligned}
    &\min\left\{1,\frac{P_{i-1}(v)}{Q_i(v)}\right\}Q_i(v)+\rho_iP_i(v)\\
    &=\min\{P_{i-1}(v),Q_i(v)\}+[P_{i-1}(v)-Q_i(v)]_+\\
    &=P_{i-1}(v).
  \end{aligned}
  \label{eq:2dsd_cascade_losslessness}
\end{equation}
Here, $\rho_i=\sum_u[P_{i-1}(u)-Q_i(u)]_+$ is the rejection probability.
\Cref{eq:2dsd_cascade_losslessness} shows that the entire cascade starting at candidate $i$ follows $P_{i-1}$.
% This includes acceptance at candidate $i$, acceptance at a later candidate, and resampling after all candidates are rejected.
For $i=1$, this cascade is the full verification procedure, so its final output follows $P_0=p_R(\cdot\mid x)$.
Applying this at every committed prefix preserves the model's AR distribution.

\paragraph{Special cases.}
With $r_1=R$ and deeper-loop branching disabled, we recover standard SD.
With $k=1$, the block drafter is inactive and there are no draft tokens after the anchor to freeze or promote, recovering depth-axis SD.

\subsection{KV Cache Sharing for Depth-Concurrent Execution}
\label{sec:kv_sharing}

\begin{figure}[t]
  \centering
  \includegraphics[width=\columnwidth]{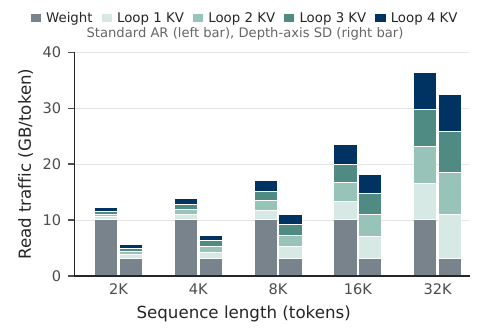}
  \caption{Weight and KV cache reads per committed decode token on
  Ouro-1.4B-Thinking. Depth-axis SD (LoopSpec) amortizes weight reads (gray) but not per-loop
  KV cache reads (teal, navy).}
  \label{fig:motivation}
\vspace{-2mm}
\end{figure}

\paragraph{Per-loop KV cache read overhead.}
\Cref{fig:motivation} compares weight and KV cache read traffic under standard AR and depth-axis SD across context lengths.
Both depth-axis SD and 2DSD process tokens at different loops together in one call, amortizing weight reads.
Without KV cache sharing, however, queries at different loops have to read separate KV caches $\mathcal{C}_{<t}^{(r)}$.
This read cost is less significant at short context, but becomes a major bottleneck as context length grows.
On Ouro-2.6B, depth-axis SD's speedup over AR falls from $2.64\times$ at 2K context to $1.33\times$ at 32K, although acceptance rates remain nearly constant (\cref{fig:preliminary-appendix}).
This motivates sharing the KV cache across loops in \methodname{} to reduce its footprint and read traffic.

\begin{figure}[t]
  \centering
  \includegraphics[width=\columnwidth,trim=0 2mm 0 0,clip]{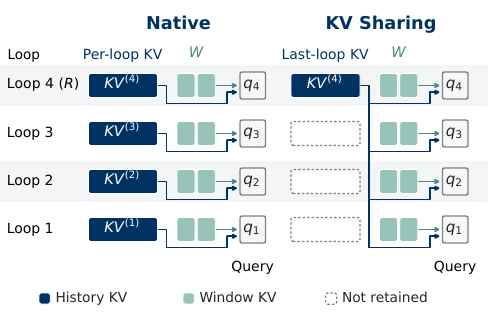}
  \caption{Last-loop KV cache sharing with a lagged window.
  Queries across loop depths reuse last-loop history KV (navy).
  Per-loop KV in the window (teal) allows computation to proceed without waiting for recent tokens to finish all loops.
  }
  \label{fig:kv-sharing}
\end{figure}

\paragraph{Last-loop KV cache sharing.}
We therefore share last-loop KV cache entries across loop depths in \methodname{}.
Last-loop sharing performs better than first-loop sharing in our loop-choice ablation (\cref{app:kv_sharing_ablations}).
We retain per-loop KV cache entries $\mathcal{C}_j^{(r)}$ within a local window of size $W$.
For a query at position $t$ and loop $r$, the KV cache entry read at position $j$ is
\begin{equation}
  \mathrm{Read}_r(t,j) =
  \begin{cases}
    \mathcal{C}_j^{(R)}, & j\le t-W, \\
    \mathcal{C}_j^{(r)}, & t-W<j\le t.
  \end{cases}
  \label{eq:shared_kv_read}
\end{equation}

Here, queries at different loops reuse the shared last-loop KV entries $\mathcal{C}_j^{(R)}$ within one attention call, reducing both the memory footprint and per-loop read traffic (\cref{fig:kv-sharing}).

\paragraph{Lagged window and inference.}
\methodname{} drafts later tokens before earlier tokens on the same candidate path finish their loops.
Waiting for earlier tokens’ last-loop KV cache entries to be ready would stall later tokens.
We therefore retain per-loop KV cache entries within a local window that covers all unfinished tokens on each candidate path.
Within this window, queries can proceed using their path’s same-loop KV cache entries.
During inference, a single prefill pass uses per-loop attention to initialize the shared KV cache and local per-loop buffers.
As decoding advances, completed last-loop KV entries from the committed prefix are appended to the shared cache, while per-loop KV entries outside the window are discarded.

\begin{table*}[t!]
  \caption{Greedy decoding throughput (tok/s) and speedup ($\times$) over standard AR decoding, with all methods using native per-loop KV caches. Avg. reports the geometric mean speedup across benchmarks. Best and second-best within each model are bold and underlined. Highly repetitive responses are excluded; see \cref{tab:greedy_throughput_unfiltered} for results with all responses included.}
  \vspace{-1mm}
  \label{tab:greedy_throughput}
  \centering
  \small
  \definecolor{OursRowFill}{HTML}{EAF2F6}
  \setlength{\tabcolsep}{1pt}
  \begin{tabular}{@{}>{\columncolor{white}[0pt][\tabcolsep]}m{1.1in}*{14}{>{\centering\arraybackslash}m{\dimexpr(\textwidth-1.1in-28pt-30\tabcolsep)/14\relax}}>{\columncolor{white}[\tabcolsep][0pt]\centering\arraybackslash}m{28pt}@{}}
    \toprule
    \multirow{2}{*}[-2.6pt]{Method} & \multicolumn{2}{c}{\fontsize{8}{9.6}\selectfont GSM8K} & \multicolumn{2}{c}{\fontsize{8}{9.6}\selectfont MATH-500} & \multicolumn{2}{c}{\fontsize{8}{9.6}\selectfont HumanEval+} & \multicolumn{2}{c}{\fontsize{8}{9.6}\selectfont MBPP+} & \multicolumn{2}{c}{\fontsize{8}{9.6}\selectfont AIME24/25} & \multicolumn{2}{c}{\fontsize{8}{9.6}\selectfont GPQA-D} & \multicolumn{2}{c}{\fontsize{8}{9.6}\selectfont Olympiad} & \multirow{2}{*}{\fontsize{8}{9.6}\selectfont Avg.} \\
    \cmidrule(lr){2-3}\cmidrule(lr){4-5}\cmidrule(lr){6-7}\cmidrule(lr){8-9}\cmidrule(lr){10-11}\cmidrule(lr){12-13}\cmidrule(lr){14-15}
    & {\fontsize{7.4}{9.6}\selectfont tok/s} & {\fontsize{7.4}{9.6}\selectfont $\times$} & {\fontsize{7.4}{9.6}\selectfont tok/s} & {\fontsize{7.4}{9.6}\selectfont $\times$} & {\fontsize{7.4}{9.6}\selectfont tok/s} & {\fontsize{7.4}{9.6}\selectfont $\times$} & {\fontsize{7.4}{9.6}\selectfont tok/s} & {\fontsize{7.4}{9.6}\selectfont $\times$} & {\fontsize{7.4}{9.6}\selectfont tok/s} & {\fontsize{7.4}{9.6}\selectfont $\times$} & {\fontsize{7.4}{9.6}\selectfont tok/s} & {\fontsize{7.4}{9.6}\selectfont $\times$} & {\fontsize{7.4}{9.6}\selectfont tok/s} & {\fontsize{7.4}{9.6}\selectfont $\times$} & \\
    \midrule
    \multicolumn{16}{@{}l}{\textbf{Ouro-1.4B-Thinking}} \\
    \addlinespace[2pt]
    Standard AR & {\fontsize{8}{9.6}\selectfont\mbox{126.9}} & {\fontsize{8}{9.6}\selectfont\mbox{$\times$1.00}} & {\fontsize{8}{9.6}\selectfont\mbox{120.0}} & {\fontsize{8}{9.6}\selectfont\mbox{$\times$1.00}} & {\fontsize{8}{9.6}\selectfont\mbox{125.1}} & {\fontsize{8}{9.6}\selectfont\mbox{$\times$1.00}} & {\fontsize{8}{9.6}\selectfont\mbox{121.8}} & {\fontsize{8}{9.6}\selectfont\mbox{$\times$1.00}} & {\fontsize{8}{9.6}\selectfont\mbox{99.2}} & {\fontsize{8}{9.6}\selectfont\mbox{$\times$1.00}} & {\fontsize{8}{9.6}\selectfont\mbox{110.3}} & {\fontsize{8}{9.6}\selectfont\mbox{$\times$1.00}} & {\fontsize{8}{9.6}\selectfont\mbox{108.0}} & {\fontsize{8}{9.6}\selectfont\mbox{$\times$1.00}} & {\fontsize{8}{9.6}\selectfont\mbox{$\times$1.00}} \\
    \addlinespace[2pt]
    DFlash-2 & {\fontsize{8}{9.6}\selectfont\mbox{\underline{498.9}}} & {\fontsize{8}{9.6}\selectfont\mbox{\underline{$\times$3.93}}} & {\fontsize{8}{9.6}\selectfont\mbox{\underline{614.4}}} & {\fontsize{8}{9.6}\selectfont\mbox{\underline{$\times$5.12}}} & {\fontsize{8}{9.6}\selectfont\mbox{\underline{591.7}}} & {\fontsize{8}{9.6}\selectfont\mbox{\underline{$\times$4.73}}} & {\fontsize{8}{9.6}\selectfont\mbox{\underline{817.5}}} & {\fontsize{8}{9.6}\selectfont\mbox{\underline{$\times$6.71}}} & {\fontsize{8}{9.6}\selectfont\mbox{\textbf{654.6}}} & {\fontsize{8}{9.6}\selectfont\mbox{\textbf{$\times$6.60}}} & {\fontsize{8}{9.6}\selectfont\mbox{\textbf{639.0}}} & {\fontsize{8}{9.6}\selectfont\mbox{\textbf{$\times$5.79}}} & {\fontsize{8}{9.6}\selectfont\mbox{\textbf{646.4}}} & {\fontsize{8}{9.6}\selectfont\mbox{\textbf{$\times$5.98}}} & {\fontsize{8}{9.6}\selectfont\mbox{\underline{$\times$5.47}}} \\
    \addlinespace[2pt]
    LoopSpec & {\fontsize{8}{9.6}\selectfont\mbox{368.6}} & {\fontsize{8}{9.6}\selectfont\mbox{$\times$2.90}} & {\fontsize{8}{9.6}\selectfont\mbox{318.8}} & {\fontsize{8}{9.6}\selectfont\mbox{$\times$2.66}} & {\fontsize{8}{9.6}\selectfont\mbox{391.7}} & {\fontsize{8}{9.6}\selectfont\mbox{$\times$3.13}} & {\fontsize{8}{9.6}\selectfont\mbox{370.1}} & {\fontsize{8}{9.6}\selectfont\mbox{$\times$3.04}} & {\fontsize{8}{9.6}\selectfont\mbox{200.6}} & {\fontsize{8}{9.6}\selectfont\mbox{$\times$2.02}} & {\fontsize{8}{9.6}\selectfont\mbox{246.5}} & {\fontsize{8}{9.6}\selectfont\mbox{$\times$2.23}} & {\fontsize{8}{9.6}\selectfont\mbox{230.0}} & {\fontsize{8}{9.6}\selectfont\mbox{$\times$2.13}} & {\fontsize{8}{9.6}\selectfont\mbox{$\times$2.55}} \\
    \addlinespace[2pt]
    Floodgates & {\fontsize{8}{9.6}\selectfont\mbox{474.8}} & {\fontsize{8}{9.6}\selectfont\mbox{$\times$3.74}} & {\fontsize{8}{9.6}\selectfont\mbox{414.1}} & {\fontsize{8}{9.6}\selectfont\mbox{$\times$3.45}} & {\fontsize{8}{9.6}\selectfont\mbox{373.6}} & {\fontsize{8}{9.6}\selectfont\mbox{$\times$2.99}} & {\fontsize{8}{9.6}\selectfont\mbox{422.7}} & {\fontsize{8}{9.6}\selectfont\mbox{$\times$3.47}} & {\fontsize{8}{9.6}\selectfont\mbox{385.2}} & {\fontsize{8}{9.6}\selectfont\mbox{$\times$3.88}} & {\fontsize{8}{9.6}\selectfont\mbox{341.3}} & {\fontsize{8}{9.6}\selectfont\mbox{$\times$3.09}} & {\fontsize{8}{9.6}\selectfont\mbox{385.0}} & {\fontsize{8}{9.6}\selectfont\mbox{$\times$3.56}} & {\fontsize{8}{9.6}\selectfont\mbox{$\times$3.44}} \\
    \addlinespace[2pt]
    LoopAhead & {\fontsize{8}{9.6}\selectfont\mbox{476.0}} & {\fontsize{8}{9.6}\selectfont\mbox{$\times$3.75}} & {\fontsize{8}{9.6}\selectfont\mbox{393.8}} & {\fontsize{8}{9.6}\selectfont\mbox{$\times$3.28}} & {\fontsize{8}{9.6}\selectfont\mbox{440.2}} & {\fontsize{8}{9.6}\selectfont\mbox{$\times$3.52}} & {\fontsize{8}{9.6}\selectfont\mbox{488.1}} & {\fontsize{8}{9.6}\selectfont\mbox{$\times$4.01}} & {\fontsize{8}{9.6}\selectfont\mbox{220.2}} & {\fontsize{8}{9.6}\selectfont\mbox{$\times$2.22}} & {\fontsize{8}{9.6}\selectfont\mbox{261.3}} & {\fontsize{8}{9.6}\selectfont\mbox{$\times$2.37}} & {\fontsize{8}{9.6}\selectfont\mbox{265.0}} & {\fontsize{8}{9.6}\selectfont\mbox{$\times$2.45}} & {\fontsize{8}{9.6}\selectfont\mbox{$\times$3.01}} \\
    \addlinespace[2pt]
    \rowcolor{OursRowFill}
    \textbf{\methodname{} (ours)} & {\fontsize{8}{9.6}\selectfont\mbox{\textbf{583.1}}} & {\fontsize{8}{9.6}\selectfont\mbox{\textbf{$\times$4.60}}} & {\fontsize{8}{9.6}\selectfont\mbox{\textbf{675.9}}} & {\fontsize{8}{9.6}\selectfont\mbox{\textbf{$\times$5.63}}} & {\fontsize{8}{9.6}\selectfont\mbox{\textbf{830.6}}} & {\fontsize{8}{9.6}\selectfont\mbox{\textbf{$\times$6.64}}} & {\fontsize{8}{9.6}\selectfont\mbox{\textbf{1208.2}}} & {\fontsize{8}{9.6}\selectfont\mbox{\textbf{$\times$9.92}}} & {\fontsize{8}{9.6}\selectfont\mbox{\underline{607.3}}} & {\fontsize{8}{9.6}\selectfont\mbox{\underline{$\times$6.12}}} & {\fontsize{8}{9.6}\selectfont\mbox{\underline{621.9}}} & {\fontsize{8}{9.6}\selectfont\mbox{\underline{$\times$5.64}}} & {\fontsize{8}{9.6}\selectfont\mbox{\underline{643.7}}} & {\fontsize{8}{9.6}\selectfont\mbox{\underline{$\times$5.96}}} & {\fontsize{8}{9.6}\selectfont\mbox{\textbf{$\times$6.20}}} \\
    \midrule
    \multicolumn{16}{@{}l}{\textbf{Ouro-2.6B-Thinking}} \\
    \addlinespace[2pt]
    Standard AR & {\fontsize{8}{9.6}\selectfont\mbox{64.2}} & {\fontsize{8}{9.6}\selectfont\mbox{$\times$1.00}} & {\fontsize{8}{9.6}\selectfont\mbox{60.6}} & {\fontsize{8}{9.6}\selectfont\mbox{$\times$1.00}} & {\fontsize{8}{9.6}\selectfont\mbox{63.5}} & {\fontsize{8}{9.6}\selectfont\mbox{$\times$1.00}} & {\fontsize{8}{9.6}\selectfont\mbox{62.6}} & {\fontsize{8}{9.6}\selectfont\mbox{$\times$1.00}} & {\fontsize{8}{9.6}\selectfont\mbox{49.7}} & {\fontsize{8}{9.6}\selectfont\mbox{$\times$1.00}} & {\fontsize{8}{9.6}\selectfont\mbox{52.6}} & {\fontsize{8}{9.6}\selectfont\mbox{$\times$1.00}} & {\fontsize{8}{9.6}\selectfont\mbox{53.5}} & {\fontsize{8}{9.6}\selectfont\mbox{$\times$1.00}} & {\fontsize{8}{9.6}\selectfont\mbox{$\times$1.00}} \\
    \addlinespace[2pt]
    DFlash-2 & {\fontsize{8}{9.6}\selectfont\mbox{277.6}} & {\fontsize{8}{9.6}\selectfont\mbox{$\times$4.32}} & {\fontsize{8}{9.6}\selectfont\mbox{\underline{341.0}}} & {\fontsize{8}{9.6}\selectfont\mbox{\underline{$\times$5.63}}} & {\fontsize{8}{9.6}\selectfont\mbox{\underline{341.9}}} & {\fontsize{8}{9.6}\selectfont\mbox{\underline{$\times$5.38}}} & {\fontsize{8}{9.6}\selectfont\mbox{\underline{325.0}}} & {\fontsize{8}{9.6}\selectfont\mbox{\underline{$\times$5.19}}} & {\fontsize{8}{9.6}\selectfont\mbox{\underline{348.3}}} & {\fontsize{8}{9.6}\selectfont\mbox{\underline{$\times$7.01}}} & {\fontsize{8}{9.6}\selectfont\mbox{\underline{342.2}}} & {\fontsize{8}{9.6}\selectfont\mbox{\underline{$\times$6.51}}} & {\fontsize{8}{9.6}\selectfont\mbox{\underline{353.0}}} & {\fontsize{8}{9.6}\selectfont\mbox{\underline{$\times$6.60}}} & {\fontsize{8}{9.6}\selectfont\mbox{\underline{$\times$5.74}}} \\
    \addlinespace[2pt]
    LoopSpec & {\fontsize{8}{9.6}\selectfont\mbox{208.3}} & {\fontsize{8}{9.6}\selectfont\mbox{$\times$3.25}} & {\fontsize{8}{9.6}\selectfont\mbox{174.6}} & {\fontsize{8}{9.6}\selectfont\mbox{$\times$2.88}} & {\fontsize{8}{9.6}\selectfont\mbox{219.2}} & {\fontsize{8}{9.6}\selectfont\mbox{$\times$3.45}} & {\fontsize{8}{9.6}\selectfont\mbox{210.4}} & {\fontsize{8}{9.6}\selectfont\mbox{$\times$3.36}} & {\fontsize{8}{9.6}\selectfont\mbox{98.9}} & {\fontsize{8}{9.6}\selectfont\mbox{$\times$1.99}} & {\fontsize{8}{9.6}\selectfont\mbox{119.1}} & {\fontsize{8}{9.6}\selectfont\mbox{$\times$2.26}} & {\fontsize{8}{9.6}\selectfont\mbox{111.8}} & {\fontsize{8}{9.6}\selectfont\mbox{$\times$2.09}} & {\fontsize{8}{9.6}\selectfont\mbox{$\times$2.69}} \\
    \addlinespace[2pt]
    Floodgates & {\fontsize{8}{9.6}\selectfont\mbox{248.0}} & {\fontsize{8}{9.6}\selectfont\mbox{$\times$3.86}} & {\fontsize{8}{9.6}\selectfont\mbox{222.0}} & {\fontsize{8}{9.6}\selectfont\mbox{$\times$3.66}} & {\fontsize{8}{9.6}\selectfont\mbox{206.5}} & {\fontsize{8}{9.6}\selectfont\mbox{$\times$3.25}} & {\fontsize{8}{9.6}\selectfont\mbox{216.8}} & {\fontsize{8}{9.6}\selectfont\mbox{$\times$3.46}} & {\fontsize{8}{9.6}\selectfont\mbox{193.5}} & {\fontsize{8}{9.6}\selectfont\mbox{$\times$3.89}} & {\fontsize{8}{9.6}\selectfont\mbox{175.2}} & {\fontsize{8}{9.6}\selectfont\mbox{$\times$3.33}} & {\fontsize{8}{9.6}\selectfont\mbox{206.3}} & {\fontsize{8}{9.6}\selectfont\mbox{$\times$3.86}} & {\fontsize{8}{9.6}\selectfont\mbox{$\times$3.61}} \\
    \addlinespace[2pt]
    LoopAhead & {\fontsize{8}{9.6}\selectfont\mbox{\underline{299.3}}} & {\fontsize{8}{9.6}\selectfont\mbox{\underline{$\times$4.66}}} & {\fontsize{8}{9.6}\selectfont\mbox{241.9}} & {\fontsize{8}{9.6}\selectfont\mbox{$\times$3.99}} & {\fontsize{8}{9.6}\selectfont\mbox{273.6}} & {\fontsize{8}{9.6}\selectfont\mbox{$\times$4.31}} & {\fontsize{8}{9.6}\selectfont\mbox{268.1}} & {\fontsize{8}{9.6}\selectfont\mbox{$\times$4.28}} & {\fontsize{8}{9.6}\selectfont\mbox{139.9}} & {\fontsize{8}{9.6}\selectfont\mbox{$\times$2.81}} & {\fontsize{8}{9.6}\selectfont\mbox{140.0}} & {\fontsize{8}{9.6}\selectfont\mbox{$\times$2.66}} & {\fontsize{8}{9.6}\selectfont\mbox{156.2}} & {\fontsize{8}{9.6}\selectfont\mbox{$\times$2.92}} & {\fontsize{8}{9.6}\selectfont\mbox{$\times$3.58}} \\
    \addlinespace[2pt]
    \rowcolor{OursRowFill}
    \textbf{\methodname{} (ours)} & {\fontsize{8}{9.6}\selectfont\mbox{\textbf{444.0}}} & {\fontsize{8}{9.6}\selectfont\mbox{\textbf{$\times$6.92}}} & {\fontsize{8}{9.6}\selectfont\mbox{\textbf{480.3}}} & {\fontsize{8}{9.6}\selectfont\mbox{\textbf{$\times$7.93}}} & {\fontsize{8}{9.6}\selectfont\mbox{\textbf{690.8}}} & {\fontsize{8}{9.6}\selectfont\mbox{\textbf{$\times$10.88}}} & {\fontsize{8}{9.6}\selectfont\mbox{\textbf{651.0}}} & {\fontsize{8}{9.6}\selectfont\mbox{\textbf{$\times$10.40}}} & {\fontsize{8}{9.6}\selectfont\mbox{\textbf{368.9}}} & {\fontsize{8}{9.6}\selectfont\mbox{\textbf{$\times$7.42}}} & {\fontsize{8}{9.6}\selectfont\mbox{\textbf{413.7}}} & {\fontsize{8}{9.6}\selectfont\mbox{\textbf{$\times$7.86}}} & {\fontsize{8}{9.6}\selectfont\mbox{\textbf{449.0}}} & {\fontsize{8}{9.6}\selectfont\mbox{\textbf{$\times$8.39}}} & {\fontsize{8}{9.6}\selectfont\mbox{\textbf{$\times$8.44}}} \\
    \midrule
    \multicolumn{16}{@{}l}{\textbf{Dory1.0-4B}} \\
    \addlinespace[2pt]
    Standard AR & {\fontsize{8}{9.6}\selectfont\mbox{87.4}} & {\fontsize{8}{9.6}\selectfont\mbox{$\times$1.00}} & {\fontsize{8}{9.6}\selectfont\mbox{87.2}} & {\fontsize{8}{9.6}\selectfont\mbox{$\times$1.00}} & {\fontsize{8}{9.6}\selectfont\mbox{88.5}} & {\fontsize{8}{9.6}\selectfont\mbox{$\times$1.00}} & {\fontsize{8}{9.6}\selectfont\mbox{88.7}} & {\fontsize{8}{9.6}\selectfont\mbox{$\times$1.00}} & {\fontsize{8}{9.6}\selectfont\mbox{85.2}} & {\fontsize{8}{9.6}\selectfont\mbox{$\times$1.00}} & {\fontsize{8}{9.6}\selectfont\mbox{85.5}} & {\fontsize{8}{9.6}\selectfont\mbox{$\times$1.00}} & {\fontsize{8}{9.6}\selectfont\mbox{85.5}} & {\fontsize{8}{9.6}\selectfont\mbox{$\times$1.00}} & {\fontsize{8}{9.6}\selectfont\mbox{$\times$1.00}} \\
    \addlinespace[2pt]
    DFlash-2 & {\fontsize{8}{9.6}\selectfont\mbox{\underline{340.9}}} & {\fontsize{8}{9.6}\selectfont\mbox{\underline{$\times$3.90}}} & {\fontsize{8}{9.6}\selectfont\mbox{\underline{350.3}}} & {\fontsize{8}{9.6}\selectfont\mbox{\underline{$\times$4.02}}} & {\fontsize{8}{9.6}\selectfont\mbox{\underline{363.4}}} & {\fontsize{8}{9.6}\selectfont\mbox{\underline{$\times$4.11}}} & {\fontsize{8}{9.6}\selectfont\mbox{\underline{295.6}}} & {\fontsize{8}{9.6}\selectfont\mbox{\underline{$\times$3.33}}} & {\fontsize{8}{9.6}\selectfont\mbox{\underline{302.6}}} & {\fontsize{8}{9.6}\selectfont\mbox{\underline{$\times$3.55}}} & {\fontsize{8}{9.6}\selectfont\mbox{\underline{251.5}}} & {\fontsize{8}{9.6}\selectfont\mbox{\underline{$\times$2.94}}} & {\fontsize{8}{9.6}\selectfont\mbox{\underline{290.7}}} & {\fontsize{8}{9.6}\selectfont\mbox{\underline{$\times$3.40}}} & {\fontsize{8}{9.6}\selectfont\mbox{\underline{$\times$3.59}}} \\
    \addlinespace[2pt]
    LoopSpec & {\fontsize{8}{9.6}\selectfont\mbox{192.0}} & {\fontsize{8}{9.6}\selectfont\mbox{$\times$2.20}} & {\fontsize{8}{9.6}\selectfont\mbox{189.2}} & {\fontsize{8}{9.6}\selectfont\mbox{$\times$2.17}} & {\fontsize{8}{9.6}\selectfont\mbox{199.8}} & {\fontsize{8}{9.6}\selectfont\mbox{$\times$2.26}} & {\fontsize{8}{9.6}\selectfont\mbox{197.1}} & {\fontsize{8}{9.6}\selectfont\mbox{$\times$2.22}} & {\fontsize{8}{9.6}\selectfont\mbox{172.7}} & {\fontsize{8}{9.6}\selectfont\mbox{$\times$2.03}} & {\fontsize{8}{9.6}\selectfont\mbox{172.4}} & {\fontsize{8}{9.6}\selectfont\mbox{$\times$2.02}} & {\fontsize{8}{9.6}\selectfont\mbox{172.5}} & {\fontsize{8}{9.6}\selectfont\mbox{$\times$2.02}} & {\fontsize{8}{9.6}\selectfont\mbox{$\times$2.13}} \\
    \addlinespace[2pt]
    \rowcolor{OursRowFill}
    \textbf{\methodname{} (ours)} & {\fontsize{8}{9.6}\selectfont\mbox{\textbf{465.3}}} & {\fontsize{8}{9.6}\selectfont\mbox{\textbf{$\times$5.32}}} & {\fontsize{8}{9.6}\selectfont\mbox{\textbf{466.1}}} & {\fontsize{8}{9.6}\selectfont\mbox{\textbf{$\times$5.35}}} & {\fontsize{8}{9.6}\selectfont\mbox{\textbf{493.5}}} & {\fontsize{8}{9.6}\selectfont\mbox{\textbf{$\times$5.58}}} & {\fontsize{8}{9.6}\selectfont\mbox{\textbf{415.1}}} & {\fontsize{8}{9.6}\selectfont\mbox{\textbf{$\times$4.68}}} & {\fontsize{8}{9.6}\selectfont\mbox{\textbf{367.2}}} & {\fontsize{8}{9.6}\selectfont\mbox{\textbf{$\times$4.31}}} & {\fontsize{8}{9.6}\selectfont\mbox{\textbf{311.8}}} & {\fontsize{8}{9.6}\selectfont\mbox{\textbf{$\times$3.65}}} & {\fontsize{8}{9.6}\selectfont\mbox{\textbf{339.6}}} & {\fontsize{8}{9.6}\selectfont\mbox{\textbf{$\times$3.97}}} & {\fontsize{8}{9.6}\selectfont\mbox{\textbf{$\times$4.64}}} \\
    \bottomrule
  \end{tabular}
\end{table*}

\paragraph{Model adaptation for KV cache sharing.}
Direct KV cache sharing can degrade generation in some pretrained looped LMs~\citep{zhu2025scaling}.
In such cases, we adapt them through lightweight self-distillation.
However, early loops read the last-loop KV cache of earlier tokens outside $W$, creating a sequential dependency that prevents standard parallel full-sequence training.
To enable parallel training, we approximate this dependency with two full-sequence student passes, inspired by Jacobi-style updates~\citep{wang2026full}.
The first pass saves detached last-loop KV using per-loop attention, and the second attends to that cache outside $W$ and to its own per-loop KV within $W$.
Both passes process prompt tokens as in single-pass prefill.
For response tokens, we minimize forward KL from the frozen original model's next-token distributions to the student's second-pass distributions for predicting response tokens.
Details are given in \cref{app:shared_kv_distillation}.

\section{Evaluation}
\label{sec:evaluation}

\begin{table*}[t!]
  \caption{Sampling decoding throughput (tok/s) and speedup ($\times$) over standard AR decoding, with all methods using native per-loop KV caches. Avg. reports the geometric mean speedup across benchmarks. Best and second-best within each model are bold and underlined. Highly repetitive responses are excluded; see \cref{tab:sampling_throughput_unfiltered} for results with all responses included.}
  \label{tab:sampling_throughput}
  \vspace{-1mm}
  \centering
  \small
  \definecolor{OursRowFill}{HTML}{EAF2F6}
  \setlength{\tabcolsep}{1pt}
  \begin{tabular}{@{}>{\columncolor{white}[0pt][\tabcolsep]}m{1.1in}*{14}{>{\centering\arraybackslash}m{\dimexpr(\textwidth-1.1in-28pt-30\tabcolsep)/14\relax}}>{\columncolor{white}[\tabcolsep][0pt]\centering\arraybackslash}m{28pt}@{}}
    \toprule
    \multirow{2}{*}[-2.6pt]{Method} & \multicolumn{2}{c}{\fontsize{8}{9.6}\selectfont GSM8K} & \multicolumn{2}{c}{\fontsize{8}{9.6}\selectfont MATH-500} & \multicolumn{2}{c}{\fontsize{8}{9.6}\selectfont HumanEval+} & \multicolumn{2}{c}{\fontsize{8}{9.6}\selectfont MBPP+} & \multicolumn{2}{c}{\fontsize{8}{9.6}\selectfont AIME24/25} & \multicolumn{2}{c}{\fontsize{8}{9.6}\selectfont GPQA-D} & \multicolumn{2}{c}{\fontsize{8}{9.6}\selectfont Olympiad} & \multirow{2}{*}{\fontsize{8}{9.6}\selectfont Avg.} \\
    \cmidrule(lr){2-3}\cmidrule(lr){4-5}\cmidrule(lr){6-7}\cmidrule(lr){8-9}\cmidrule(lr){10-11}\cmidrule(lr){12-13}\cmidrule(lr){14-15}
    & {\fontsize{7.4}{9.6}\selectfont tok/s} & {\fontsize{7.4}{9.6}\selectfont $\times$} & {\fontsize{7.4}{9.6}\selectfont tok/s} & {\fontsize{7.4}{9.6}\selectfont $\times$} & {\fontsize{7.4}{9.6}\selectfont tok/s} & {\fontsize{7.4}{9.6}\selectfont $\times$} & {\fontsize{7.4}{9.6}\selectfont tok/s} & {\fontsize{7.4}{9.6}\selectfont $\times$} & {\fontsize{7.4}{9.6}\selectfont tok/s} & {\fontsize{7.4}{9.6}\selectfont $\times$} & {\fontsize{7.4}{9.6}\selectfont tok/s} & {\fontsize{7.4}{9.6}\selectfont $\times$} & {\fontsize{7.4}{9.6}\selectfont tok/s} & {\fontsize{7.4}{9.6}\selectfont $\times$} & \\
    \midrule
    \multicolumn{16}{@{}l}{\textbf{Ouro-1.4B-Thinking}} \\
    \addlinespace[2pt]
    Standard AR & {\fontsize{8}{9.6}\selectfont\mbox{122.5}} & {\fontsize{8}{9.6}\selectfont\mbox{$\times$1.00}} & {\fontsize{8}{9.6}\selectfont\mbox{117.5}} & {\fontsize{8}{9.6}\selectfont\mbox{$\times$1.00}} & {\fontsize{8}{9.6}\selectfont\mbox{124.7}} & {\fontsize{8}{9.6}\selectfont\mbox{$\times$1.00}} & {\fontsize{8}{9.6}\selectfont\mbox{122.2}} & {\fontsize{8}{9.6}\selectfont\mbox{$\times$1.00}} & {\fontsize{8}{9.6}\selectfont\mbox{99.4}} & {\fontsize{8}{9.6}\selectfont\mbox{$\times$1.00}} & {\fontsize{8}{9.6}\selectfont\mbox{108.1}} & {\fontsize{8}{9.6}\selectfont\mbox{$\times$1.00}} & {\fontsize{8}{9.6}\selectfont\mbox{105.7}} & {\fontsize{8}{9.6}\selectfont\mbox{$\times$1.00}} & {\fontsize{8}{9.6}\selectfont\mbox{$\times$1.00}} \\
    \addlinespace[2pt]
    DFlash-2 & {\fontsize{8}{9.6}\selectfont\mbox{\underline{423.5}}} & {\fontsize{8}{9.6}\selectfont\mbox{\underline{$\times$3.46}}} & {\fontsize{8}{9.6}\selectfont\mbox{\underline{507.0}}} & {\fontsize{8}{9.6}\selectfont\mbox{\underline{$\times$4.32}}} & {\fontsize{8}{9.6}\selectfont\mbox{\underline{473.4}}} & {\fontsize{8}{9.6}\selectfont\mbox{\underline{$\times$3.80}}} & {\fontsize{8}{9.6}\selectfont\mbox{\underline{503.1}}} & {\fontsize{8}{9.6}\selectfont\mbox{\underline{$\times$4.12}}} & {\fontsize{8}{9.6}\selectfont\mbox{\textbf{465.6}}} & {\fontsize{8}{9.6}\selectfont\mbox{\textbf{$\times$4.68}}} & {\fontsize{8}{9.6}\selectfont\mbox{\textbf{414.6}}} & {\fontsize{8}{9.6}\selectfont\mbox{\textbf{$\times$3.83}}} & {\fontsize{8}{9.6}\selectfont\mbox{\textbf{468.3}}} & {\fontsize{8}{9.6}\selectfont\mbox{\textbf{$\times$4.43}}} & {\fontsize{8}{9.6}\selectfont\mbox{\underline{$\times$4.07}}} \\
    \addlinespace[2pt]
    LoopSpec & {\fontsize{8}{9.6}\selectfont\mbox{304.5}} & {\fontsize{8}{9.6}\selectfont\mbox{$\times$2.49}} & {\fontsize{8}{9.6}\selectfont\mbox{275.3}} & {\fontsize{8}{9.6}\selectfont\mbox{$\times$2.34}} & {\fontsize{8}{9.6}\selectfont\mbox{359.1}} & {\fontsize{8}{9.6}\selectfont\mbox{$\times$2.88}} & {\fontsize{8}{9.6}\selectfont\mbox{342.7}} & {\fontsize{8}{9.6}\selectfont\mbox{$\times$2.80}} & {\fontsize{8}{9.6}\selectfont\mbox{164.4}} & {\fontsize{8}{9.6}\selectfont\mbox{$\times$1.65}} & {\fontsize{8}{9.6}\selectfont\mbox{214.7}} & {\fontsize{8}{9.6}\selectfont\mbox{$\times$1.99}} & {\fontsize{8}{9.6}\selectfont\mbox{204.1}} & {\fontsize{8}{9.6}\selectfont\mbox{$\times$1.93}} & {\fontsize{8}{9.6}\selectfont\mbox{$\times$2.26}} \\
    \addlinespace[2pt]
    Floodgates & {\fontsize{8}{9.6}\selectfont\mbox{401.2}} & {\fontsize{8}{9.6}\selectfont\mbox{$\times$3.28}} & {\fontsize{8}{9.6}\selectfont\mbox{365.2}} & {\fontsize{8}{9.6}\selectfont\mbox{$\times$3.11}} & {\fontsize{8}{9.6}\selectfont\mbox{323.4}} & {\fontsize{8}{9.6}\selectfont\mbox{$\times$2.59}} & {\fontsize{8}{9.6}\selectfont\mbox{323.7}} & {\fontsize{8}{9.6}\selectfont\mbox{$\times$2.65}} & {\fontsize{8}{9.6}\selectfont\mbox{303.8}} & {\fontsize{8}{9.6}\selectfont\mbox{$\times$3.06}} & {\fontsize{8}{9.6}\selectfont\mbox{276.1}} & {\fontsize{8}{9.6}\selectfont\mbox{$\times$2.55}} & {\fontsize{8}{9.6}\selectfont\mbox{317.1}} & {\fontsize{8}{9.6}\selectfont\mbox{$\times$3.00}} & {\fontsize{8}{9.6}\selectfont\mbox{$\times$2.88}} \\
    \addlinespace[2pt]
    LoopAhead & {\fontsize{8}{9.6}\selectfont\mbox{351.0}} & {\fontsize{8}{9.6}\selectfont\mbox{$\times$2.87}} & {\fontsize{8}{9.6}\selectfont\mbox{317.7}} & {\fontsize{8}{9.6}\selectfont\mbox{$\times$2.70}} & {\fontsize{8}{9.6}\selectfont\mbox{381.2}} & {\fontsize{8}{9.6}\selectfont\mbox{$\times$3.06}} & {\fontsize{8}{9.6}\selectfont\mbox{368.8}} & {\fontsize{8}{9.6}\selectfont\mbox{$\times$3.02}} & {\fontsize{8}{9.6}\selectfont\mbox{188.2}} & {\fontsize{8}{9.6}\selectfont\mbox{$\times$1.89}} & {\fontsize{8}{9.6}\selectfont\mbox{210.8}} & {\fontsize{8}{9.6}\selectfont\mbox{$\times$1.95}} & {\fontsize{8}{9.6}\selectfont\mbox{229.7}} & {\fontsize{8}{9.6}\selectfont\mbox{$\times$2.17}} & {\fontsize{8}{9.6}\selectfont\mbox{$\times$2.48}} \\
    \addlinespace[2pt]
    \rowcolor{OursRowFill}
    \textbf{\methodname{} (ours)} & {\fontsize{8}{9.6}\selectfont\mbox{\textbf{450.9}}} & {\fontsize{8}{9.6}\selectfont\mbox{\textbf{$\times$3.68}}} & {\fontsize{8}{9.6}\selectfont\mbox{\textbf{514.0}}} & {\fontsize{8}{9.6}\selectfont\mbox{\textbf{$\times$4.37}}} & {\fontsize{8}{9.6}\selectfont\mbox{\textbf{696.8}}} & {\fontsize{8}{9.6}\selectfont\mbox{\textbf{$\times$5.59}}} & {\fontsize{8}{9.6}\selectfont\mbox{\textbf{632.7}}} & {\fontsize{8}{9.6}\selectfont\mbox{\textbf{$\times$5.18}}} & {\fontsize{8}{9.6}\selectfont\mbox{\underline{406.5}}} & {\fontsize{8}{9.6}\selectfont\mbox{\underline{$\times$4.09}}} & {\fontsize{8}{9.6}\selectfont\mbox{\underline{359.6}}} & {\fontsize{8}{9.6}\selectfont\mbox{\underline{$\times$3.33}}} & {\fontsize{8}{9.6}\selectfont\mbox{\underline{442.5}}} & {\fontsize{8}{9.6}\selectfont\mbox{\underline{$\times$4.19}}} & {\fontsize{8}{9.6}\selectfont\mbox{\textbf{$\times$4.29}}} \\
    \midrule
    \multicolumn{16}{@{}l}{\textbf{Ouro-2.6B-Thinking}} \\
    \addlinespace[2pt]
    Standard AR & {\fontsize{8}{9.6}\selectfont\mbox{63.1}} & {\fontsize{8}{9.6}\selectfont\mbox{$\times$1.00}} & {\fontsize{8}{9.6}\selectfont\mbox{59.8}} & {\fontsize{8}{9.6}\selectfont\mbox{$\times$1.00}} & {\fontsize{8}{9.6}\selectfont\mbox{64.2}} & {\fontsize{8}{9.6}\selectfont\mbox{$\times$1.00}} & {\fontsize{8}{9.6}\selectfont\mbox{62.2}} & {\fontsize{8}{9.6}\selectfont\mbox{$\times$1.00}} & {\fontsize{8}{9.6}\selectfont\mbox{50.8}} & {\fontsize{8}{9.6}\selectfont\mbox{$\times$1.00}} & {\fontsize{8}{9.6}\selectfont\mbox{56.2}} & {\fontsize{8}{9.6}\selectfont\mbox{$\times$1.00}} & {\fontsize{8}{9.6}\selectfont\mbox{54.5}} & {\fontsize{8}{9.6}\selectfont\mbox{$\times$1.00}} & {\fontsize{8}{9.6}\selectfont\mbox{$\times$1.00}} \\
    \addlinespace[2pt]
    DFlash-2 & {\fontsize{8}{9.6}\selectfont\mbox{249.7}} & {\fontsize{8}{9.6}\selectfont\mbox{$\times$3.96}} & {\fontsize{8}{9.6}\selectfont\mbox{\underline{292.1}}} & {\fontsize{8}{9.6}\selectfont\mbox{\underline{$\times$4.88}}} & {\fontsize{8}{9.6}\selectfont\mbox{\underline{264.8}}} & {\fontsize{8}{9.6}\selectfont\mbox{\underline{$\times$4.12}}} & {\fontsize{8}{9.6}\selectfont\mbox{\underline{263.8}}} & {\fontsize{8}{9.6}\selectfont\mbox{\underline{$\times$4.24}}} & {\fontsize{8}{9.6}\selectfont\mbox{\textbf{266.2}}} & {\fontsize{8}{9.6}\selectfont\mbox{\textbf{$\times$5.24}}} & {\fontsize{8}{9.6}\selectfont\mbox{\underline{234.7}}} & {\fontsize{8}{9.6}\selectfont\mbox{\underline{$\times$4.18}}} & {\fontsize{8}{9.6}\selectfont\mbox{\underline{279.5}}} & {\fontsize{8}{9.6}\selectfont\mbox{\underline{$\times$5.13}}} & {\fontsize{8}{9.6}\selectfont\mbox{\underline{$\times$4.51}}} \\
    \addlinespace[2pt]
    LoopSpec & {\fontsize{8}{9.6}\selectfont\mbox{188.3}} & {\fontsize{8}{9.6}\selectfont\mbox{$\times$2.98}} & {\fontsize{8}{9.6}\selectfont\mbox{162.0}} & {\fontsize{8}{9.6}\selectfont\mbox{$\times$2.71}} & {\fontsize{8}{9.6}\selectfont\mbox{213.0}} & {\fontsize{8}{9.6}\selectfont\mbox{$\times$3.32}} & {\fontsize{8}{9.6}\selectfont\mbox{205.9}} & {\fontsize{8}{9.6}\selectfont\mbox{$\times$3.31}} & {\fontsize{8}{9.6}\selectfont\mbox{94.0}} & {\fontsize{8}{9.6}\selectfont\mbox{$\times$1.85}} & {\fontsize{8}{9.6}\selectfont\mbox{126.5}} & {\fontsize{8}{9.6}\selectfont\mbox{$\times$2.25}} & {\fontsize{8}{9.6}\selectfont\mbox{112.0}} & {\fontsize{8}{9.6}\selectfont\mbox{$\times$2.06}} & {\fontsize{8}{9.6}\selectfont\mbox{$\times$2.58}} \\
    \addlinespace[2pt]
    Floodgates & {\fontsize{8}{9.6}\selectfont\mbox{222.0}} & {\fontsize{8}{9.6}\selectfont\mbox{$\times$3.52}} & {\fontsize{8}{9.6}\selectfont\mbox{201.1}} & {\fontsize{8}{9.6}\selectfont\mbox{$\times$3.36}} & {\fontsize{8}{9.6}\selectfont\mbox{183.9}} & {\fontsize{8}{9.6}\selectfont\mbox{$\times$2.86}} & {\fontsize{8}{9.6}\selectfont\mbox{174.6}} & {\fontsize{8}{9.6}\selectfont\mbox{$\times$2.81}} & {\fontsize{8}{9.6}\selectfont\mbox{164.1}} & {\fontsize{8}{9.6}\selectfont\mbox{$\times$3.23}} & {\fontsize{8}{9.6}\selectfont\mbox{153.8}} & {\fontsize{8}{9.6}\selectfont\mbox{$\times$2.74}} & {\fontsize{8}{9.6}\selectfont\mbox{177.2}} & {\fontsize{8}{9.6}\selectfont\mbox{$\times$3.25}} & {\fontsize{8}{9.6}\selectfont\mbox{$\times$3.10}} \\
    \addlinespace[2pt]
    LoopAhead & {\fontsize{8}{9.6}\selectfont\mbox{\underline{249.8}}} & {\fontsize{8}{9.6}\selectfont\mbox{\underline{$\times$3.96}}} & {\fontsize{8}{9.6}\selectfont\mbox{212.6}} & {\fontsize{8}{9.6}\selectfont\mbox{$\times$3.56}} & {\fontsize{8}{9.6}\selectfont\mbox{244.8}} & {\fontsize{8}{9.6}\selectfont\mbox{$\times$3.81}} & {\fontsize{8}{9.6}\selectfont\mbox{219.8}} & {\fontsize{8}{9.6}\selectfont\mbox{$\times$3.53}} & {\fontsize{8}{9.6}\selectfont\mbox{126.3}} & {\fontsize{8}{9.6}\selectfont\mbox{$\times$2.49}} & {\fontsize{8}{9.6}\selectfont\mbox{145.0}} & {\fontsize{8}{9.6}\selectfont\mbox{$\times$2.58}} & {\fontsize{8}{9.6}\selectfont\mbox{146.7}} & {\fontsize{8}{9.6}\selectfont\mbox{$\times$2.69}} & {\fontsize{8}{9.6}\selectfont\mbox{$\times$3.18}} \\
    \addlinespace[2pt]
    \rowcolor{OursRowFill}
    \textbf{\methodname{} (ours)} & {\fontsize{8}{9.6}\selectfont\mbox{\textbf{366.2}}} & {\fontsize{8}{9.6}\selectfont\mbox{\textbf{$\times$5.80}}} & {\fontsize{8}{9.6}\selectfont\mbox{\textbf{389.2}}} & {\fontsize{8}{9.6}\selectfont\mbox{\textbf{$\times$6.51}}} & {\fontsize{8}{9.6}\selectfont\mbox{\textbf{544.2}}} & {\fontsize{8}{9.6}\selectfont\mbox{\textbf{$\times$8.48}}} & {\fontsize{8}{9.6}\selectfont\mbox{\textbf{457.5}}} & {\fontsize{8}{9.6}\selectfont\mbox{\textbf{$\times$7.36}}} & {\fontsize{8}{9.6}\selectfont\mbox{\underline{253.8}}} & {\fontsize{8}{9.6}\selectfont\mbox{\underline{$\times$5.00}}} & {\fontsize{8}{9.6}\selectfont\mbox{\textbf{275.7}}} & {\fontsize{8}{9.6}\selectfont\mbox{\textbf{$\times$4.91}}} & {\fontsize{8}{9.6}\selectfont\mbox{\textbf{307.0}}} & {\fontsize{8}{9.6}\selectfont\mbox{\textbf{$\times$5.63}}} & {\fontsize{8}{9.6}\selectfont\mbox{\textbf{$\times$6.13}}} \\
    \midrule
    \multicolumn{16}{@{}l}{\textbf{Dory1.0-4B}} \\
    \addlinespace[2pt]
    Standard AR & {\fontsize{8}{9.6}\selectfont\mbox{85.7}} & {\fontsize{8}{9.6}\selectfont\mbox{$\times$1.00}} & {\fontsize{8}{9.6}\selectfont\mbox{85.5}} & {\fontsize{8}{9.6}\selectfont\mbox{$\times$1.00}} & {\fontsize{8}{9.6}\selectfont\mbox{86.7}} & {\fontsize{8}{9.6}\selectfont\mbox{$\times$1.00}} & {\fontsize{8}{9.6}\selectfont\mbox{87.0}} & {\fontsize{8}{9.6}\selectfont\mbox{$\times$1.00}} & {\fontsize{8}{9.6}\selectfont\mbox{83.7}} & {\fontsize{8}{9.6}\selectfont\mbox{$\times$1.00}} & {\fontsize{8}{9.6}\selectfont\mbox{83.9}} & {\fontsize{8}{9.6}\selectfont\mbox{$\times$1.00}} & {\fontsize{8}{9.6}\selectfont\mbox{83.8}} & {\fontsize{8}{9.6}\selectfont\mbox{$\times$1.00}} & {\fontsize{8}{9.6}\selectfont\mbox{$\times$1.00}} \\
    \addlinespace[2pt]
    DFlash-2 & {\fontsize{8}{9.6}\selectfont\mbox{\underline{288.2}}} & {\fontsize{8}{9.6}\selectfont\mbox{\underline{$\times$3.36}}} & {\fontsize{8}{9.6}\selectfont\mbox{\underline{298.8}}} & {\fontsize{8}{9.6}\selectfont\mbox{\underline{$\times$3.49}}} & {\fontsize{8}{9.6}\selectfont\mbox{\underline{295.1}}} & {\fontsize{8}{9.6}\selectfont\mbox{\underline{$\times$3.40}}} & {\fontsize{8}{9.6}\selectfont\mbox{\underline{262.4}}} & {\fontsize{8}{9.6}\selectfont\mbox{\underline{$\times$3.02}}} & {\fontsize{8}{9.6}\selectfont\mbox{\underline{264.4}}} & {\fontsize{8}{9.6}\selectfont\mbox{\underline{$\times$3.16}}} & {\fontsize{8}{9.6}\selectfont\mbox{\underline{215.8}}} & {\fontsize{8}{9.6}\selectfont\mbox{\underline{$\times$2.57}}} & {\fontsize{8}{9.6}\selectfont\mbox{\underline{249.6}}} & {\fontsize{8}{9.6}\selectfont\mbox{\underline{$\times$2.98}}} & {\fontsize{8}{9.6}\selectfont\mbox{\underline{$\times$3.13}}} \\
    \addlinespace[2pt]
    LoopSpec & {\fontsize{8}{9.6}\selectfont\mbox{174.8}} & {\fontsize{8}{9.6}\selectfont\mbox{$\times$2.04}} & {\fontsize{8}{9.6}\selectfont\mbox{172.6}} & {\fontsize{8}{9.6}\selectfont\mbox{$\times$2.02}} & {\fontsize{8}{9.6}\selectfont\mbox{180.4}} & {\fontsize{8}{9.6}\selectfont\mbox{$\times$2.08}} & {\fontsize{8}{9.6}\selectfont\mbox{178.3}} & {\fontsize{8}{9.6}\selectfont\mbox{$\times$2.05}} & {\fontsize{8}{9.6}\selectfont\mbox{156.5}} & {\fontsize{8}{9.6}\selectfont\mbox{$\times$1.87}} & {\fontsize{8}{9.6}\selectfont\mbox{157.3}} & {\fontsize{8}{9.6}\selectfont\mbox{$\times$1.87}} & {\fontsize{8}{9.6}\selectfont\mbox{157.6}} & {\fontsize{8}{9.6}\selectfont\mbox{$\times$1.88}} & {\fontsize{8}{9.6}\selectfont\mbox{$\times$1.97}} \\
    \addlinespace[2pt]
    \rowcolor{OursRowFill}
    \textbf{\methodname{} (ours)} & {\fontsize{8}{9.6}\selectfont\mbox{\textbf{357.3}}} & {\fontsize{8}{9.6}\selectfont\mbox{\textbf{$\times$4.17}}} & {\fontsize{8}{9.6}\selectfont\mbox{\textbf{358.5}}} & {\fontsize{8}{9.6}\selectfont\mbox{\textbf{$\times$4.19}}} & {\fontsize{8}{9.6}\selectfont\mbox{\textbf{380.0}}} & {\fontsize{8}{9.6}\selectfont\mbox{\textbf{$\times$4.38}}} & {\fontsize{8}{9.6}\selectfont\mbox{\textbf{338.2}}} & {\fontsize{8}{9.6}\selectfont\mbox{\textbf{$\times$3.89}}} & {\fontsize{8}{9.6}\selectfont\mbox{\textbf{293.5}}} & {\fontsize{8}{9.6}\selectfont\mbox{\textbf{$\times$3.51}}} & {\fontsize{8}{9.6}\selectfont\mbox{\textbf{251.3}}} & {\fontsize{8}{9.6}\selectfont\mbox{\textbf{$\times$3.00}}} & {\fontsize{8}{9.6}\selectfont\mbox{\textbf{277.5}}} & {\fontsize{8}{9.6}\selectfont\mbox{\textbf{$\times$3.31}}} & {\fontsize{8}{9.6}\selectfont\mbox{\textbf{$\times$3.75}}} \\
    \bottomrule
  \end{tabular}
\end{table*}

\subsection{Experimental Setup}
\label{sec:eval_setup}

\paragraph{Models.}
We evaluate ByteDance's model-wise looped LMs, Ouro-1.4B/2.6B-Thinking~\citep{zhu2025scaling}, and NVIDIA's block-wise looped LM, Dory1.0-4B~\citep{fishman2026dory1}. All three models use $R=4$.
We also evaluate the variable-loop version of Inkling-2-Mini~\citep{inkling2mini}, a 27B-A3B block-wise looped MoE model from Thinking Machines Lab.
Additional results on Nanbeige4.2-3B~\citep{lab2026nanbeige4}, another model-wise looped LM with $R=2$, are provided in \cref{app:other_model_family}.

\paragraph{Benchmarks.}
Our Core suite evaluates mathematical reasoning on GSM8K~\citep{cobbe2021training} and
MATH-500~\citep{hendrycks2021measuring}, and code generation on HumanEval+~\citep{chen2021evaluating} and MBPP+~\citep{austin2021program}, with an 8K-token budget.
Our Hard suite includes AIME24/25~\citep{aime24,aime25}, GPQA-Diamond~\citep{rein2023gpqa}, and OlympiadBench~\citep{he2024olympiadbench}, with a 32K-token budget.

\paragraph{Baselines.}
We use the vLLM serving engine~\citep{kwon2023efficient} as our default inference backend.
We compare \methodname{} with standard AR, DFlash-2~\citep{inco2026dflash2} (standard SD), and our vLLM reimplementation of LoopSpec~\citep{cho2026loopspec} (depth-axis SD).
\methodname{} uses the same drafter architecture as DFlash-2.

We also evaluate Floodgates~\citep{suleymanzade2026looped} and LoopAhead~\citep{liu2026loopahead} on Ouro as early-loop multi-token drafting baselines.
We use the authors' engine for Floodgates, which ran faster than our vLLM port, and an optimized vLLM reimplementation of LoopAhead.

\paragraph{Evaluation settings and metrics.}
We measure decoding throughput (tokens/s) on an H100 NVL GPU at batch size 1 under both greedy decoding and sampling.
Sampling uses $T=0.6$ and top-$p=0.95$, a widely used setting~\citep{guo2025deepseek}. We use a block size of $k=16$.
LoopSpec and \methodname{} use readout loops $(r_1,r_2)=(1,2)$.
For experiments with KV cache sharing, we set $W=64$, sufficient to cover the maximum in-flight span of $R \times k=64$ tokens.
Repetition can increase measured SD speedups, so we exclude capped responses with highly repetitive endings from the main throughput results.

\paragraph{Model adaptation and drafter training.}
We adapt the Ouro models for KV cache sharing with one epoch of training on 128M tokens from OpenThoughts3~\citep{guha2026openthoughts}.
% This takes 3.4--6.7 hours on four H100 GPUs.
Dory1.0-4B is robust to last-loop KV cache sharing, so we apply it without additional model adaptation.
We train the block drafters using Speculators~\citep{speculators2025}, building on their original training recipes.
Training details are given in
\cref{app:shared_kv_distillation,app:depth_conditioned_drafter}.

\subsection{Decoding Performance}
\label{sec:eval_decoding_perf}

We first compare decoding throughput with all methods using \emph{per-loop KV caches}.
Even without KV cache sharing, \methodname{} achieves the highest mean throughput speedups on all three models for both greedy decoding and sampling.

\vspace{-1mm}
\paragraph{Greedy decoding.}
\Cref{tab:greedy_throughput} shows that \methodname{} achieves speedups of $4.64$--$8.44\times$ over standard AR and $1.13$--$1.47\times$ over DFlash-2, leading on all seven benchmarks for Ouro-2.6B and Dory1.0-4B.
On Ouro-1.4B, DFlash-2 leads on the three Hard benchmarks, highlighting how per-loop KV reads can slow down depth-concurrent execution at long context lengths (\cref{fig:motivation}).
LoopSpec achieves the smallest speedups among the SD baselines, as it drafts one token at a time from early-loop readouts for depth overlap.
Floodgates and LoopAhead achieve higher average speedups than LoopSpec on Ouro by drafting multiple tokens, but standard SD (DFlash-2) is still faster.
\methodname{} exploits parallelism along both the token and depth axes while taking advantage of strong block drafters.

\vspace{-1mm}
\paragraph{Sampling.}
\Cref{tab:sampling_throughput} shows similar trends under sampling, with lower overall speedups than greedy decoding.
This is consistent with prior observations that sampling generally lowers draft acceptance~\citep{ouyang2024temperature}.
\methodname{} achieves speedups of $3.75$--$6.13\times$ over standard AR and $1.05$--$1.36\times$ over DFlash-2, the strongest baseline.

\begin{figure}[t]
  \centering
  \includegraphics[width=\linewidth,trim=0 6bp 0 0,clip]{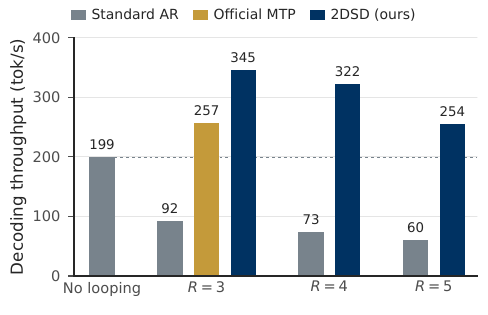}
  \caption{Mean greedy decoding throughput on Inkling-2-Mini (27B-A3B), averaged over the seven benchmarks.
  \methodname{} achieves $3.71$--$4.38\times$ over same-$R$ AR, beating official MTP ($R=3$) and no-loop AR (dashed).}
  \label{fig:inkling-variable-loop}
\end{figure}

\paragraph{Variable-loop decoding on Inkling-2-Mini.}
\methodname{} also scales well to a recent 27B-A3B looped MoE, the variable-loop version of Inkling-2-Mini.
\Cref{fig:inkling-variable-loop} shows that \methodname{} achieves a $1.34\times$ speedup over official MTP at $R=3$ and decodes faster than no-loop AR at $R=3,4,5$.
We train a single DFlash-2 drafter at $R=3$ using our drafter training recipe (\cref{sec:two_dimensional_speculation}), and it remains effective at $R=4$ and $R=5$ without retraining.
Benchmark-level greedy and sampling results are given in \cref{app:inkling_variable_loop}.

\subsection{Last-Loop KV Cache Sharing}
\label{sec:eval_kvcache_sharing}

We next show that last-loop KV cache sharing in \methodname{} largely preserves model quality with adaptation where needed, while improving decoding throughput and reducing peak GPU memory.

\paragraph{Generation quality with KV cache sharing.}
\begin{table}[t]
  \caption{Generation quality with KV cache sharing, applied without adaptation or after adaptation.
  Mean accuracy (\%) on Core (greedy, 8K) and Hard (sampling, 32K) benchmarks.}
  \label{tab:adaptation_quality}
  \centering
  \small
  \definecolor{OursRowFill}{HTML}{EAF2F6}
  \setlength{\tabcolsep}{0pt}
  \newcommand{\qualityrowstrut}{\rule{0pt}{\dimexpr\ht\strutbox+1pt\relax}}
  \begin{tabular}{@{}p{0.56\columnwidth}>{\centering\arraybackslash}p{0.22\columnwidth}>{\centering\arraybackslash}p{0.22\columnwidth}@{}}
    \toprule
    \multirow{2}{*}[-2.4pt]{Variant} & \multicolumn{2}{c}{Accuracy (\%)} \\
    \cmidrule(lr){2-3}
     & Core & Hard \\
    \midrule
    \multicolumn{3}{@{}l}{\textbf{Ouro-1.4B-Thinking}} \\
    \addlinespace[2pt]
    \qualityrowstrut Native & 76.03 & 50.95 \\
    \qualityrowstrut Training-free KV sharing & 73.75 & 45.49 \\
    \rowcolor{OursRowFill}
    \qualityrowstrut KV sharing after adaptation & 76.17 & 49.41 \\
    \midrule
    \multicolumn{3}{@{}l}{\textbf{Ouro-2.6B-Thinking}} \\
    \addlinespace[2pt]
    \qualityrowstrut Native & 76.92 & 58.49 \\
    \qualityrowstrut Training-free KV sharing & 76.34 & 51.36 \\
    \rowcolor{OursRowFill}
    \qualityrowstrut KV sharing after adaptation & 79.02 & 57.06 \\
    \midrule
    \multicolumn{3}{@{}l}{\textbf{Dory1.0-4B}} \\
    \addlinespace[2pt]
    \qualityrowstrut Native & 78.81 & 76.34 \\
    \rowcolor{OursRowFill}
    \qualityrowstrut Training-free KV sharing & 79.55 & 77.06 \\
    \bottomrule
  \end{tabular}
\end{table}

\Cref{tab:adaptation_quality} shows the effect of last-loop KV cache sharing on generation quality.
Training-free sharing reduces accuracy on the Ouro models, particularly on the 32K Hard suite.
With our lightweight model adaptation, sharing maintains or improves quality on the 8K Core suite and keeps 32K Hard performance close to the native Ouro models.
Adaptation takes only 3.4--6.7 hours on 4 H100 GPUs.
Dory1.0-4B maintains quality under last-loop KV cache sharing without additional model adaptation.
% Benchmark-level scores for both model families and adaptation ablations for Ouro are provided in \cref{app:quality_breakdown,app:kv_sharing_ablations}, respectively.

\paragraph{Decoding speedup with KV cache sharing.}
\begin{table}[t]
  \caption{Decoding speedup over standard AR with and without KV sharing, averaged over seven benchmarks. With sharing enabled, \methodname{} reaches $9.0\times$ (greedy) and $6.7\times$ (sampling).}
  \label{tab:2dsd_kv_sharing}
  \centering
  \small
  \definecolor{OursRowFill}{HTML}{EAF2F6}
  \setlength{\tabcolsep}{4.5pt}
  \begin{tabular}{llcccc}
    \toprule
    \multirow{2}{*}[-2.4pt]{Model} & \multirow{2}{*}[-2.4pt]{Method} & \multicolumn{2}{c}{Greedy} & \multicolumn{2}{c}{Sampling} \\
    \cmidrule(lr){3-4}\cmidrule(lr){5-6}
    & & w/o & w/ & w/o & w/ \\
    \midrule
    \multirow{3}{*}{Ouro-1.4B}
      & DFlash-2 & $5.47\times$ & $4.99\times$ & $4.07\times$ & $3.94\times$ \\
      & LoopSpec & $2.55\times$ & $3.14\times$ & $2.26\times$ & $2.75\times$ \\
    \rowcolor{OursRowFill}
    \cellcolor{white} & \methodname{} & $6.20\times$ & $\mathbf{6.36}\times$ & $4.29\times$ & $\mathbf{4.46}\times$ \\
    \addlinespace[4pt]
    \multirow{3}{*}{Ouro-2.6B}
      & DFlash-2 & $5.74\times$ & $5.28\times$ & $4.51\times$ & $4.47\times$ \\
      & LoopSpec & $2.69\times$ & $3.50\times$ & $2.58\times$ & $3.20\times$ \\
    \rowcolor{OursRowFill}
    \cellcolor{white} & \methodname{} & $8.44\times$ & $\mathbf{8.98}\times$ & $6.13\times$ & $\mathbf{6.65}\times$ \\
    \addlinespace[4pt]
    \multirow{3}{*}{Dory1.0-4B}
      & DFlash-2 & $3.59\times$ & $3.48\times$ & $3.13\times$ & $3.04\times$ \\
      & LoopSpec & $2.13\times$ & $2.22\times$ & $1.97\times$ & $2.05\times$ \\
    \rowcolor{OursRowFill}
    \cellcolor{white} & \methodname{} & $4.64\times$ & $\mathbf{4.90}\times$ & $3.75\times$ & $\mathbf{3.93}\times$ \\
    \bottomrule
  \end{tabular}
\end{table}

\Cref{tab:2dsd_kv_sharing} shows that sharing slightly reduces mean throughput for DFlash-2 while improving it for \methodname{} and LoopSpec.
In DFlash-2, target loops execute sequentially, so each loop still reads the shared cache separately.
Managing the shared cache and per-loop local window also adds a small overhead.
In \methodname{} and LoopSpec, however, sharing amortizes KV cache reads across loops during depth-concurrent execution, improving mean throughput by up to 8.5\% and 30.2\%, respectively.
Both methods generally benefit more from KV cache sharing on the 32K Hard suite than on the 8K Core suite (\cref{app:dec_speedup_kv_sharing}).

\paragraph{Speedup across context lengths.}
\begin{figure}[t]
  \centering
  \captionsetup{skip=0.54mm}
  \includegraphics[width=\linewidth]{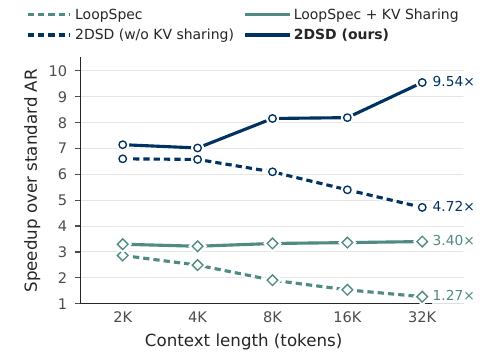}
  \caption{Greedy decoding speedup over standard AR on Ouro-2.6B-Thinking. Last-loop KV
  cache sharing both reduces memory footprint and sustains SD speedup
  at long context lengths.}
  \label{fig:context-sharing-main}
\end{figure}

To further examine the effect of KV cache sharing, we evaluate decoding speedup as context length increases from 2K to 32K (\cref{fig:context-sharing-main}).
Without sharing, speedups over standard AR on Ouro-2.6B drop from $2.86\times$ to $1.27\times$ for LoopSpec and from $6.60\times$ to $4.72\times$ for \methodname{}.
With sharing, LoopSpec's speedup stays near $3.4\times$, while \methodname{}'s speedup rises from $7.14\times$ to $9.54\times$.
KV cache sharing and blockwise verification amortize KV reads across loops and tokens, so \methodname{} slows less than standard AR as context grows.

\paragraph{Peak GPU memory.}
\begin{figure}[t]
  \centering
  \includegraphics[width=\linewidth]{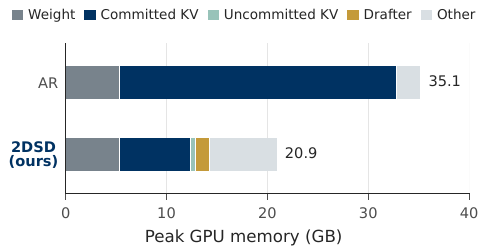}
  \caption{Peak GPU memory on Ouro-2.6B-Thinking at 16K context.
   2DSD uses much less KV memory and decodes faster.
  }
  \label{fig:peak-gpu-memory}
\end{figure}

\Cref{fig:peak-gpu-memory} shows that \methodname{} reduces total peak GPU memory from 35.1 GB under standard AR to 20.9 GB, largely by shrinking the committed KV cache from 27.4 GB to 7.1 GB through sharing.
The additional memory includes KV cache for in-flight tokens, drafter weights and KV cache, and runtime overhead from buffers, CUDA graphs, and allocator reservations.

\subsection{Analysis and Ablations}
\label{sec:eval_analysis}

\paragraph{Drafter architectures.}
\begin{table}[t]
  \caption{Greedy decoding speedup of \methodname{} with different drafter architectures on Inkling-2-Mini across loop counts.
  2DSD supports multiple drafter architectures and achieves higher throughput with stronger drafters.
  }
  \label{tab:inkling_drafter_architectures}
  \centering
  \small
  \setlength{\tabcolsep}{0pt}
  \begin{tabular}{@{}p{.25\columnwidth}*{3}{>{\centering\arraybackslash}p{.25\columnwidth}}@{}}
    \toprule
    Architecture & $R=3$ & $R=4$ & $R=5$ \\
    \midrule
    DFlash & $\times$3.00 & $\times$3.42 & $\times$3.28 \\
    DSpark & $\times$3.54 & $\times$4.21 & $\times$4.04 \\
    DFlash-2 & $\times$3.71 & $\times$4.38 & $\times$4.20 \\
    \bottomrule
  \end{tabular}
\end{table}

\methodname{} works well with different block drafters, DFlash~\citep{chen2026dflash}, DSpark~\citep{cheng2026dspark}, and DFlash-2~\citep{inco2026dflash2} (\Cref{tab:inkling_drafter_architectures}).
Speedups are geometric means over seven benchmarks relative to official-engine AR at the same $R$.
All three drafters are trained at $R=3$ and remain effective at $R=4$ and $R=5$ without retraining.
At $R=3$, switching from DFlash to DFlash-2 raises speedup from $3.00\times$ to $3.71\times$, showing how \methodname{} can benefit from future drafter improvements.

\paragraph{Two-dimensional SD ablations.}
\begin{figure}[t]
  \centering
  \captionsetup{skip=1mm}
  \includegraphics[width=\linewidth]{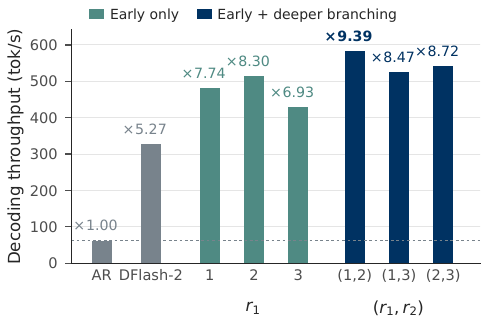}
  \caption{Greedy decoding throughput (bars) and speedup over AR (labels) in \methodname{} on Ouro-2.6B-Thinking. Deeper branching is fastest at \mbox{$(r_1,r_2)=(1,2)$}.}
  \label{fig:readout_ablations}
\end{figure}

\Cref{fig:readout_ablations} compares early-only drafting with deeper branching at different $r_1$ and $r_2$ under greedy decoding.
On Ouro-2.6B, early-only drafting reaches roughly $8\times$ for $r_1=1$ or $2$, but drops to $6.93\times$ at $r_1=3$, where later drafting leaves less depth to overlap.
Deeper branching at $(r_1,r_2)=(1,2)$ achieves the highest speedup of $9.39\times$.
This gain over early-only drafting shows that the additional token commits outweigh the cost of drafting and processing extra candidate branches.
We analyze this tradeoff across models in \cref{app:sd_drafter_diagnostics}.

\paragraph{Speedup across GPU platforms.}
\begin{table}[t]
  \caption{Mean greedy decoding speedup over standard AR on Core benchmarks. \methodname{} consistently outperforms both SD baselines on all three models across L40S and A100 SXM.}
  \label{tab:hardware_speedup}
  \centering
  \small
  \definecolor{OursRowFill}{HTML}{EAF2F6}
  \setlength{\tabcolsep}{0pt}
  \renewcommand{\arraystretch}{1.05}
  \begin{tabular}{@{}>{\raggedright\arraybackslash}m{0.43\columnwidth}*{3}{>{\centering\arraybackslash}m{0.19\columnwidth}}@{}}
    \toprule
    \multirow{2}{*}[-7pt]{Method} & \multicolumn{3}{c}{Speedup ($\times$)} \\
    \cmidrule(lr){2-4}
    & {\footnotesize\shortstack{Ouro-1.4B\\-Thinking}} & {\footnotesize\shortstack{Ouro-2.6B\\-Thinking}} & {\footnotesize\shortstack{Dory1.0\\-4B}} \\
    \midrule
    \multicolumn{4}{@{}l}{\textbf{L40S}} \\
    \addlinespace[2pt]
    DFlash-2 & \underline{\mbox{$\times$4.94}} & \underline{\mbox{$\times$4.86}} & \underline{\mbox{$\times$3.77}} \\
    LoopSpec + KV sharing & \mbox{$\times$2.71} & \mbox{$\times$3.20} & \mbox{$\times$2.33} \\
    \rowcolor{OursRowFill}
    \textbf{\methodname{} (ours)} & \textbf{\mbox{$\times$7.05}} & \textbf{\mbox{$\times$10.58}} & \textbf{\mbox{$\times$5.89}} \\
    \addlinespace[1pt]
    \midrule
    \multicolumn{4}{@{}l}{\textbf{A100 SXM}} \\
    \addlinespace[2pt]
    DFlash-2 & \underline{\mbox{$\times$5.25}} & \underline{\mbox{$\times$4.80}} & \underline{\mbox{$\times$3.71}} \\
    LoopSpec + KV sharing & \mbox{$\times$3.17} & \mbox{$\times$3.14} & \mbox{$\times$2.38} \\
    \rowcolor{OursRowFill}
    \textbf{\methodname{} (ours)} & \textbf{\mbox{$\times$6.00}} & \textbf{\mbox{$\times$9.18}} & \textbf{\mbox{$\times$5.73}} \\
    \addlinespace[1pt]
    \bottomrule
  \end{tabular}
\end{table}

On L40S and A100 SXM, \methodname{} achieves decoding speedups of $5.73$--$10.58\times$ over standard AR and consistently outperforms both SD baselines (\cref{tab:hardware_speedup}).
LoopSpec and \methodname{} use the same last-loop KV cache sharing policy.
These results show that its gains extend beyond the H100 used in our main evaluation.

\section{Discussion}
\label{sec:discussion}

\paragraph{When \methodname{} is most effective.}
The gains from \methodname{} depend on block drafter quality, the accuracy of early-loop readouts, and the depth remaining after early-loop drafting.
DFlash-2 outperforms \methodname{} on Nanbeige4.2-3B ($R=2$), where first-loop readouts are less informative and only one loop remains for overlap (\cref{app:other_model_family}).
Models trained with intermediate-loop supervision, as in Ouro~\citep{zhu2025scaling}, or with varying loop counts~\citep{geiping2025scaling,inkling2mini} may yield more informative early-loop readouts and thus be promising targets for \methodname{}.

\paragraph{Training for KV sharing.}
We adapt pretrained looped LMs for last-loop KV cache sharing using only one epoch of self-distillation on 128M tokens. Future work can extend this distillation to larger datasets spanning more domains.
Recent models such as Dory1.0-4B~\citep{fishman2026dory1} maintain model quality under last-loop KV cache sharing without additional adaptation.
Another direction would be to encourage such robustness during pretraining.

\paragraph{Adaptive speculation.}
A possible extension is to dynamically select block size $k$, the number of readouts, and their depths $r_i$ based on early-readout signals and available compute.
These choices can balance expected token commits against the extra computation for drafting and branching.
\section{Conclusion}
\label{sec:conclusion}

We present \methodname{}, which combines token- and depth-axis speculation in looped LMs and supports multiple block drafter architectures.
\methodname{} achieves higher mean throughput than DFlash-2 on both Ouro models and Dory1.0-4B under greedy decoding and sampling.
On the 27B-A3B Inkling-2-Mini, a single drafter remains effective across loop counts without retraining.
Last-loop KV cache sharing further improves throughput and reduces peak GPU memory while largely preserving model quality.

\ificmlshowauthors
  \section*{Acknowledgements}

We acknowledge gracious support from Furiosa AI, Apple, NVIDIA, Macronix, and Panasonic. 
Furthermore, we appreciate support from Google Cloud, the Google TRC team, and specifically Jonathan Caton, Divy Thakkar, and Prof. David Patterson.
Prof. Keutzer’s lab is also sponsored by funding through BDD and BAIR. 
We also acknowledge support by the Director, Office of Science, Office of Advanced Scientific Computing Research, of the U.S. Department of Energy under
Contract No. DE-AC02-05CH11231. Michael W. Mahoney acknowledges
DARPA, NSF, the DOE Competitive Portfolios grant, and
the DOE SciGPT grant. Our conclusions do not necessarily
reflect the position or the policy of our sponsors, and no
official endorsement should be inferred.
\fi

\ifdefined\isaccepted
  \section*{Impact Statement}

\tbd{Discuss the potential broader impact, ethical aspects, and societal
consequences of this work, as required by ICML.}

\fi

\bibliographystyle{icml2026}
\bibliography{main}

\appendix
\crefalias{section}{appendix}
\crefalias{subsection}{subappendix}
\crefalias{subsubsection}{subsubappendix}
\clearpage
\onecolumn

\section{Depth-Axis Speculative Decoding Across Context Lengths}
\label{app:acceptance}

\begin{figure}[htbp]
  \centering
  \begin{subfigure}[t]{0.48\textwidth}
    \vspace{0pt}
    \centering
    \parbox[t][0.677\linewidth][t]{\linewidth}{%
      \includegraphics[width=\linewidth]{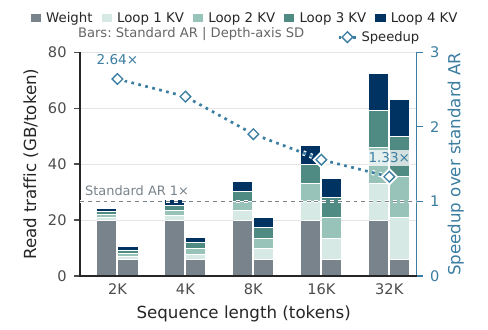}}
    \caption{}
    \label{fig:prelim-2p6b}
  \end{subfigure}\hfill
  \begin{subfigure}[t]{0.48\textwidth}
    \vspace{0pt}
    \centering
    \parbox[t][0.677\linewidth][b]{\linewidth}{%
      \includegraphics[width=\linewidth]{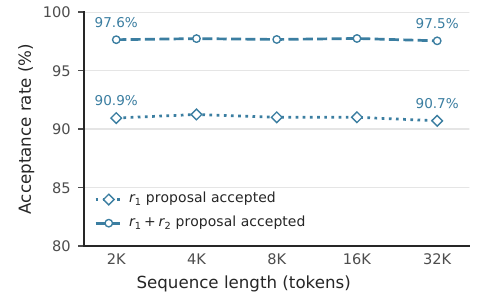}}
    \caption{}
    \label{fig:acceptance-2p6b}
  \end{subfigure}
  \caption{On Ouro-2.6B-Thinking, (a) compares depth-axis SD (LoopSpec) with standard AR in read traffic and decoding speedup, and (b) shows LoopSpec's proposal acceptance rates. Acceptance rates remain nearly constant as context grows, while per-loop KV cache read traffic increases and decoding speedup declines.}
  \label{fig:preliminary-appendix}
\end{figure}

\paragraph{Setting.}
We compare standard AR with LoopSpec~\citep{cho2026loopspec}
across context lengths.
The $r_1$ curve reports the fraction of all committed decode tokens selected from the early proposal at final verification; $r_1+r_2$ includes either the early proposal or the deeper proposal.
At each length, we exclude a prompt from both methods if either output is repetitive.

\paragraph{Results.}
\Cref{fig:preliminary-appendix} complements the Ouro-1.4B analysis in \cref{sec:kv_sharing} with results for Ouro-2.6B.
Without KV cache sharing, depth-concurrent execution amortizes weight reads (gray), but each active loop reads a separate KV cache (teal/navy), whose size grows with context length.
On Ouro-2.6B, speedup falls from $2.64\times$ at 2K to $1.33\times$
at 32K despite nearly constant acceptance rates.
Stable proposal acceptance indicates that this loss of speedup comes from growing KV cache read overhead in depth-concurrent execution, rather than increasing proposal--target mismatch.

\section{Detailed Two-Dimensional SD Algorithm}
\label{app:2dsd_algorithm}

\paragraph{Notation.}
Let $x$ be the committed prefix and $\mathcal T$ the tree of candidate prefixes.
Each $X\in\mathcal T$ is a prefix extending $x$ by zero or more proposed tokens.
The symbol $\Vert$ denotes concatenation: $X\Vert v$ is the prefix obtained by appending token $v$ to $X$.
For example, a block with anchor $a$ and drafts $y_1,y_2$ after $x$ adds the prefixes $x\Vert a$, $x\Vert a\Vert y_1$, and $x\Vert a\Vert y_1\Vert y_2$ to $\mathcal T$.
The counter $d(X)$ counts the recurrent loops completed by the last token in $X$, starting at $0$ for a new candidate and increasing by one per target call up to $R$.
$Q_{X\Vert v}$ records the proposal distribution for selecting $v$ after $X$.
During early review at $r_1$, we record the main next-token candidate selected after $X$ as $y_{m,X}$.
The prompt length is $n$, and $\textsc{Stop}(x)$ checks for EOS or the output-token limit.

\paragraph{High-level flow.}
\Cref{alg:2dsd} combines last-loop cascade verification, block review, and deeper branching in a single decoding loop.
Each target call advances unfinished candidates by one loop.
For block-wise looping, the target call also executes the preceding non-recurrent layers for new tokens and the following non-recurrent layers when producing a readout.
Final verification commits consecutive tokens while $p_R(\cdot\mid x)$ is available and prunes incompatible candidate paths.
The remaining candidates undergo early review at $r_1$ and gated deeper branching at $r_2$, using the subroutines in \cref{alg:2dsd_subroutines}.

\begin{algorithm}[!t]
  \caption{Full two-dimensional SD mechanism.
  Subroutines are defined in \cref{alg:2dsd_subroutines}.}
  \label{alg:2dsd}
  \small
  \setboolean{ALC@noend}{false}
  \begin{algorithmic}[1]
    \REQUIRE $x_{\le n}, R, k, r_1, r_2$
    \ENSURE $x_{>n}$
    \STATE $x\gets x_{\le n};\quad\mathcal T\gets\textsc{Prefill}(x)$ \COMMENT{Prefill the prompt}
    \STATE $P\gets p_R(\cdot\mid x);\quad a\sim P$
    \STATE $\textsc{DraftBlock}(\mathcal T,x,a,P,k-1,\mathrm{main})$
    \STATE $x\gets x\mathbin\Vert a$
    \WHILE{$\neg\textsc{Stop}(x)$}
      \STATE Advance all $X\in\mathcal T$ with $d(X)<R$ by one loop in a single target call
      \WHILE[Verify consecutive positions at loop $R$]{$p_R(\cdot\mid x)\text{ available}\ \land\ \neg\textsc{Stop}(x)$}
        \STATE $P\gets p_R(\cdot\mid x)$
        \STATE $y\gets\textsc{CascadeVerify}(P,\mathcal T,x)$ \COMMENT{Verify next-token candidates}
        \IF[No existing candidate for $y$, draft a new branch]{$x\mathbin\Vert y\notin\mathcal T$}
          \STATE $\textsc{DraftBlock}(\mathcal T,x,y,P,k-1,\mathrm{main})$
        \ENDIF
        \STATE $\mathcal T\gets\{X\in\mathcal T:X\text{ begins with }x\mathbin\Vert y\}$ \COMMENT{Prune incompatible branches}
        \STATE $x\gets x\mathbin\Vert y$
      \ENDWHILE
      \IF{$\textsc{Stop}(x)$}
        \STATE \textbf{break}
      \ENDIF
      \FORALL[Deeper branching]{$X\in\mathcal T$ newly reaching $d(X)=r_2$ where drafting is enabled on entry and $y_{m,X}$ exists}
        \STATE $y_{m,X}\gets$ early-loop proposed token after $X$
        \STATE $z\gets\arg\max_y p_{r_2}(y\mid X)$
        \IF[Gate in \cref{eq:2dsd_gate}]{$z\ne y_{m,X}$}
          \IF[Promote and review the suffix]{$X\mathbin\Vert z\in\mathcal T$ is a frozen candidate with recorded suffix tokens $F$}
            \STATE $\textsc{ReviewAndDraftBlock}(\mathcal T,X\mathbin\Vert z,F,r_2,k)$
          \ELSE
            \STATE $w\gets[p_{r_2}(\cdot\mid X)-p_{r_1}(\cdot\mid X)]_+$ \COMMENT{Residual weights}
            \STATE Set $w(v)\gets0$ for every $v$ with $X\mathbin\Vert v\in\mathcal T$ \COMMENT{Mask out already proposed tokens}
            \IF[Fork and prepare a new continuation]{$\sum_y w(y)>0$}
              \STATE $Q\gets w/\sum_y w(y);\quad a\sim Q$
              \STATE $\textsc{DraftBlock}(\mathcal T,X,a,Q,k-1,\mathrm{fork})$
            \ENDIF
          \ENDIF
        \ENDIF
      \ENDFOR
      \FORALL[Early-loop review]{block newly reaching $r_1$, with anchor prefix $X$ and drafts $(y_1,\ldots,y_{k-1})$}
        \STATE $\textsc{ReviewAndDraftBlock}(\mathcal T,X,(y_1,\ldots,y_{k-1}),r_1,k)$
      \ENDFOR
    \ENDWHILE
  \end{algorithmic}
\end{algorithm}

\begin{algorithm}[!t]
  \caption{Subroutines for two-dimensional SD.
  The subroutines update $\mathcal T$ in place.}
  \label{alg:2dsd_subroutines}
  \small
  \setboolean{ALC@noend}{false}
  \begin{algorithmic}[1]
    \FUNCTION{$\textsc{DraftBlock}(\mathcal T,X,a,Q,m,\mathrm{role})$}
      \STATE $X_0\gets X\mathbin\Vert a;\quad Q_{X_0}\gets Q;\quad \mathrm{role}_{X_0}\gets\mathrm{role}$ \COMMENT{Main or fork anchor}
      \IF{$m>0$}
        \STATE Generate $m$ argmax drafts $(y_1,\ldots,y_m)$ \COMMENT{Block drafting}
        \FOR{$i=1,\ldots,m$}
          \STATE $X_i\gets X_{i-1}\mathbin\Vert y_i;\quad Q_{X_i}\gets$ one-hot proposal at $y_i$; $\mathrm{role}_{X_i}\gets\mathrm{main}$
        \ENDFOR
      \ENDIF
      \STATE Set $d(X_i)\gets0$ for $i=0,\ldots,m$ \COMMENT{Start the drafted block at loop 0}
      \STATE $\mathcal T\gets\mathcal T\cup\{X_0,\ldots,X_m\}$
    \ENDFUNCTION

    \medskip
    \FUNCTION{$\textsc{ReviewAndDraftBlock}(\mathcal T,X,(y_1,\ldots,y_m),r,k)$}
      \FOR[Review the draft suffix after the anchor]{$i=1,\ldots,m$}
        \STATE $Y\gets X\mathbin\Vert y_i$
        \STATE $p\gets p_r(\cdot\mid X);\quad q\gets Q_Y$
        \IF[Rejection sampling]{$y_i$ accepted with probability $\min\{1,p(y_i)/q(y_i)\}$}
          \STATE $Q_Y\gets p;\quad X\gets Y$ \COMMENT{Continue to the next draft}
        \ELSE
          \STATE $\mathrm{role}_Y\gets\mathrm{frozen}$; retain $F=(y_{i+1},\ldots,y_m)$ and disable drafting for $Y$ and $F$
          \STATE $a\sim p\ominus q$ \COMMENT{Resample a new anchor}
          \STATE $\textsc{DraftBlock}(\mathcal T,X,a,p,k-1,\mathrm{main})$
          \STATE \textbf{return}
        \ENDIF
      \ENDFOR
      \STATE $p\gets p_r(\cdot\mid X);\quad a\sim p$ \COMMENT{All drafts accepted; select the next anchor}
      \STATE $\textsc{DraftBlock}(\mathcal T,X,a,p,k-1,\mathrm{main})$
    \ENDFUNCTION

    \medskip
    \FUNCTION{$\textsc{CascadeVerify}(P,\mathcal T,x)\to y$}
      \STATE List tokens $(y_i)_{i=1}^m$ with $x\mathbin\Vert y_i\in\mathcal T$ in main, frozen, fork order; set $Q_i\gets Q_{x\mathbin\Vert y_i}$
      \FOR[Verify alternatives at the same position]{$i=1,\ldots,m$}
        \IF[Rejection sampling]{$y_i$ accepted with probability $\min\{1,P(y_i)/Q_i(y_i)\}$}
          \STATE \textbf{return} $y_i$
        \ENDIF
        \STATE $P\gets P\ominus Q_i$ \COMMENT{Update the target to the rejection residual}
      \ENDFOR
      \STATE $y\sim P$ \COMMENT{Resample if all candidates are rejected}
      \STATE \textbf{return} $y$
    \ENDFUNCTION
  \end{algorithmic}
\end{algorithm}

\paragraph{Candidate state.}
We store a role for the last token of each candidate prefix $X$: \emph{main}, \emph{frozen}, or \emph{fork}.
A candidate is \emph{main} by default; a draft rejected during intermediate review and retained for last-loop verification is \emph{frozen}, and an additional candidate sampled for deeper branching is \emph{fork}.
Draft tokens start as \emph{main}; new anchor tokens are \emph{main} after prefill, review, or final verification, and \emph{fork} when sampled for deeper branching.
For each drafted block, we retain the prefix ending at its anchor and the list of following draft tokens for review at $r_1$.
Last-loop cascade verification tests candidates in the fixed order \emph{main}, \emph{frozen}, and \emph{fork}.

\paragraph{Freezing, promotion, and forking.}
Freezing suspends intermediate review and drafting along the rejected suffix, while its tokens continue through the remaining target loops.
If a token rejected during the $r_1$ review matches the deeper argmax at $r_2$, we promote it, retaining its frozen role while re-enabling intermediate review and drafting.
\textsc{ReviewAndDraftBlock} then uses the promoted token as the anchor and reviews its existing following drafts against the corresponding $p_{r_2}$ distributions.
We reuse the completed computation of the accepted continuation and draft a new block from the next anchor selected by this review.
When the gate opens but no frozen candidate matches the deeper argmax, we sample a new fork anchor from the residual distribution after masking out tokens already proposed at the same position, and draft a new block from this anchor.

\paragraph{Recorded token proposal distributions.}
For each candidate token $y$ after prefix $X$, we record its proposal distribution $Q_{X\Vert y}$ for final verification.
Argmax draft tokens record one-hot proposals, and new anchors created after prefill or final verification record $p_R$.
Draft acceptance and residual resampling together give the selected token marginal distribution $p_r$ (\cref{eq:2dsd_rejection_identity}), so we record $Q=p_r$ in either case.
During deeper branching, a promoted anchor keeps its existing proposal, while a new fork records the actual sampling distribution after excluding already proposed tokens at the same position and normalizing the residual weights.

\paragraph{Rejection sampling.}
\label{app:2dsd_rejection_sampling}
For a target distribution $P$ and proposal distribution $Q$,
the acceptance probability conditional on proposing token $v$ is
$\alpha(v)=\min\{1,P(v)/Q(v)\}$.
Multiplying by the probability $Q(v)$ of proposing $v$ gives its
accepted output mass:
\begin{equation}
  \Pr(\mathrm{output}=v,\mathrm{accept})
  =\alpha(v)Q(v)=\min\{P(v),Q(v)\}.
  \label{eq:2dsd_accepted_mass}
\end{equation}
Rejection can occur for any proposed token $u$, so its total probability is
\begin{equation}
  \rho=\sum_u Q(u)\bigl(1-\alpha(u)\bigr)
  =\sum_u[Q(u)-P(u)]_+=\sum_u[P(u)-Q(u)]_+.
  \label{eq:2dsd_rejection_probability}
\end{equation}
On rejection, residual correction draws from
$(P\ominus Q)(v)=[P(v)-Q(v)]_+/\rho$.
Thus, the output mass contributed by correction is
\begin{equation}
  \Pr(\mathrm{output}=v,\mathrm{reject})
  =\rho(P\ominus Q)(v)=[P(v)-Q(v)]_+.
  \label{eq:2dsd_correction_mass}
\end{equation}
Adding the accepted and correction masses recovers the target:
\begin{equation}
  \Pr(\mathrm{output}=v)
  =\min\{P(v),Q(v)\}+[P(v)-Q(v)]_+=P(v).
  \label{eq:2dsd_rejection_identity}
\end{equation}
This is the standard rejection-sampling derivation used in
SD~\citep{leviathan2023fast,chen2023accelerating}.

\section{Model Adaptation for KV Cache Sharing}
\label{app:shared_kv_distillation}

\begin{figure}[htbp]
  \centering
  \includegraphics[width=\textwidth]{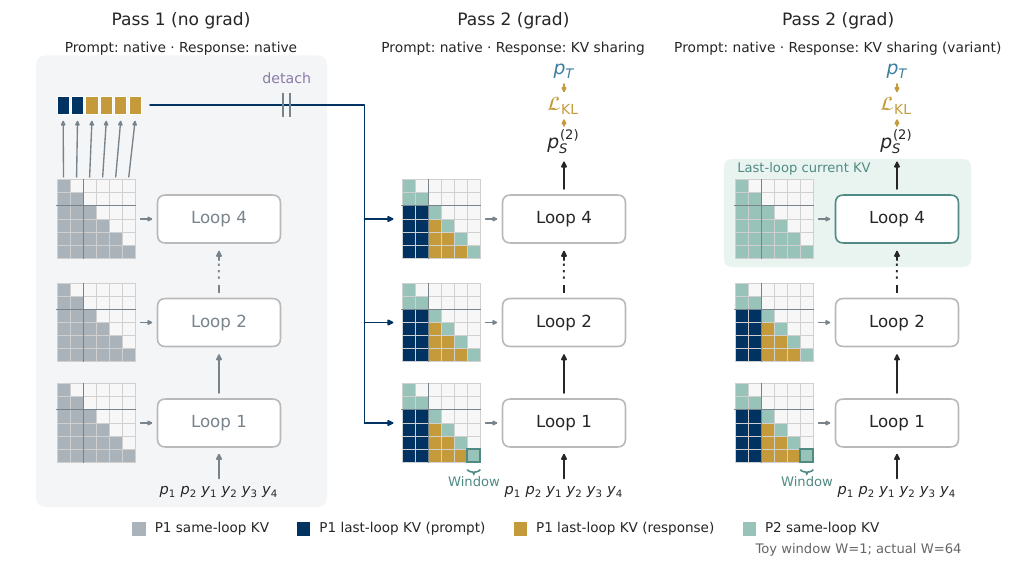}
  \caption{KV cache sources for two-pass self-distillation.
  Pass 2 uses detached last-loop KV cache entries from Pass 1 for response attention outside the local window, and current-pass KV cache entries within it.
  We use the rightmost configuration, where the last loop reads its own Pass-2 KV cache entries both inside and outside the local window, preserving gradient.}
  \label{fig:distillation-masks}
\end{figure}

\subsection{Two-Pass Training and KV Cache Sources}
\label{app:kv_training_sources}

For the Ouro models~\citep{zhu2025scaling} and Nanbeige4.2-3B~\citep{lab2026nanbeige4}, we initialize the student from the pretrained model and keep a separate frozen copy as the teacher.
The teacher uses native per-loop attention, while the student follows the two-pass procedure (\Cref{fig:distillation-masks}).
All three forward passes (one teacher pass and two student passes) process the same fixed prompt and response sequence.
We minimize forward KL divergence from the teacher's next-token distributions to the student's second-pass distributions for predicting response tokens.

\paragraph{Pass 1: last-loop KV cache reference.}
Using the current student weights, Pass 1 runs native per-loop causal attention without gradients and retains the last-loop KV cache entries at every layer.
Let $\mathcal{C}_{j,\ell}^{(r,s)}$ denote the KV cache entry at token $j$, layer $\ell$, loop $r$, and student pass $s$.
The reference KV cache for Pass 2 is
\begin{equation}
  \widehat{\mathcal{C}}_{j,\ell}^{(R,1)}
  = \operatorname{stopgrad}\!\left(
      \mathcal{C}_{j,\ell}^{(R,1)}\right).
  \label{eq:kv_reference}
\end{equation}

\paragraph{Pass 2: training with the last-loop KV cache reference.}
Prompt tokens are processed in the same way as in Pass 1.
Response queries read the detached Pass-1 last-loop KV cache entries outside the local window and their own Pass-2 entries within it.
Let $\mathcal{N}=\{(R,\ell):1\le\ell\le L\}\cup\{(1,1)\}$ denote the loop--layer pairs that always use Pass-2 entries, namely all layers in the last loop and the first layer of loop 1.
For a causal key position $j\le t$, the training read rule is
\begin{equation}
  \mathrm{Read}_{r,\ell}^{(2)}(t,j) =
  \begin{cases}
    \widehat{\mathcal{C}}_{j,\ell}^{(R,1)},
      & \text{$t$ is a response position, $(r,\ell)\notin\mathcal{N}$,
          and $j\le t-W$}, \\
    \mathcal{C}_{j,\ell}^{(r,2)}, & \text{otherwise}.
  \end{cases}
  \label{eq:kv_training_read}
\end{equation}

\begin{figure}[!t]
  \centering
  \includegraphics[width=0.55\textwidth]{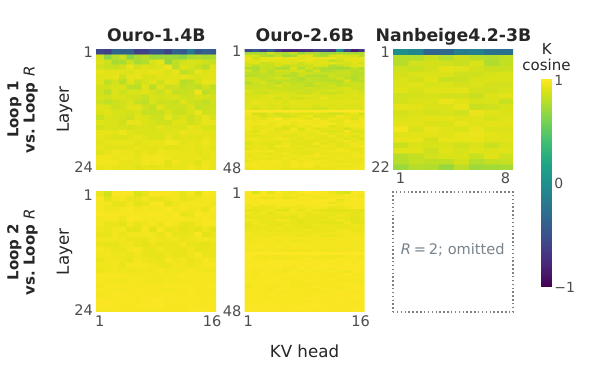}
  \caption{Cross-loop key cache cosine similarity by KV head (x-axis) and layer (y-axis) in Ouro-1.4B/2.6B-Thinking and Nanbeige4.2-3B.
  Nanbeige4.2-3B's Loop 2 vs. Loop $R$ comparison is omitted because $R=2$.
  All three models show a distinct first-layer mismatch in loop 1, motivating a separate first-loop first-layer KV cache in these model-wise looped LMs.}
  \label{fig:first_reader_profiling}
\end{figure}

\paragraph{Why retain first-loop first-layer KV cache?}
In model-wise looped LMs, the first layer receives token embeddings directly in loop 1 and recurrently refined hidden states in later loops.
\Cref{fig:first_reader_profiling} shows a pronounced first-layer mismatch between loop 1 and the last loop in the Ouro models and Nanbeige4.2-3B.
We therefore retain the native KV cache for this layer in both training and inference, with quality ablations reported in \cref{app:kv_sharing_ablations}.

\paragraph{Why use current-pass KV cache in the last loop?}
Using current-pass KV cache in the last loop allows gradients to flow back through KV entries outside the local window to the computations that produced them.
This gradient path is blocked when these entries are replaced with the detached Pass-1 KV cache.
We expect this gradient flow to help the student better adapt to last-loop KV cache sharing.

\paragraph{Inference.}
The two-pass approximation is used only during training.
For the adapted model-wise LMs, we retain the last-loop KV cache, the first-loop first-layer KV cache, and recent per-loop entries for the local window after a single prompt prefill.
Decoding reads completed last-loop KV cache entries outside the local window and same-loop entries within it, with the first-loop first-layer exception preserved. This exception is unnecessary for Dory1.0-4B, a block-wise looped LM.

\subsection{Adaptation Settings and Training Cost}
\label{app:kv_adaptation_settings}

We fully fine-tuned the Ouro models and Nanbeige4.2-3B for one epoch on 128M tokens from OpenThoughts3~\citep{guha2026openthoughts}.
\Cref{tab:kv_adaptation_settings} summarizes the adaptation settings.
Adaptation takes 3.4, 6.7, and 4.0 hours for Ouro-1.4B, Ouro-2.6B, and Nanbeige4.2-3B, respectively, on four H100 GPUs.

\begingroup
\setlength{\intextsep}{10pt plus 2pt minus 2pt}
\begin{table}[H]
  \centering
  \caption{Settings for KV cache sharing adaptation.}
  \label{tab:kv_adaptation_settings}
  \begin{tabular}{ll}
    \toprule
    Setting & Value \\
    \midrule
    \multicolumn{2}{@{}l}{\textbf{Context and batching}} \\
    \addlinespace[2pt]
    Main window & $W=64$ \\
    Packed sequence length & 32,768 tokens, with document-isolated attention \\
    Effective batch & 16 packed sequences across 4 GPUs \\
    \midrule
    \multicolumn{2}{@{}l}{\textbf{Optimization}} \\
    \addlinespace[2pt]
    Optimizer & AdamW, $\beta_1=0.9$, $\beta_2=0.95$ \\
    Learning rate & $10^{-5}$ peak, 5\% warmup, cosine decay to $10^{-6}$ \\
    \bottomrule
  \end{tabular}
\end{table}
\endgroup

\section{Experimental Setup}
\label{app:experimental_setup}

\subsection{KV Cache Sharing in Dory}
\label{app:dory_kv_sharing}
We apply last-loop KV cache sharing to Dory1.0-4B~\citep{fishman2026dory1} without additional model adaptation, consistent with its reported robustness to sharing.
We apply sharing with the same lagged window $W=64$ (\cref{sec:kv_sharing}) to full-attention layers in the recurrent block and the non-recurrent output block.
We do not add a separate first-loop first-layer exception because the non-recurrent input block already retains its native KV caches.
We do not apply sharing to sliding-window attention layers because their KV caches are bounded by a 1024-token window.

\subsection{Throughput Measurement}
\label{app:throughput_measurement}

Core and Hard use 8K and 32K prompt-plus-output budgets, respectively, with one response per question.
We use fixed samples of 100 questions each from GPQA-Diamond and OlympiadBench.
Throughput is the total generated token count divided by the total decode time, excluding prefill and including drafting and verification.
For the throughput results in \cref{tab:greedy_throughput,tab:sampling_throughput,tab:2dsd_kv_sharing}, we exclude capped responses with highly repetitive endings.
Repetition is detected when fewer than half of the overlapping 16-token sequences in the final 2K tokens are distinct.
For the context-length sweep in \cref{fig:context-sharing-main}, we vary prompt lengths from 2K to 32K and measure throughput over up to 1K generated tokens under greedy decoding.
The hardware comparison and two-dimensional SD ablations (\cref{tab:hardware_speedup,tab:2dsd_ablations_extended}) use 64 fixed Core questions (16 per benchmark).

% Using AIME25 and GPQA-Diamond questions with greedy response prefixes, we keep the final 2K tokens fixed and prepend other questions and their generated responses from these benchmarks to reach each prompt length.

\subsection{Generation Quality Evaluation}
\label{app:dedicated_quality_evaluation}

Quality evaluation (\cref{tab:adaptation_quality,tab:adaptation_quality_breakdown,tab:kv_sharing_ablations}) uses AR decoding with the same Core and Hard token budgets as throughput evaluation, with greedy decoding for Core and sampling for Hard.
We use the full evaluation sets for all benchmarks, including GPQA-Diamond (198 questions) and the OlympiadBench \texttt{OE\_TO\_maths\_en\_COMP} subset (674 questions).
Sampling evaluation uses four responses per question for AIME24/25 and GPQA-Diamond, and two for OlympiadBench.

\subsection{Block Drafter Training}
\label{app:depth_conditioned_drafter}

\paragraph{Drafter architecture and inputs.}
We train a single DFlash-2~\citep{inco2026dflash2} drafter per model and use it after early review at $r_1$, deeper branching at $r_2$ when enabled, and final verification at $R$.
When drafting at loop $r$, its context combines loop-$R$ features from committed tokens with loop-$r$ features from in-flight tokens.
Following DFlash-2, the drafter has five Transformer layers with the same hidden width as the target, uses the target's frozen embeddings and LM head, and extracts features from five fixed target layers.
We learn the mask embedding.

\paragraph{Training across loop depths.}
We train the drafter to match the target's final argmax predictions using features from different loop depths $r$.
For each training block, we sample $r\in\{1,2,3,4\}$ with probabilities $(0.5,0.125,0.125,0.25)$ for the Ouro models and Dory1.0-4B.
We sample $r\in\{1,2\}$ uniformly for Nanbeige4.2-3B ($R=2$) and $r\in\{1,2,3\}$ with probabilities $(0.5,0.25,0.25)$ for Inkling-2-Mini (drafter trained at $R=3$).
For $r<R$, we also randomly vary the number of in-flight tokens in the drafter context to cover different scheduling situations.

\paragraph{Training data and optimization.}
We collect 13,000 prompts from OpenThoughts3~\citep{guha2026openthoughts}, UltraChat~\citep{ding2023enhancing}, and CodeAlpaca~\citep{codealpaca}.
We then generate rollouts for each prompt with the target models under a 16K total token budget.
We train the drafters using Speculators~\citep{speculators2025}, following each drafter's original recipe for the number of epochs, optimizer, learning rate, and loss function.
\raggedbottom
\widowpenalty=10000
\section{Additional Results}
\label{app:additional_results}

\begin{table}[!t]
  \caption{Unfiltered greedy decoding throughput (tok/s) and speedup ($\times$) over standard AR decoding, with all methods using native per-loop KV caches. Avg. is the geometric mean speedup. Best and second best within each model are bold and underlined.}
  \label{tab:greedy_throughput_unfiltered}
  \centering
  \small
  \definecolor{OursRowFill}{HTML}{EAF2F6}
  \setlength{\tabcolsep}{1pt}
  \renewcommand{\arraystretch}{1.1}
  \begin{tabular}{@{}>{\columncolor{white}[0pt][\tabcolsep]}m{1.1in}*{14}{>{\centering\arraybackslash}m{\dimexpr(\textwidth-1.1in-28pt-30\tabcolsep)/14\relax}}>{\columncolor{white}[\tabcolsep][0pt]\centering\arraybackslash}m{28pt}@{}}
    \toprule
    \multirow{2}{*}[-2.8pt]{Method} & \multicolumn{2}{c}{\fontsize{8}{9.6}\selectfont GSM8K} & \multicolumn{2}{c}{\fontsize{8}{9.6}\selectfont MATH-500} & \multicolumn{2}{c}{\fontsize{8}{9.6}\selectfont HumanEval+} & \multicolumn{2}{c}{\fontsize{8}{9.6}\selectfont MBPP+} & \multicolumn{2}{c}{\fontsize{8}{9.6}\selectfont AIME24/25} & \multicolumn{2}{c}{\fontsize{8}{9.6}\selectfont GPQA-D} & \multicolumn{2}{c}{\fontsize{8}{9.6}\selectfont Olympiad} & \multirow{2}{*}{\fontsize{8}{9.6}\selectfont Avg.} \\
    \cmidrule(lr){2-3}\cmidrule(lr){4-5}\cmidrule(lr){6-7}\cmidrule(lr){8-9}\cmidrule(lr){10-11}\cmidrule(lr){12-13}\cmidrule(lr){14-15}
    & {\fontsize{7.4}{9.6}\selectfont tok/s} & {\fontsize{7.4}{9.6}\selectfont $\times$} & {\fontsize{7.4}{9.6}\selectfont tok/s} & {\fontsize{7.4}{9.6}\selectfont $\times$} & {\fontsize{7.4}{9.6}\selectfont tok/s} & {\fontsize{7.4}{9.6}\selectfont $\times$} & {\fontsize{7.4}{9.6}\selectfont tok/s} & {\fontsize{7.4}{9.6}\selectfont $\times$} & {\fontsize{7.4}{9.6}\selectfont tok/s} & {\fontsize{7.4}{9.6}\selectfont $\times$} & {\fontsize{7.4}{9.6}\selectfont tok/s} & {\fontsize{7.4}{9.6}\selectfont $\times$} & {\fontsize{7.4}{9.6}\selectfont tok/s} & {\fontsize{7.4}{9.6}\selectfont $\times$} & \\
    \midrule
    \multicolumn{16}{@{}l}{\textbf{Ouro-1.4B-Thinking ($R=4$)}} \\
    \addlinespace[2pt]
    Standard AR & {\fontsize{7.4}{9.6}\selectfont\mbox{122.4}} & {\fontsize{7.4}{9.6}\selectfont\mbox{$\times$1.00}} & {\fontsize{7.4}{9.6}\selectfont\mbox{119.2}} & {\fontsize{7.4}{9.6}\selectfont\mbox{$\times$1.00}} & {\fontsize{7.4}{9.6}\selectfont\mbox{122.2}} & {\fontsize{7.4}{9.6}\selectfont\mbox{$\times$1.00}} & {\fontsize{7.4}{9.6}\selectfont\mbox{118.7}} & {\fontsize{7.4}{9.6}\selectfont\mbox{$\times$1.00}} & {\fontsize{7.4}{9.6}\selectfont\mbox{89.5}} & {\fontsize{7.4}{9.6}\selectfont\mbox{$\times$1.00}} & {\fontsize{7.4}{9.6}\selectfont\mbox{86.9}} & {\fontsize{7.4}{9.6}\selectfont\mbox{$\times$1.00}} & {\fontsize{7.4}{9.6}\selectfont\mbox{91.5}} & {\fontsize{7.4}{9.6}\selectfont\mbox{$\times$1.00}} & {\fontsize{7.4}{9.6}\selectfont\mbox{$\times$1.00}} \\
    \addlinespace[2pt]
    DFlash-2 & {\fontsize{7.4}{9.6}\selectfont\mbox{\underline{595.9}}} & {\fontsize{7.4}{9.6}\selectfont\mbox{\underline{$\times$4.87}}} & {\fontsize{7.4}{9.6}\selectfont\mbox{\underline{648.5}}} & {\fontsize{7.4}{9.6}\selectfont\mbox{\underline{$\times$5.44}}} & {\fontsize{7.4}{9.6}\selectfont\mbox{\underline{692.6}}} & {\fontsize{7.4}{9.6}\selectfont\mbox{\underline{$\times$5.67}}} & {\fontsize{7.4}{9.6}\selectfont\mbox{\underline{944.0}}} & {\fontsize{7.4}{9.6}\selectfont\mbox{\underline{$\times$7.95}}} & {\fontsize{7.4}{9.6}\selectfont\mbox{\underline{772.6}}} & {\fontsize{7.4}{9.6}\selectfont\mbox{\underline{$\times$8.63}}} & {\fontsize{7.4}{9.6}\selectfont\mbox{\underline{912.5}}} & {\fontsize{7.4}{9.6}\selectfont\mbox{\underline{$\times$10.50}}} & {\fontsize{7.4}{9.6}\selectfont\mbox{\underline{743.9}}} & {\fontsize{7.4}{9.6}\selectfont\mbox{\underline{$\times$8.13}}} & {\fontsize{7.4}{9.6}\selectfont\mbox{\underline{$\times$7.07}}} \\
    \addlinespace[2pt]
    LoopSpec & {\fontsize{7.4}{9.6}\selectfont\mbox{343.7}} & {\fontsize{7.4}{9.6}\selectfont\mbox{$\times$2.81}} & {\fontsize{7.4}{9.6}\selectfont\mbox{315.5}} & {\fontsize{7.4}{9.6}\selectfont\mbox{$\times$2.65}} & {\fontsize{7.4}{9.6}\selectfont\mbox{373.5}} & {\fontsize{7.4}{9.6}\selectfont\mbox{$\times$3.06}} & {\fontsize{7.4}{9.6}\selectfont\mbox{340.3}} & {\fontsize{7.4}{9.6}\selectfont\mbox{$\times$2.87}} & {\fontsize{7.4}{9.6}\selectfont\mbox{159.6}} & {\fontsize{7.4}{9.6}\selectfont\mbox{$\times$1.78}} & {\fontsize{7.4}{9.6}\selectfont\mbox{152.9}} & {\fontsize{7.4}{9.6}\selectfont\mbox{$\times$1.76}} & {\fontsize{7.4}{9.6}\selectfont\mbox{169.2}} & {\fontsize{7.4}{9.6}\selectfont\mbox{$\times$1.85}} & {\fontsize{7.4}{9.6}\selectfont\mbox{$\times$2.33}} \\
    \addlinespace[2pt]
    Floodgates & {\fontsize{7.4}{9.6}\selectfont\mbox{509.3}} & {\fontsize{7.4}{9.6}\selectfont\mbox{$\times$4.16}} & {\fontsize{7.4}{9.6}\selectfont\mbox{431.1}} & {\fontsize{7.4}{9.6}\selectfont\mbox{$\times$3.62}} & {\fontsize{7.4}{9.6}\selectfont\mbox{394.0}} & {\fontsize{7.4}{9.6}\selectfont\mbox{$\times$3.22}} & {\fontsize{7.4}{9.6}\selectfont\mbox{473.6}} & {\fontsize{7.4}{9.6}\selectfont\mbox{$\times$3.99}} & {\fontsize{7.4}{9.6}\selectfont\mbox{413.4}} & {\fontsize{7.4}{9.6}\selectfont\mbox{$\times$4.62}} & {\fontsize{7.4}{9.6}\selectfont\mbox{427.9}} & {\fontsize{7.4}{9.6}\selectfont\mbox{$\times$4.92}} & {\fontsize{7.4}{9.6}\selectfont\mbox{416.3}} & {\fontsize{7.4}{9.6}\selectfont\mbox{$\times$4.55}} & {\fontsize{7.4}{9.6}\selectfont\mbox{$\times$4.12}} \\
    \addlinespace[2pt]
    LoopAhead & {\fontsize{7.4}{9.6}\selectfont\mbox{450.1}} & {\fontsize{7.4}{9.6}\selectfont\mbox{$\times$3.68}} & {\fontsize{7.4}{9.6}\selectfont\mbox{397.1}} & {\fontsize{7.4}{9.6}\selectfont\mbox{$\times$3.33}} & {\fontsize{7.4}{9.6}\selectfont\mbox{414.1}} & {\fontsize{7.4}{9.6}\selectfont\mbox{$\times$3.39}} & {\fontsize{7.4}{9.6}\selectfont\mbox{454.6}} & {\fontsize{7.4}{9.6}\selectfont\mbox{$\times$3.83}} & {\fontsize{7.4}{9.6}\selectfont\mbox{178.0}} & {\fontsize{7.4}{9.6}\selectfont\mbox{$\times$1.99}} & {\fontsize{7.4}{9.6}\selectfont\mbox{153.5}} & {\fontsize{7.4}{9.6}\selectfont\mbox{$\times$1.77}} & {\fontsize{7.4}{9.6}\selectfont\mbox{192.1}} & {\fontsize{7.4}{9.6}\selectfont\mbox{$\times$2.10}} & {\fontsize{7.4}{9.6}\selectfont\mbox{$\times$2.74}} \\
    \addlinespace[2pt]
    \rowcolor{OursRowFill}
    \textbf{\methodname{} (ours)} & {\fontsize{7.4}{9.6}\selectfont\mbox{\textbf{703.8}}} & {\fontsize{7.4}{9.6}\selectfont\mbox{\textbf{$\times$5.75}}} & {\fontsize{7.4}{9.6}\selectfont\mbox{\textbf{739.4}}} & {\fontsize{7.4}{9.6}\selectfont\mbox{\textbf{$\times$6.20}}} & {\fontsize{7.4}{9.6}\selectfont\mbox{\textbf{1026.0}}} & {\fontsize{7.4}{9.6}\selectfont\mbox{\textbf{$\times$8.40}}} & {\fontsize{7.4}{9.6}\selectfont\mbox{\textbf{1481.1}}} & {\fontsize{7.4}{9.6}\selectfont\mbox{\textbf{$\times$12.48}}} & {\fontsize{7.4}{9.6}\selectfont\mbox{\textbf{851.4}}} & {\fontsize{7.4}{9.6}\selectfont\mbox{\textbf{$\times$9.51}}} & {\fontsize{7.4}{9.6}\selectfont\mbox{\textbf{1206.7}}} & {\fontsize{7.4}{9.6}\selectfont\mbox{\textbf{$\times$13.89}}} & {\fontsize{7.4}{9.6}\selectfont\mbox{\textbf{897.8}}} & {\fontsize{7.4}{9.6}\selectfont\mbox{\textbf{$\times$9.81}}} & {\fontsize{7.4}{9.6}\selectfont\mbox{\textbf{$\times$9.02}}} \\
    \midrule
    \multicolumn{16}{@{}l}{\textbf{Ouro-2.6B-Thinking ($R=4$)}} \\
    \addlinespace[2pt]
    Standard AR & {\fontsize{7.4}{9.6}\selectfont\mbox{62.6}} & {\fontsize{7.4}{9.6}\selectfont\mbox{$\times$1.00}} & {\fontsize{7.4}{9.6}\selectfont\mbox{60.4}} & {\fontsize{7.4}{9.6}\selectfont\mbox{$\times$1.00}} & {\fontsize{7.4}{9.6}\selectfont\mbox{62.9}} & {\fontsize{7.4}{9.6}\selectfont\mbox{$\times$1.00}} & {\fontsize{7.4}{9.6}\selectfont\mbox{59.9}} & {\fontsize{7.4}{9.6}\selectfont\mbox{$\times$1.00}} & {\fontsize{7.4}{9.6}\selectfont\mbox{46.2}} & {\fontsize{7.4}{9.6}\selectfont\mbox{$\times$1.00}} & {\fontsize{7.4}{9.6}\selectfont\mbox{44.5}} & {\fontsize{7.4}{9.6}\selectfont\mbox{$\times$1.00}} & {\fontsize{7.4}{9.6}\selectfont\mbox{48.5}} & {\fontsize{7.4}{9.6}\selectfont\mbox{$\times$1.00}} & {\fontsize{7.4}{9.6}\selectfont\mbox{$\times$1.00}} \\
    \addlinespace[2pt]
    DFlash-2 & {\fontsize{7.4}{9.6}\selectfont\mbox{\underline{303.2}}} & {\fontsize{7.4}{9.6}\selectfont\mbox{\underline{$\times$4.84}}} & {\fontsize{7.4}{9.6}\selectfont\mbox{\underline{349.0}}} & {\fontsize{7.4}{9.6}\selectfont\mbox{\underline{$\times$5.78}}} & {\fontsize{7.4}{9.6}\selectfont\mbox{\underline{361.1}}} & {\fontsize{7.4}{9.6}\selectfont\mbox{\underline{$\times$5.74}}} & {\fontsize{7.4}{9.6}\selectfont\mbox{\underline{453.5}}} & {\fontsize{7.4}{9.6}\selectfont\mbox{\underline{$\times$7.57}}} & {\fontsize{7.4}{9.6}\selectfont\mbox{\underline{391.0}}} & {\fontsize{7.4}{9.6}\selectfont\mbox{\underline{$\times$8.46}}} & {\fontsize{7.4}{9.6}\selectfont\mbox{\underline{449.1}}} & {\fontsize{7.4}{9.6}\selectfont\mbox{\underline{$\times$10.09}}} & {\fontsize{7.4}{9.6}\selectfont\mbox{\underline{392.0}}} & {\fontsize{7.4}{9.6}\selectfont\mbox{\underline{$\times$8.08}}} & {\fontsize{7.4}{9.6}\selectfont\mbox{\underline{$\times$7.02}}} \\
    \addlinespace[2pt]
    LoopSpec & {\fontsize{7.4}{9.6}\selectfont\mbox{199.7}} & {\fontsize{7.4}{9.6}\selectfont\mbox{$\times$3.19}} & {\fontsize{7.4}{9.6}\selectfont\mbox{173.7}} & {\fontsize{7.4}{9.6}\selectfont\mbox{$\times$2.88}} & {\fontsize{7.4}{9.6}\selectfont\mbox{206.6}} & {\fontsize{7.4}{9.6}\selectfont\mbox{$\times$3.28}} & {\fontsize{7.4}{9.6}\selectfont\mbox{184.0}} & {\fontsize{7.4}{9.6}\selectfont\mbox{$\times$3.07}} & {\fontsize{7.4}{9.6}\selectfont\mbox{82.6}} & {\fontsize{7.4}{9.6}\selectfont\mbox{$\times$1.79}} & {\fontsize{7.4}{9.6}\selectfont\mbox{80.9}} & {\fontsize{7.4}{9.6}\selectfont\mbox{$\times$1.82}} & {\fontsize{7.4}{9.6}\selectfont\mbox{91.5}} & {\fontsize{7.4}{9.6}\selectfont\mbox{$\times$1.89}} & {\fontsize{7.4}{9.6}\selectfont\mbox{$\times$2.47}} \\
    \addlinespace[2pt]
    Floodgates & {\fontsize{7.4}{9.6}\selectfont\mbox{258.3}} & {\fontsize{7.4}{9.6}\selectfont\mbox{$\times$4.13}} & {\fontsize{7.4}{9.6}\selectfont\mbox{224.9}} & {\fontsize{7.4}{9.6}\selectfont\mbox{$\times$3.72}} & {\fontsize{7.4}{9.6}\selectfont\mbox{216.3}} & {\fontsize{7.4}{9.6}\selectfont\mbox{$\times$3.44}} & {\fontsize{7.4}{9.6}\selectfont\mbox{262.4}} & {\fontsize{7.4}{9.6}\selectfont\mbox{$\times$4.38}} & {\fontsize{7.4}{9.6}\selectfont\mbox{208.5}} & {\fontsize{7.4}{9.6}\selectfont\mbox{$\times$4.51}} & {\fontsize{7.4}{9.6}\selectfont\mbox{220.3}} & {\fontsize{7.4}{9.6}\selectfont\mbox{$\times$4.95}} & {\fontsize{7.4}{9.6}\selectfont\mbox{208.4}} & {\fontsize{7.4}{9.6}\selectfont\mbox{$\times$4.30}} & {\fontsize{7.4}{9.6}\selectfont\mbox{$\times$4.18}} \\
    \addlinespace[2pt]
    LoopAhead & {\fontsize{7.4}{9.6}\selectfont\mbox{283.7}} & {\fontsize{7.4}{9.6}\selectfont\mbox{$\times$4.53}} & {\fontsize{7.4}{9.6}\selectfont\mbox{241.9}} & {\fontsize{7.4}{9.6}\selectfont\mbox{$\times$4.01}} & {\fontsize{7.4}{9.6}\selectfont\mbox{254.3}} & {\fontsize{7.4}{9.6}\selectfont\mbox{$\times$4.04}} & {\fontsize{7.4}{9.6}\selectfont\mbox{252.2}} & {\fontsize{7.4}{9.6}\selectfont\mbox{$\times$4.21}} & {\fontsize{7.4}{9.6}\selectfont\mbox{119.0}} & {\fontsize{7.4}{9.6}\selectfont\mbox{$\times$2.58}} & {\fontsize{7.4}{9.6}\selectfont\mbox{96.7}} & {\fontsize{7.4}{9.6}\selectfont\mbox{$\times$2.17}} & {\fontsize{7.4}{9.6}\selectfont\mbox{127.4}} & {\fontsize{7.4}{9.6}\selectfont\mbox{$\times$2.63}} & {\fontsize{7.4}{9.6}\selectfont\mbox{$\times$3.33}} \\
    \addlinespace[2pt]
    \rowcolor{OursRowFill}
    \textbf{\methodname{} (ours)} & {\fontsize{7.4}{9.6}\selectfont\mbox{\textbf{492.3}}} & {\fontsize{7.4}{9.6}\selectfont\mbox{\textbf{$\times$7.86}}} & {\fontsize{7.4}{9.6}\selectfont\mbox{\textbf{493.6}}} & {\fontsize{7.4}{9.6}\selectfont\mbox{\textbf{$\times$8.17}}} & {\fontsize{7.4}{9.6}\selectfont\mbox{\textbf{730.2}}} & {\fontsize{7.4}{9.6}\selectfont\mbox{\textbf{$\times$11.61}}} & {\fontsize{7.4}{9.6}\selectfont\mbox{\textbf{901.5}}} & {\fontsize{7.4}{9.6}\selectfont\mbox{\textbf{$\times$15.05}}} & {\fontsize{7.4}{9.6}\selectfont\mbox{\textbf{476.5}}} & {\fontsize{7.4}{9.6}\selectfont\mbox{\textbf{$\times$10.31}}} & {\fontsize{7.4}{9.6}\selectfont\mbox{\textbf{689.2}}} & {\fontsize{7.4}{9.6}\selectfont\mbox{\textbf{$\times$15.49}}} & {\fontsize{7.4}{9.6}\selectfont\mbox{\textbf{531.1}}} & {\fontsize{7.4}{9.6}\selectfont\mbox{\textbf{$\times$10.95}}} & {\fontsize{7.4}{9.6}\selectfont\mbox{\textbf{$\times$11.01}}} \\
    \midrule
    \multicolumn{16}{@{}l}{\textbf{Dory1.0-4B ($R=4$)}} \\
    \addlinespace[2pt]
    Standard AR & {\fontsize{7.4}{9.6}\selectfont\mbox{87.4}} & {\fontsize{7.4}{9.6}\selectfont\mbox{$\times$1.00}} & {\fontsize{7.4}{9.6}\selectfont\mbox{87.2}} & {\fontsize{7.4}{9.6}\selectfont\mbox{$\times$1.00}} & {\fontsize{7.4}{9.6}\selectfont\mbox{88.5}} & {\fontsize{7.4}{9.6}\selectfont\mbox{$\times$1.00}} & {\fontsize{7.4}{9.6}\selectfont\mbox{88.7}} & {\fontsize{7.4}{9.6}\selectfont\mbox{$\times$1.00}} & {\fontsize{7.4}{9.6}\selectfont\mbox{85.2}} & {\fontsize{7.4}{9.6}\selectfont\mbox{$\times$1.00}} & {\fontsize{7.4}{9.6}\selectfont\mbox{85.4}} & {\fontsize{7.4}{9.6}\selectfont\mbox{$\times$1.00}} & {\fontsize{7.4}{9.6}\selectfont\mbox{85.3}} & {\fontsize{7.4}{9.6}\selectfont\mbox{$\times$1.00}} & {\fontsize{7.4}{9.6}\selectfont\mbox{$\times$1.00}} \\
    \addlinespace[2pt]
    DFlash-2 & {\fontsize{7.4}{9.6}\selectfont\mbox{\underline{344.6}}} & {\fontsize{7.4}{9.6}\selectfont\mbox{\underline{$\times$3.94}}} & {\fontsize{7.4}{9.6}\selectfont\mbox{\underline{353.9}}} & {\fontsize{7.4}{9.6}\selectfont\mbox{\underline{$\times$4.06}}} & {\fontsize{7.4}{9.6}\selectfont\mbox{\underline{363.4}}} & {\fontsize{7.4}{9.6}\selectfont\mbox{\underline{$\times$4.11}}} & {\fontsize{7.4}{9.6}\selectfont\mbox{\underline{295.6}}} & {\fontsize{7.4}{9.6}\selectfont\mbox{\underline{$\times$3.33}}} & {\fontsize{7.4}{9.6}\selectfont\mbox{\underline{309.2}}} & {\fontsize{7.4}{9.6}\selectfont\mbox{\underline{$\times$3.63}}} & {\fontsize{7.4}{9.6}\selectfont\mbox{\underline{258.0}}} & {\fontsize{7.4}{9.6}\selectfont\mbox{\underline{$\times$3.02}}} & {\fontsize{7.4}{9.6}\selectfont\mbox{\underline{297.8}}} & {\fontsize{7.4}{9.6}\selectfont\mbox{\underline{$\times$3.49}}} & {\fontsize{7.4}{9.6}\selectfont\mbox{\underline{$\times$3.63}}} \\
    \addlinespace[2pt]
    LoopSpec & {\fontsize{7.4}{9.6}\selectfont\mbox{192.0}} & {\fontsize{7.4}{9.6}\selectfont\mbox{$\times$2.20}} & {\fontsize{7.4}{9.6}\selectfont\mbox{189.4}} & {\fontsize{7.4}{9.6}\selectfont\mbox{$\times$2.17}} & {\fontsize{7.4}{9.6}\selectfont\mbox{199.8}} & {\fontsize{7.4}{9.6}\selectfont\mbox{$\times$2.26}} & {\fontsize{7.4}{9.6}\selectfont\mbox{197.4}} & {\fontsize{7.4}{9.6}\selectfont\mbox{$\times$2.23}} & {\fontsize{7.4}{9.6}\selectfont\mbox{173.0}} & {\fontsize{7.4}{9.6}\selectfont\mbox{$\times$2.03}} & {\fontsize{7.4}{9.6}\selectfont\mbox{172.7}} & {\fontsize{7.4}{9.6}\selectfont\mbox{$\times$2.02}} & {\fontsize{7.4}{9.6}\selectfont\mbox{172.8}} & {\fontsize{7.4}{9.6}\selectfont\mbox{$\times$2.03}} & {\fontsize{7.4}{9.6}\selectfont\mbox{$\times$2.13}} \\
    \addlinespace[2pt]
    \rowcolor{OursRowFill}
    \textbf{\methodname{} (ours)} & {\fontsize{7.4}{9.6}\selectfont\mbox{\textbf{469.6}}} & {\fontsize{7.4}{9.6}\selectfont\mbox{\textbf{$\times$5.37}}} & {\fontsize{7.4}{9.6}\selectfont\mbox{\textbf{467.3}}} & {\fontsize{7.4}{9.6}\selectfont\mbox{\textbf{$\times$5.36}}} & {\fontsize{7.4}{9.6}\selectfont\mbox{\textbf{493.5}}} & {\fontsize{7.4}{9.6}\selectfont\mbox{\textbf{$\times$5.58}}} & {\fontsize{7.4}{9.6}\selectfont\mbox{\textbf{415.1}}} & {\fontsize{7.4}{9.6}\selectfont\mbox{\textbf{$\times$4.68}}} & {\fontsize{7.4}{9.6}\selectfont\mbox{\textbf{391.9}}} & {\fontsize{7.4}{9.6}\selectfont\mbox{\textbf{$\times$4.60}}} & {\fontsize{7.4}{9.6}\selectfont\mbox{\textbf{313.7}}} & {\fontsize{7.4}{9.6}\selectfont\mbox{\textbf{$\times$3.67}}} & {\fontsize{7.4}{9.6}\selectfont\mbox{\textbf{370.0}}} & {\fontsize{7.4}{9.6}\selectfont\mbox{\textbf{$\times$4.34}}} & {\fontsize{7.4}{9.6}\selectfont\mbox{\textbf{$\times$4.76}}} \\
    \midrule
    \multicolumn{16}{@{}l}{\textbf{Nanbeige4.2-3B ($R=2$)}} \\
    \addlinespace[2pt]
    Standard AR & {\fontsize{7.4}{9.6}\selectfont\mbox{157.8}} & {\fontsize{7.4}{9.6}\selectfont\mbox{$\times$1.00}} & {\fontsize{7.4}{9.6}\selectfont\mbox{156.0}} & {\fontsize{7.4}{9.6}\selectfont\mbox{$\times$1.00}} & {\fontsize{7.4}{9.6}\selectfont\mbox{159.1}} & {\fontsize{7.4}{9.6}\selectfont\mbox{$\times$1.00}} & {\fontsize{7.4}{9.6}\selectfont\mbox{159.3}} & {\fontsize{7.4}{9.6}\selectfont\mbox{$\times$1.00}} & {\fontsize{7.4}{9.6}\selectfont\mbox{146.8}} & {\fontsize{7.4}{9.6}\selectfont\mbox{$\times$1.00}} & {\fontsize{7.4}{9.6}\selectfont\mbox{148.3}} & {\fontsize{7.4}{9.6}\selectfont\mbox{$\times$1.00}} & {\fontsize{7.4}{9.6}\selectfont\mbox{145.3}} & {\fontsize{7.4}{9.6}\selectfont\mbox{$\times$1.00}} & {\fontsize{7.4}{9.6}\selectfont\mbox{$\times$1.00}} \\
    \addlinespace[2pt]
    DFlash-2 & {\fontsize{7.4}{9.6}\selectfont\mbox{\textbf{479.7}}} & {\fontsize{7.4}{9.6}\selectfont\mbox{\textbf{$\times$3.04}}} & {\fontsize{7.4}{9.6}\selectfont\mbox{\textbf{576.2}}} & {\fontsize{7.4}{9.6}\selectfont\mbox{\textbf{$\times$3.69}}} & {\fontsize{7.4}{9.6}\selectfont\mbox{\textbf{550.4}}} & {\fontsize{7.4}{9.6}\selectfont\mbox{\textbf{$\times$3.46}}} & {\fontsize{7.4}{9.6}\selectfont\mbox{\textbf{478.3}}} & {\fontsize{7.4}{9.6}\selectfont\mbox{\textbf{$\times$3.00}}} & {\fontsize{7.4}{9.6}\selectfont\mbox{\textbf{488.5}}} & {\fontsize{7.4}{9.6}\selectfont\mbox{\textbf{$\times$3.33}}} & {\fontsize{7.4}{9.6}\selectfont\mbox{\textbf{368.8}}} & {\fontsize{7.4}{9.6}\selectfont\mbox{\textbf{$\times$2.49}}} & {\fontsize{7.4}{9.6}\selectfont\mbox{\textbf{455.8}}} & {\fontsize{7.4}{9.6}\selectfont\mbox{\textbf{$\times$3.14}}} & {\fontsize{7.4}{9.6}\selectfont\mbox{\textbf{$\times$3.14}}} \\
    \addlinespace[2pt]
    LoopSpec & {\fontsize{7.4}{9.6}\selectfont\mbox{190.0}} & {\fontsize{7.4}{9.6}\selectfont\mbox{$\times$1.20}} & {\fontsize{7.4}{9.6}\selectfont\mbox{190.3}} & {\fontsize{7.4}{9.6}\selectfont\mbox{$\times$1.22}} & {\fontsize{7.4}{9.6}\selectfont\mbox{189.9}} & {\fontsize{7.4}{9.6}\selectfont\mbox{$\times$1.19}} & {\fontsize{7.4}{9.6}\selectfont\mbox{187.5}} & {\fontsize{7.4}{9.6}\selectfont\mbox{$\times$1.18}} & {\fontsize{7.4}{9.6}\selectfont\mbox{171.1}} & {\fontsize{7.4}{9.6}\selectfont\mbox{$\times$1.17}} & {\fontsize{7.4}{9.6}\selectfont\mbox{166.9}} & {\fontsize{7.4}{9.6}\selectfont\mbox{$\times$1.13}} & {\fontsize{7.4}{9.6}\selectfont\mbox{167.3}} & {\fontsize{7.4}{9.6}\selectfont\mbox{$\times$1.15}} & {\fontsize{7.4}{9.6}\selectfont\mbox{$\times$1.18}} \\
    \addlinespace[2pt]
    \rowcolor{OursRowFill}
    \textbf{\methodname{} (ours)} & {\fontsize{7.4}{9.6}\selectfont\mbox{\underline{403.9}}} & {\fontsize{7.4}{9.6}\selectfont\mbox{\underline{$\times$2.56}}} & {\fontsize{7.4}{9.6}\selectfont\mbox{\underline{476.2}}} & {\fontsize{7.4}{9.6}\selectfont\mbox{\underline{$\times$3.05}}} & {\fontsize{7.4}{9.6}\selectfont\mbox{\underline{497.7}}} & {\fontsize{7.4}{9.6}\selectfont\mbox{\underline{$\times$3.13}}} & {\fontsize{7.4}{9.6}\selectfont\mbox{\underline{395.4}}} & {\fontsize{7.4}{9.6}\selectfont\mbox{\underline{$\times$2.48}}} & {\fontsize{7.4}{9.6}\selectfont\mbox{\underline{401.1}}} & {\fontsize{7.4}{9.6}\selectfont\mbox{\underline{$\times$2.73}}} & {\fontsize{7.4}{9.6}\selectfont\mbox{\underline{304.8}}} & {\fontsize{7.4}{9.6}\selectfont\mbox{\underline{$\times$2.06}}} & {\fontsize{7.4}{9.6}\selectfont\mbox{\underline{374.0}}} & {\fontsize{7.4}{9.6}\selectfont\mbox{\underline{$\times$2.57}}} & {\fontsize{7.4}{9.6}\selectfont\mbox{\underline{$\times$2.63}}} \\
    \bottomrule
  \end{tabular}
\end{table}

\begin{table}[!t]
  \caption{Unfiltered sampling decoding throughput (tok/s) and speedup ($\times$) over standard AR decoding, with all methods using native per-loop KV caches. Avg. is the geometric mean speedup. Best and second best within each model are bold and underlined.}
  \label{tab:sampling_throughput_unfiltered}
  \centering
  \small
  \definecolor{OursRowFill}{HTML}{EAF2F6}
  \setlength{\tabcolsep}{1pt}
  \renewcommand{\arraystretch}{1.1}
  \begin{tabular}{@{}>{\columncolor{white}[0pt][\tabcolsep]}m{1.1in}*{14}{>{\centering\arraybackslash}m{\dimexpr(\textwidth-1.1in-28pt-30\tabcolsep)/14\relax}}>{\columncolor{white}[\tabcolsep][0pt]\centering\arraybackslash}m{28pt}@{}}
    \toprule
    \multirow{2}{*}[-2.8pt]{Method} & \multicolumn{2}{c}{\fontsize{8}{9.6}\selectfont GSM8K} & \multicolumn{2}{c}{\fontsize{8}{9.6}\selectfont MATH-500} & \multicolumn{2}{c}{\fontsize{8}{9.6}\selectfont HumanEval+} & \multicolumn{2}{c}{\fontsize{8}{9.6}\selectfont MBPP+} & \multicolumn{2}{c}{\fontsize{8}{9.6}\selectfont AIME24/25} & \multicolumn{2}{c}{\fontsize{8}{9.6}\selectfont GPQA-D} & \multicolumn{2}{c}{\fontsize{8}{9.6}\selectfont Olympiad} & \multirow{2}{*}{\fontsize{8}{9.6}\selectfont Avg.} \\
    \cmidrule(lr){2-3}\cmidrule(lr){4-5}\cmidrule(lr){6-7}\cmidrule(lr){8-9}\cmidrule(lr){10-11}\cmidrule(lr){12-13}\cmidrule(lr){14-15}
    & {\fontsize{7.4}{9.6}\selectfont tok/s} & {\fontsize{7.4}{9.6}\selectfont $\times$} & {\fontsize{7.4}{9.6}\selectfont tok/s} & {\fontsize{7.4}{9.6}\selectfont $\times$} & {\fontsize{7.4}{9.6}\selectfont tok/s} & {\fontsize{7.4}{9.6}\selectfont $\times$} & {\fontsize{7.4}{9.6}\selectfont tok/s} & {\fontsize{7.4}{9.6}\selectfont $\times$} & {\fontsize{7.4}{9.6}\selectfont tok/s} & {\fontsize{7.4}{9.6}\selectfont $\times$} & {\fontsize{7.4}{9.6}\selectfont tok/s} & {\fontsize{7.4}{9.6}\selectfont $\times$} & {\fontsize{7.4}{9.6}\selectfont tok/s} & {\fontsize{7.4}{9.6}\selectfont $\times$} & \\
    \midrule
    \multicolumn{16}{@{}l}{\textbf{Ouro-1.4B-Thinking ($R=4$)}} \\
    \addlinespace[2pt]
    Standard AR & {\fontsize{7.4}{9.6}\selectfont\mbox{122.3}} & {\fontsize{7.4}{9.6}\selectfont\mbox{$\times$1.00}} & {\fontsize{7.4}{9.6}\selectfont\mbox{117.4}} & {\fontsize{7.4}{9.6}\selectfont\mbox{$\times$1.00}} & {\fontsize{7.4}{9.6}\selectfont\mbox{122.2}} & {\fontsize{7.4}{9.6}\selectfont\mbox{$\times$1.00}} & {\fontsize{7.4}{9.6}\selectfont\mbox{121.0}} & {\fontsize{7.4}{9.6}\selectfont\mbox{$\times$1.00}} & {\fontsize{7.4}{9.6}\selectfont\mbox{95.9}} & {\fontsize{7.4}{9.6}\selectfont\mbox{$\times$1.00}} & {\fontsize{7.4}{9.6}\selectfont\mbox{94.1}} & {\fontsize{7.4}{9.6}\selectfont\mbox{$\times$1.00}} & {\fontsize{7.4}{9.6}\selectfont\mbox{103.7}} & {\fontsize{7.4}{9.6}\selectfont\mbox{$\times$1.00}} & {\fontsize{7.4}{9.6}\selectfont\mbox{$\times$1.00}} \\
    \addlinespace[2pt]
    DFlash-2 & {\fontsize{7.4}{9.6}\selectfont\mbox{\underline{428.4}}} & {\fontsize{7.4}{9.6}\selectfont\mbox{\underline{$\times$3.50}}} & {\fontsize{7.4}{9.6}\selectfont\mbox{\underline{509.9}}} & {\fontsize{7.4}{9.6}\selectfont\mbox{\underline{$\times$4.34}}} & {\fontsize{7.4}{9.6}\selectfont\mbox{\underline{503.9}}} & {\fontsize{7.4}{9.6}\selectfont\mbox{\underline{$\times$4.12}}} & {\fontsize{7.4}{9.6}\selectfont\mbox{\underline{516.8}}} & {\fontsize{7.4}{9.6}\selectfont\mbox{\underline{$\times$4.27}}} & {\fontsize{7.4}{9.6}\selectfont\mbox{\textbf{474.7}}} & {\fontsize{7.4}{9.6}\selectfont\mbox{\textbf{$\times$4.95}}} & {\fontsize{7.4}{9.6}\selectfont\mbox{\textbf{541.5}}} & {\fontsize{7.4}{9.6}\selectfont\mbox{\textbf{$\times$5.75}}} & {\fontsize{7.4}{9.6}\selectfont\mbox{\textbf{492.8}}} & {\fontsize{7.4}{9.6}\selectfont\mbox{\textbf{$\times$4.75}}} & {\fontsize{7.4}{9.6}\selectfont\mbox{\underline{$\times$4.48}}} \\
    \addlinespace[2pt]
    LoopSpec & {\fontsize{7.4}{9.6}\selectfont\mbox{303.2}} & {\fontsize{7.4}{9.6}\selectfont\mbox{$\times$2.48}} & {\fontsize{7.4}{9.6}\selectfont\mbox{275.3}} & {\fontsize{7.4}{9.6}\selectfont\mbox{$\times$2.34}} & {\fontsize{7.4}{9.6}\selectfont\mbox{350.4}} & {\fontsize{7.4}{9.6}\selectfont\mbox{$\times$2.87}} & {\fontsize{7.4}{9.6}\selectfont\mbox{328.8}} & {\fontsize{7.4}{9.6}\selectfont\mbox{$\times$2.72}} & {\fontsize{7.4}{9.6}\selectfont\mbox{161.1}} & {\fontsize{7.4}{9.6}\selectfont\mbox{$\times$1.68}} & {\fontsize{7.4}{9.6}\selectfont\mbox{175.7}} & {\fontsize{7.4}{9.6}\selectfont\mbox{$\times$1.87}} & {\fontsize{7.4}{9.6}\selectfont\mbox{187.7}} & {\fontsize{7.4}{9.6}\selectfont\mbox{$\times$1.81}} & {\fontsize{7.4}{9.6}\selectfont\mbox{$\times$2.21}} \\
    \addlinespace[2pt]
    Floodgates & {\fontsize{7.4}{9.6}\selectfont\mbox{401.5}} & {\fontsize{7.4}{9.6}\selectfont\mbox{$\times$3.28}} & {\fontsize{7.4}{9.6}\selectfont\mbox{366.7}} & {\fontsize{7.4}{9.6}\selectfont\mbox{$\times$3.12}} & {\fontsize{7.4}{9.6}\selectfont\mbox{334.4}} & {\fontsize{7.4}{9.6}\selectfont\mbox{$\times$2.74}} & {\fontsize{7.4}{9.6}\selectfont\mbox{370.9}} & {\fontsize{7.4}{9.6}\selectfont\mbox{$\times$3.07}} & {\fontsize{7.4}{9.6}\selectfont\mbox{306.0}} & {\fontsize{7.4}{9.6}\selectfont\mbox{$\times$3.19}} & {\fontsize{7.4}{9.6}\selectfont\mbox{307.2}} & {\fontsize{7.4}{9.6}\selectfont\mbox{$\times$3.26}} & {\fontsize{7.4}{9.6}\selectfont\mbox{319.4}} & {\fontsize{7.4}{9.6}\selectfont\mbox{$\times$3.08}} & {\fontsize{7.4}{9.6}\selectfont\mbox{$\times$3.10}} \\
    \addlinespace[2pt]
    LoopAhead & {\fontsize{7.4}{9.6}\selectfont\mbox{350.3}} & {\fontsize{7.4}{9.6}\selectfont\mbox{$\times$2.86}} & {\fontsize{7.4}{9.6}\selectfont\mbox{318.3}} & {\fontsize{7.4}{9.6}\selectfont\mbox{$\times$2.71}} & {\fontsize{7.4}{9.6}\selectfont\mbox{371.2}} & {\fontsize{7.4}{9.6}\selectfont\mbox{$\times$3.04}} & {\fontsize{7.4}{9.6}\selectfont\mbox{361.9}} & {\fontsize{7.4}{9.6}\selectfont\mbox{$\times$2.99}} & {\fontsize{7.4}{9.6}\selectfont\mbox{188.0}} & {\fontsize{7.4}{9.6}\selectfont\mbox{$\times$1.96}} & {\fontsize{7.4}{9.6}\selectfont\mbox{172.5}} & {\fontsize{7.4}{9.6}\selectfont\mbox{$\times$1.83}} & {\fontsize{7.4}{9.6}\selectfont\mbox{225.0}} & {\fontsize{7.4}{9.6}\selectfont\mbox{$\times$2.17}} & {\fontsize{7.4}{9.6}\selectfont\mbox{$\times$2.46}} \\
    \addlinespace[2pt]
    \rowcolor{OursRowFill}
    \textbf{\methodname{} (ours)} & {\fontsize{7.4}{9.6}\selectfont\mbox{\textbf{452.8}}} & {\fontsize{7.4}{9.6}\selectfont\mbox{\textbf{$\times$3.70}}} & {\fontsize{7.4}{9.6}\selectfont\mbox{\textbf{515.9}}} & {\fontsize{7.4}{9.6}\selectfont\mbox{\textbf{$\times$4.39}}} & {\fontsize{7.4}{9.6}\selectfont\mbox{\textbf{729.4}}} & {\fontsize{7.4}{9.6}\selectfont\mbox{\textbf{$\times$5.97}}} & {\fontsize{7.4}{9.6}\selectfont\mbox{\textbf{751.4}}} & {\fontsize{7.4}{9.6}\selectfont\mbox{\textbf{$\times$6.21}}} & {\fontsize{7.4}{9.6}\selectfont\mbox{\underline{446.8}}} & {\fontsize{7.4}{9.6}\selectfont\mbox{\underline{$\times$4.66}}} & {\fontsize{7.4}{9.6}\selectfont\mbox{\underline{491.6}}} & {\fontsize{7.4}{9.6}\selectfont\mbox{\underline{$\times$5.22}}} & {\fontsize{7.4}{9.6}\selectfont\mbox{\underline{459.9}}} & {\fontsize{7.4}{9.6}\selectfont\mbox{\underline{$\times$4.44}}} & {\fontsize{7.4}{9.6}\selectfont\mbox{\textbf{$\times$4.87}}} \\
    \midrule
    \multicolumn{16}{@{}l}{\textbf{Ouro-2.6B-Thinking ($R=4$)}} \\
    \addlinespace[2pt]
    Standard AR & {\fontsize{7.4}{9.6}\selectfont\mbox{63.0}} & {\fontsize{7.4}{9.6}\selectfont\mbox{$\times$1.00}} & {\fontsize{7.4}{9.6}\selectfont\mbox{59.8}} & {\fontsize{7.4}{9.6}\selectfont\mbox{$\times$1.00}} & {\fontsize{7.4}{9.6}\selectfont\mbox{63.2}} & {\fontsize{7.4}{9.6}\selectfont\mbox{$\times$1.00}} & {\fontsize{7.4}{9.6}\selectfont\mbox{60.8}} & {\fontsize{7.4}{9.6}\selectfont\mbox{$\times$1.00}} & {\fontsize{7.4}{9.6}\selectfont\mbox{50.5}} & {\fontsize{7.4}{9.6}\selectfont\mbox{$\times$1.00}} & {\fontsize{7.4}{9.6}\selectfont\mbox{51.2}} & {\fontsize{7.4}{9.6}\selectfont\mbox{$\times$1.00}} & {\fontsize{7.4}{9.6}\selectfont\mbox{52.8}} & {\fontsize{7.4}{9.6}\selectfont\mbox{$\times$1.00}} & {\fontsize{7.4}{9.6}\selectfont\mbox{$\times$1.00}} \\
    \addlinespace[2pt]
    DFlash-2 & {\fontsize{7.4}{9.6}\selectfont\mbox{\underline{250.5}}} & {\fontsize{7.4}{9.6}\selectfont\mbox{\underline{$\times$3.98}}} & {\fontsize{7.4}{9.6}\selectfont\mbox{\underline{294.0}}} & {\fontsize{7.4}{9.6}\selectfont\mbox{\underline{$\times$4.92}}} & {\fontsize{7.4}{9.6}\selectfont\mbox{\underline{264.8}}} & {\fontsize{7.4}{9.6}\selectfont\mbox{\underline{$\times$4.19}}} & {\fontsize{7.4}{9.6}\selectfont\mbox{\underline{316.4}}} & {\fontsize{7.4}{9.6}\selectfont\mbox{\underline{$\times$5.20}}} & {\fontsize{7.4}{9.6}\selectfont\mbox{\textbf{278.1}}} & {\fontsize{7.4}{9.6}\selectfont\mbox{\textbf{$\times$5.51}}} & {\fontsize{7.4}{9.6}\selectfont\mbox{\underline{299.0}}} & {\fontsize{7.4}{9.6}\selectfont\mbox{\underline{$\times$5.84}}} & {\fontsize{7.4}{9.6}\selectfont\mbox{\underline{288.1}}} & {\fontsize{7.4}{9.6}\selectfont\mbox{\underline{$\times$5.46}}} & {\fontsize{7.4}{9.6}\selectfont\mbox{\underline{$\times$4.97}}} \\
    \addlinespace[2pt]
    LoopSpec & {\fontsize{7.4}{9.6}\selectfont\mbox{187.7}} & {\fontsize{7.4}{9.6}\selectfont\mbox{$\times$2.98}} & {\fontsize{7.4}{9.6}\selectfont\mbox{161.8}} & {\fontsize{7.4}{9.6}\selectfont\mbox{$\times$2.71}} & {\fontsize{7.4}{9.6}\selectfont\mbox{193.1}} & {\fontsize{7.4}{9.6}\selectfont\mbox{$\times$3.05}} & {\fontsize{7.4}{9.6}\selectfont\mbox{190.7}} & {\fontsize{7.4}{9.6}\selectfont\mbox{$\times$3.14}} & {\fontsize{7.4}{9.6}\selectfont\mbox{90.8}} & {\fontsize{7.4}{9.6}\selectfont\mbox{$\times$1.80}} & {\fontsize{7.4}{9.6}\selectfont\mbox{95.8}} & {\fontsize{7.4}{9.6}\selectfont\mbox{$\times$1.87}} & {\fontsize{7.4}{9.6}\selectfont\mbox{100.9}} & {\fontsize{7.4}{9.6}\selectfont\mbox{$\times$1.91}} & {\fontsize{7.4}{9.6}\selectfont\mbox{$\times$2.43}} \\
    \addlinespace[2pt]
    Floodgates & {\fontsize{7.4}{9.6}\selectfont\mbox{221.1}} & {\fontsize{7.4}{9.6}\selectfont\mbox{$\times$3.51}} & {\fontsize{7.4}{9.6}\selectfont\mbox{201.8}} & {\fontsize{7.4}{9.6}\selectfont\mbox{$\times$3.37}} & {\fontsize{7.4}{9.6}\selectfont\mbox{205.0}} & {\fontsize{7.4}{9.6}\selectfont\mbox{$\times$3.24}} & {\fontsize{7.4}{9.6}\selectfont\mbox{203.3}} & {\fontsize{7.4}{9.6}\selectfont\mbox{$\times$3.34}} & {\fontsize{7.4}{9.6}\selectfont\mbox{166.9}} & {\fontsize{7.4}{9.6}\selectfont\mbox{$\times$3.30}} & {\fontsize{7.4}{9.6}\selectfont\mbox{164.4}} & {\fontsize{7.4}{9.6}\selectfont\mbox{$\times$3.21}} & {\fontsize{7.4}{9.6}\selectfont\mbox{178.8}} & {\fontsize{7.4}{9.6}\selectfont\mbox{$\times$3.39}} & {\fontsize{7.4}{9.6}\selectfont\mbox{$\times$3.34}} \\
    \addlinespace[2pt]
    LoopAhead & {\fontsize{7.4}{9.6}\selectfont\mbox{249.5}} & {\fontsize{7.4}{9.6}\selectfont\mbox{$\times$3.96}} & {\fontsize{7.4}{9.6}\selectfont\mbox{212.9}} & {\fontsize{7.4}{9.6}\selectfont\mbox{$\times$3.56}} & {\fontsize{7.4}{9.6}\selectfont\mbox{232.7}} & {\fontsize{7.4}{9.6}\selectfont\mbox{$\times$3.68}} & {\fontsize{7.4}{9.6}\selectfont\mbox{219.1}} & {\fontsize{7.4}{9.6}\selectfont\mbox{$\times$3.60}} & {\fontsize{7.4}{9.6}\selectfont\mbox{123.8}} & {\fontsize{7.4}{9.6}\selectfont\mbox{$\times$2.45}} & {\fontsize{7.4}{9.6}\selectfont\mbox{119.9}} & {\fontsize{7.4}{9.6}\selectfont\mbox{$\times$2.34}} & {\fontsize{7.4}{9.6}\selectfont\mbox{135.4}} & {\fontsize{7.4}{9.6}\selectfont\mbox{$\times$2.56}} & {\fontsize{7.4}{9.6}\selectfont\mbox{$\times$3.10}} \\
    \addlinespace[2pt]
    \rowcolor{OursRowFill}
    \textbf{\methodname{} (ours)} & {\fontsize{7.4}{9.6}\selectfont\mbox{\textbf{367.3}}} & {\fontsize{7.4}{9.6}\selectfont\mbox{\textbf{$\times$5.83}}} & {\fontsize{7.4}{9.6}\selectfont\mbox{\textbf{393.1}}} & {\fontsize{7.4}{9.6}\selectfont\mbox{\textbf{$\times$6.57}}} & {\fontsize{7.4}{9.6}\selectfont\mbox{\textbf{544.2}}} & {\fontsize{7.4}{9.6}\selectfont\mbox{\textbf{$\times$8.61}}} & {\fontsize{7.4}{9.6}\selectfont\mbox{\textbf{548.6}}} & {\fontsize{7.4}{9.6}\selectfont\mbox{\textbf{$\times$9.02}}} & {\fontsize{7.4}{9.6}\selectfont\mbox{\underline{261.2}}} & {\fontsize{7.4}{9.6}\selectfont\mbox{\underline{$\times$5.17}}} & {\fontsize{7.4}{9.6}\selectfont\mbox{\textbf{372.8}}} & {\fontsize{7.4}{9.6}\selectfont\mbox{\textbf{$\times$7.28}}} & {\fontsize{7.4}{9.6}\selectfont\mbox{\textbf{326.3}}} & {\fontsize{7.4}{9.6}\selectfont\mbox{\textbf{$\times$6.18}}} & {\fontsize{7.4}{9.6}\selectfont\mbox{\textbf{$\times$6.83}}} \\
    \midrule
    \multicolumn{16}{@{}l}{\textbf{Dory1.0-4B ($R=4$)}} \\
    \addlinespace[2pt]
    Standard AR & {\fontsize{7.4}{9.6}\selectfont\mbox{85.7}} & {\fontsize{7.4}{9.6}\selectfont\mbox{$\times$1.00}} & {\fontsize{7.4}{9.6}\selectfont\mbox{85.5}} & {\fontsize{7.4}{9.6}\selectfont\mbox{$\times$1.00}} & {\fontsize{7.4}{9.6}\selectfont\mbox{86.7}} & {\fontsize{7.4}{9.6}\selectfont\mbox{$\times$1.00}} & {\fontsize{7.4}{9.6}\selectfont\mbox{87.0}} & {\fontsize{7.4}{9.6}\selectfont\mbox{$\times$1.00}} & {\fontsize{7.4}{9.6}\selectfont\mbox{83.7}} & {\fontsize{7.4}{9.6}\selectfont\mbox{$\times$1.00}} & {\fontsize{7.4}{9.6}\selectfont\mbox{83.9}} & {\fontsize{7.4}{9.6}\selectfont\mbox{$\times$1.00}} & {\fontsize{7.4}{9.6}\selectfont\mbox{83.8}} & {\fontsize{7.4}{9.6}\selectfont\mbox{$\times$1.00}} & {\fontsize{7.4}{9.6}\selectfont\mbox{$\times$1.00}} \\
    \addlinespace[2pt]
    DFlash-2 & {\fontsize{7.4}{9.6}\selectfont\mbox{\underline{288.2}}} & {\fontsize{7.4}{9.6}\selectfont\mbox{\underline{$\times$3.36}}} & {\fontsize{7.4}{9.6}\selectfont\mbox{\underline{298.8}}} & {\fontsize{7.4}{9.6}\selectfont\mbox{\underline{$\times$3.49}}} & {\fontsize{7.4}{9.6}\selectfont\mbox{\underline{295.1}}} & {\fontsize{7.4}{9.6}\selectfont\mbox{\underline{$\times$3.40}}} & {\fontsize{7.4}{9.6}\selectfont\mbox{\underline{262.4}}} & {\fontsize{7.4}{9.6}\selectfont\mbox{\underline{$\times$3.02}}} & {\fontsize{7.4}{9.6}\selectfont\mbox{\underline{264.4}}} & {\fontsize{7.4}{9.6}\selectfont\mbox{\underline{$\times$3.16}}} & {\fontsize{7.4}{9.6}\selectfont\mbox{\underline{218.0}}} & {\fontsize{7.4}{9.6}\selectfont\mbox{\underline{$\times$2.60}}} & {\fontsize{7.4}{9.6}\selectfont\mbox{\underline{249.6}}} & {\fontsize{7.4}{9.6}\selectfont\mbox{\underline{$\times$2.98}}} & {\fontsize{7.4}{9.6}\selectfont\mbox{\underline{$\times$3.13}}} \\
    \addlinespace[2pt]
    LoopSpec & {\fontsize{7.4}{9.6}\selectfont\mbox{174.8}} & {\fontsize{7.4}{9.6}\selectfont\mbox{$\times$2.04}} & {\fontsize{7.4}{9.6}\selectfont\mbox{172.6}} & {\fontsize{7.4}{9.6}\selectfont\mbox{$\times$2.02}} & {\fontsize{7.4}{9.6}\selectfont\mbox{180.4}} & {\fontsize{7.4}{9.6}\selectfont\mbox{$\times$2.08}} & {\fontsize{7.4}{9.6}\selectfont\mbox{178.3}} & {\fontsize{7.4}{9.6}\selectfont\mbox{$\times$2.05}} & {\fontsize{7.4}{9.6}\selectfont\mbox{156.5}} & {\fontsize{7.4}{9.6}\selectfont\mbox{$\times$1.87}} & {\fontsize{7.4}{9.6}\selectfont\mbox{157.3}} & {\fontsize{7.4}{9.6}\selectfont\mbox{$\times$1.87}} & {\fontsize{7.4}{9.6}\selectfont\mbox{157.6}} & {\fontsize{7.4}{9.6}\selectfont\mbox{$\times$1.88}} & {\fontsize{7.4}{9.6}\selectfont\mbox{$\times$1.97}} \\
    \addlinespace[2pt]
    \rowcolor{OursRowFill}
    \textbf{\methodname{} (ours)} & {\fontsize{7.4}{9.6}\selectfont\mbox{\textbf{357.3}}} & {\fontsize{7.4}{9.6}\selectfont\mbox{\textbf{$\times$4.17}}} & {\fontsize{7.4}{9.6}\selectfont\mbox{\textbf{358.5}}} & {\fontsize{7.4}{9.6}\selectfont\mbox{\textbf{$\times$4.19}}} & {\fontsize{7.4}{9.6}\selectfont\mbox{\textbf{380.0}}} & {\fontsize{7.4}{9.6}\selectfont\mbox{\textbf{$\times$4.38}}} & {\fontsize{7.4}{9.6}\selectfont\mbox{\textbf{338.2}}} & {\fontsize{7.4}{9.6}\selectfont\mbox{\textbf{$\times$3.89}}} & {\fontsize{7.4}{9.6}\selectfont\mbox{\textbf{293.5}}} & {\fontsize{7.4}{9.6}\selectfont\mbox{\textbf{$\times$3.51}}} & {\fontsize{7.4}{9.6}\selectfont\mbox{\textbf{254.2}}} & {\fontsize{7.4}{9.6}\selectfont\mbox{\textbf{$\times$3.03}}} & {\fontsize{7.4}{9.6}\selectfont\mbox{\textbf{277.5}}} & {\fontsize{7.4}{9.6}\selectfont\mbox{\textbf{$\times$3.31}}} & {\fontsize{7.4}{9.6}\selectfont\mbox{\textbf{$\times$3.75}}} \\
    \midrule
    \multicolumn{16}{@{}l}{\textbf{Nanbeige4.2-3B ($R=2$)}} \\
    \addlinespace[2pt]
    Standard AR & {\fontsize{7.4}{9.6}\selectfont\mbox{151.5}} & {\fontsize{7.4}{9.6}\selectfont\mbox{$\times$1.00}} & {\fontsize{7.4}{9.6}\selectfont\mbox{149.8}} & {\fontsize{7.4}{9.6}\selectfont\mbox{$\times$1.00}} & {\fontsize{7.4}{9.6}\selectfont\mbox{153.1}} & {\fontsize{7.4}{9.6}\selectfont\mbox{$\times$1.00}} & {\fontsize{7.4}{9.6}\selectfont\mbox{153.3}} & {\fontsize{7.4}{9.6}\selectfont\mbox{$\times$1.00}} & {\fontsize{7.4}{9.6}\selectfont\mbox{140.9}} & {\fontsize{7.4}{9.6}\selectfont\mbox{$\times$1.00}} & {\fontsize{7.4}{9.6}\selectfont\mbox{142.5}} & {\fontsize{7.4}{9.6}\selectfont\mbox{$\times$1.00}} & {\fontsize{7.4}{9.6}\selectfont\mbox{140.3}} & {\fontsize{7.4}{9.6}\selectfont\mbox{$\times$1.00}} & {\fontsize{7.4}{9.6}\selectfont\mbox{$\times$1.00}} \\
    \addlinespace[2pt]
    DFlash-2 & {\fontsize{7.4}{9.6}\selectfont\mbox{\textbf{423.4}}} & {\fontsize{7.4}{9.6}\selectfont\mbox{\textbf{$\times$2.80}}} & {\fontsize{7.4}{9.6}\selectfont\mbox{\textbf{501.1}}} & {\fontsize{7.4}{9.6}\selectfont\mbox{\textbf{$\times$3.34}}} & {\fontsize{7.4}{9.6}\selectfont\mbox{\textbf{471.5}}} & {\fontsize{7.4}{9.6}\selectfont\mbox{\textbf{$\times$3.08}}} & {\fontsize{7.4}{9.6}\selectfont\mbox{\textbf{390.0}}} & {\fontsize{7.4}{9.6}\selectfont\mbox{\textbf{$\times$2.54}}} & {\fontsize{7.4}{9.6}\selectfont\mbox{\textbf{437.3}}} & {\fontsize{7.4}{9.6}\selectfont\mbox{\textbf{$\times$3.10}}} & {\fontsize{7.4}{9.6}\selectfont\mbox{\textbf{332.6}}} & {\fontsize{7.4}{9.6}\selectfont\mbox{\textbf{$\times$2.33}}} & {\fontsize{7.4}{9.6}\selectfont\mbox{\textbf{402.0}}} & {\fontsize{7.4}{9.6}\selectfont\mbox{\textbf{$\times$2.87}}} & {\fontsize{7.4}{9.6}\selectfont\mbox{\textbf{$\times$2.85}}} \\
    \addlinespace[2pt]
    LoopSpec & {\fontsize{7.4}{9.6}\selectfont\mbox{135.5}} & {\fontsize{7.4}{9.6}\selectfont\mbox{$\times$0.89}} & {\fontsize{7.4}{9.6}\selectfont\mbox{132.5}} & {\fontsize{7.4}{9.6}\selectfont\mbox{$\times$0.88}} & {\fontsize{7.4}{9.6}\selectfont\mbox{137.4}} & {\fontsize{7.4}{9.6}\selectfont\mbox{$\times$0.90}} & {\fontsize{7.4}{9.6}\selectfont\mbox{137.5}} & {\fontsize{7.4}{9.6}\selectfont\mbox{$\times$0.90}} & {\fontsize{7.4}{9.6}\selectfont\mbox{122.3}} & {\fontsize{7.4}{9.6}\selectfont\mbox{$\times$0.87}} & {\fontsize{7.4}{9.6}\selectfont\mbox{124.3}} & {\fontsize{7.4}{9.6}\selectfont\mbox{$\times$0.87}} & {\fontsize{7.4}{9.6}\selectfont\mbox{121.6}} & {\fontsize{7.4}{9.6}\selectfont\mbox{$\times$0.87}} & {\fontsize{7.4}{9.6}\selectfont\mbox{$\times$0.88}} \\
    \addlinespace[2pt]
    \rowcolor{OursRowFill}
    \textbf{\methodname{} (ours)} & {\fontsize{7.4}{9.6}\selectfont\mbox{\underline{336.7}}} & {\fontsize{7.4}{9.6}\selectfont\mbox{\underline{$\times$2.22}}} & {\fontsize{7.4}{9.6}\selectfont\mbox{\underline{397.3}}} & {\fontsize{7.4}{9.6}\selectfont\mbox{\underline{$\times$2.65}}} & {\fontsize{7.4}{9.6}\selectfont\mbox{\underline{370.0}}} & {\fontsize{7.4}{9.6}\selectfont\mbox{\underline{$\times$2.42}}} & {\fontsize{7.4}{9.6}\selectfont\mbox{\underline{327.8}}} & {\fontsize{7.4}{9.6}\selectfont\mbox{\underline{$\times$2.14}}} & {\fontsize{7.4}{9.6}\selectfont\mbox{\underline{343.8}}} & {\fontsize{7.4}{9.6}\selectfont\mbox{\underline{$\times$2.44}}} & {\fontsize{7.4}{9.6}\selectfont\mbox{\underline{258.3}}} & {\fontsize{7.4}{9.6}\selectfont\mbox{\underline{$\times$1.81}}} & {\fontsize{7.4}{9.6}\selectfont\mbox{\underline{313.1}}} & {\fontsize{7.4}{9.6}\selectfont\mbox{\underline{$\times$2.23}}} & {\fontsize{7.4}{9.6}\selectfont\mbox{\underline{$\times$2.26}}} \\
    \bottomrule
  \end{tabular}
\end{table}

\subsection{Nanbeige4.2-3B}
\label{app:other_model_family}

We further evaluate another model-wise looped LM, Nanbeige4.2-3B~\citep{lab2026nanbeige4}.
Since it uses only two loops ($R=2$), we use early drafting at $r_1=1$ without deeper branching.
\Cref{tab:greedy_throughput_unfiltered} shows that \methodname{} achieves a geometric mean speedup of $2.63\times$ over standard AR, exceeding LoopSpec's $1.18\times$ but remaining below DFlash-2's $3.14\times$.
Under sampling, \methodname{} maintains a $2.26\times$ speedup while LoopSpec falls below standard AR at $0.88\times$, although DFlash-2 remains faster at $2.85\times$ (\cref{tab:sampling_throughput_unfiltered}).
The smaller gains from depth-axis speculation reflect (i) less depth available for overlap with $R=2$ and (ii) less informative first-loop readouts.

\paragraph{Early-loop readout agreement.}
We compare early-loop and last-loop argmax predictions at the same response positions by replaying native-model greedy responses to 64 questions from the Core benchmarks.
First-loop agreement with the last loop is 49.8\% for Nanbeige4.2-3B, compared with 91.0\% for Ouro-1.4B, 93.0\% for Ouro-2.6B, and 94.0\% for Dory1.0-4B.
For the Ouro models and Dory1.0-4B, agreement further increases to 96.3\%, 97.4\%, and 97.8\%, respectively, at loop $r=2$.
These results highlight the importance of informative early-loop readouts and sufficient depth for overlap when exploiting depth-axis speculation.

\subsection{Unfiltered Decoding Performance}
\label{app:unfiltered_decoding}

\Cref{tab:greedy_throughput_unfiltered,tab:sampling_throughput_unfiltered} report decoding throughput for the Ouro models, Dory1.0-4B, and Nanbeige4.2-3B using all completed responses, including repetitive outputs.
As in the main comparison, all methods use per-loop KV caches.
The unfiltered results preserve the main trends in \cref{tab:greedy_throughput,tab:sampling_throughput}.
\methodname{} has the highest geometric mean speedup on the Ouro models and Dory1.0-4B, reaching $11.01\times$ under greedy decoding on Ouro-2.6B.
Repetitive continuations can be easier to draft, allowing more tokens to be accepted and increasing measured speedup.

\subsection{Generation Quality with KV Cache Sharing}
\label{app:quality_breakdown}

\Cref{tab:adaptation_quality_breakdown} expands \cref{tab:adaptation_quality} by comparing benchmark-level accuracy under native per-loop KV caches, training-free last-loop KV cache sharing, and sharing after adaptation.
Training-free sharing causes a near-total collapse in accuracy on Nanbeige4.2-3B and reduces quality on the Ouro models, particularly on the 32K Hard suite.
With lightweight adaptation, sharing largely preserves quality on both the 8K Core and 32K Hard suites.
In contrast, Dory1.0-4B maintains generation quality without additional adaptation.

\begin{table}[!t]
  \caption{Benchmark-wise generation accuracy (\%) with KV cache sharing, applied without adaptation or after adaptation. For sampling, @\,$k$ denotes mean accuracy over $k$ responses per question. Best within each model is bold.}
  \label{tab:adaptation_quality_breakdown}
  \centering
  \small
  \definecolor{OursRowFill}{HTML}{EAF2F6}
  \setlength{\tabcolsep}{1.5pt}
  \begin{tabular}{@{}m{1.45in}*{7}{>{\centering\arraybackslash}m{\dimexpr(\textwidth-1.45in-14\tabcolsep)/7\relax}}@{}}
    \toprule
    \multirow{2}{*}[-2.3pt]{Variant} & \multicolumn{4}{c}{8K (Greedy)} & \multicolumn{3}{c}{32K (Sampling)} \\
    \cmidrule(lr){2-5}\cmidrule(lr){6-8}
    & {\fontsize{8}{9.6}\selectfont GSM8K} & {\fontsize{8}{9.6}\selectfont MATH-500} & {\fontsize{8}{9.6}\selectfont HumanEval+} & {\fontsize{8}{9.6}\selectfont MBPP+} & {\fontsize{8}{9.6}\selectfont GPQA-D@4} & {\fontsize{8}{9.6}\selectfont AIME24/25@4} & {\fontsize{8}{9.6}\selectfont Olympiad@2} \\
    \midrule
    \multicolumn{8}{@{}l}{\textbf{Ouro-1.4B-Thinking ($R=4$)}} \\
    \addlinespace[2pt]
    Native & 90.90 & 79.40 & \textbf{72.56} & \textbf{61.27} & 42.93 & \textbf{49.17} & \textbf{60.76} \\
    Training-free KV sharing & 89.08 & 76.00 & 68.90 & 61.01 & 39.90 & 39.17 & 57.42 \\
    \rowcolor{OursRowFill}
    KV sharing after adaptation & \textbf{91.89} & \textbf{80.80} & \textbf{72.56} & 59.42 & \textbf{44.07} & 45.42 & 58.75 \\
    \midrule
    \multicolumn{8}{@{}l}{\textbf{Ouro-2.6B-Thinking ($R=4$)}} \\
    \addlinespace[2pt]
    Native & 93.86 & 80.60 & 71.95 & 61.27 & \textbf{52.27} & 60.00 & 63.20 \\
    Training-free KV sharing & 93.63 & 77.40 & 74.39 & 59.95 & 48.48 & 45.00 & 60.61 \\
    \rowcolor{OursRowFill}
    KV sharing after adaptation & \textbf{93.93} & \textbf{82.20} & \textbf{76.83} & \textbf{63.13} & 47.47 & \textbf{60.42} & \textbf{63.28} \\
    \midrule
    \multicolumn{8}{@{}l}{\textbf{Dory1.0-4B ($R=4$)}} \\
    \addlinespace[2pt]
    Native & 93.93 & 81.00 & 77.44 & \textbf{62.86} & 71.34 & \textbf{88.75} & 68.92 \\
    \rowcolor{OursRowFill}
    Training-free KV sharing & \textbf{94.24} & \textbf{82.20} & \textbf{80.49} & 61.27 & \textbf{72.22} & 88.33 & \textbf{70.62} \\
    \midrule
    \multicolumn{8}{@{}l}{\textbf{Nanbeige4.2-3B ($R=2$)}} \\
    \addlinespace[2pt]
    Native & 94.84 & 83.80 & 79.27 & \textbf{67.37} & \textbf{85.73} & 87.50 & 70.40 \\
    Training-free KV sharing & 0.15 & 0.00 & 0.00 & 0.00 & 0.00 & 0.00 & 0.00 \\
    \rowcolor{OursRowFill}
    KV sharing after adaptation & \textbf{94.92} & \textbf{84.80} & \textbf{82.32} & 67.11 & 84.85 & \textbf{89.17} & \textbf{71.14} \\
    \bottomrule
  \end{tabular}
\end{table}

\subsection{Effect of KV Cache Sharing Design on Generation Quality}
\label{app:kv_sharing_ablations}

\Cref{tab:kv_sharing_ablations} compares variants of our KV cache sharing adaptation.
First-loop sharing substantially reduces both Core and Hard accuracy.
This is expected, as the shared KV entries are computed before later loops refine the token representations.
We skip the Ouro-2.6B-Thinking Hard evaluation for first-loop sharing because degenerate outputs made it excessively slow.
With last-loop KV cache sharing, removing the first-loop first-layer exception leaves Core accuracy close to the native per-loop baseline but yields lower Hard accuracy than retaining it.
These results support our design of last-loop KV cache sharing with the first-loop first-layer exception in model-wise looped LMs.

\begin{table}[!t]
  \caption{KV cache sharing ablations across three models.
  We report mean accuracy (\%) on the Core and Hard suites, with the best score in each column in bold.
  \textemdash{} marks a skipped evaluation.}
  \label{tab:kv_sharing_ablations}
  \centering
  \small
  \definecolor{OursRowFill}{HTML}{EAF2F6}
  \setlength{\tabcolsep}{4pt}
  \begin{tabular}{@{}m{0.34\textwidth}*{6}{>{\centering\arraybackslash}m{\dimexpr(\textwidth-0.34\textwidth-12\tabcolsep)/6\relax}}@{}}
    \toprule
     \multirow{2}{*}[-2.4pt]{Variant} & \multicolumn{2}{c}{\textbf{Ouro-1.4B-Thinking}}
     & \multicolumn{2}{c}{\textbf{Ouro-2.6B-Thinking}}
     & \multicolumn{2}{c}{\textbf{Nanbeige4.2-3B}} \\
    \cmidrule(lr){2-3}\cmidrule(lr){4-5}\cmidrule(lr){6-7}
    & Core & Hard & Core & Hard & Core & Hard \\
    \midrule
    Native per-loop KV cache & 76.03 & \textbf{50.95} & 76.92 & \textbf{58.49} & 81.32 & 81.21 \\
    First-loop sharing & 59.89 & 35.90 & 65.43 & \textemdash{} & 75.49 & 67.93 \\
    Last-loop sharing without exception & 74.90 & 48.47 & 78.81 & 54.81 & 81.49 & 80.78 \\
    \rowcolor{OursRowFill}
    Last-loop sharing (ours) & \textbf{76.17} & 49.41 & \textbf{79.02} & 57.06 & \textbf{82.29} & \textbf{81.72} \\
    \bottomrule
  \end{tabular}
\end{table}

\subsection{Effect of KV Cache Sharing on Decoding Speedup}
\label{app:dec_speedup_kv_sharing}

\Cref{tab:dec_speedup_kv_sharing} breaks down the speedups in \cref{tab:2dsd_kv_sharing} by benchmark suite.
KV cache sharing yields similar or lower throughput for DFlash-2, as each loop still reads the shared cache separately.
In contrast, \methodname{} and LoopSpec amortize KV reads across loops and generally benefit more on the 32K Hard suite than on the 8K Core suite.
On Ouro-2.6B, sharing improves \methodname{}'s mean throughput on the Hard suite by 17.7\% under greedy decoding and 24.3\% under sampling.
On Ouro-1.4B, KV cache sharing also reverses the ranking observed in \cref{sec:eval_decoding_perf} on the Hard suite.
\methodname{} achieves mean speedups of $6.36\times$ under greedy decoding and $4.40\times$ under sampling, outperforming DFlash-2 both with and without sharing.

\begin{table}[!tbp]
  \caption{Decoding speedup with and without last-loop KV cache sharing on the Core and Hard suites. Values are relative to standard AR with native per-loop KV caches. Highly repetitive responses are excluded.}
  \label{tab:dec_speedup_kv_sharing}
  \centering
  \small
  \definecolor{OursRowFill}{HTML}{EAF2F6}
  \setlength{\tabcolsep}{9.5pt}
  \setlength{\extrarowheight}{1pt}
  \begin{tabular}{ll*{8}{c}}
    \toprule
    \multirow{3}{*}[-4pt]{Model} & \multirow{3}{*}[-4pt]{Method} & \multicolumn{4}{c}{Greedy} & \multicolumn{4}{c}{Sampling} \\
    \cmidrule(lr){3-6}\cmidrule(lr){7-10}
    & & \multicolumn{2}{c}{Core} & \multicolumn{2}{c}{Hard} & \multicolumn{2}{c}{Core} & \multicolumn{2}{c}{Hard} \\
    \cmidrule(lr){3-4}\cmidrule(lr){5-6}\cmidrule(lr){7-8}\cmidrule(lr){9-10}
    & & w/o & w/ & w/o & w/ & w/o & w/ & w/o & w/ \\
    \midrule
    & DFlash-2 & $5.03\times$ & $4.50\times$ & $6.12\times$ & $5.73\times$ & $3.91\times$ & $3.72\times$ & $4.30\times$ & $4.25\times$ \\
    & LoopSpec & $2.93\times$ & $3.19\times$ & $2.13\times$ & $3.09\times$ & $2.62\times$ & $2.80\times$ & $1.85\times$ & $2.68\times$ \\
    \rowcolor{OursRowFill}
    \cellcolor{white}\multirow{-3}{*}{\shortstack[l]{Ouro-1.4B\\-Thinking}} & \rule{0pt}{9.25pt}\textbf{\methodname{} (ours)} & $6.43\times$ & $6.37\times$ & $5.90\times$ & $6.36\times$ & $4.65\times$ & $4.51\times$ & $3.85\times$ & $4.40\times$ \\
    \addlinespace[4pt]
    & DFlash-2 & $5.11\times$ & $4.72\times$ & $6.70\times$ & $6.13\times$ & $4.29\times$ & $4.29\times$ & $4.82\times$ & $4.73\times$ \\
    & LoopSpec & $3.23\times$ & $3.51\times$ & $2.11\times$ & $3.49\times$ & $3.07\times$ & $3.25\times$ & $2.05\times$ & $3.14\times$ \\
    \rowcolor{OursRowFill}
    \cellcolor{white}\multirow{-3}{*}{\shortstack[l]{Ouro-2.6B\\-Thinking}} & \rule{0pt}{9.25pt}\textbf{\methodname{} (ours)} & $8.87\times$ & $8.76\times$ & $7.88\times$ & $9.28\times$ & $6.97\times$ & $6.83\times$ & $5.17\times$ & $6.42\times$ \\
    \addlinespace[4pt]
    & DFlash-2 & $3.83\times$ & $3.72\times$ & $3.29\times$ & $3.19\times$ & $3.31\times$ & $3.22\times$ & $2.89\times$ & $2.81\times$ \\
    & LoopSpec & $2.21\times$ & $2.25\times$ & $2.02\times$ & $2.18\times$ & $2.05\times$ & $2.09\times$ & $1.87\times$ & $2.00\times$ \\
    \rowcolor{OursRowFill}
    \cellcolor{white}\multirow{-3}{*}{Dory1.0-4B} & \rule{0pt}{9.25pt}\textbf{\methodname{} (ours)} & $5.22\times$ & $5.40\times$ & $3.97\times$ & $4.29\times$ & $4.15\times$ & $4.36\times$ & $3.26\times$ & $3.42\times$ \\
    \bottomrule
  \end{tabular}
\end{table}

\subsection{Two-Dimensional SD Diagnostics}
\label{app:sd_drafter_diagnostics}

\Cref{tab:2dsd_ablations_extended} compares variants of \methodname{} on the Ouro models and Dory1.0-4B across different drafting and branching depths.
Early-only rows use early drafting at $r_1$, while the other rows additionally use deeper branching at $r_2$, with promotion or forking.
A call is a single execution of the target model that advances unfinished candidate tokens by one loop.
We report throughput, average committed tokens per call (tokens/call), and average elapsed decoding time per call (ms/call).

\begin{table}[!tbp]
  \caption{\methodname{} ablations with last-loop KV cache sharing.
  Deeper branching adds promotion or forking at $r_2$ to early drafting at $r_1$.
  We report speedup over standard AR alongside committed tokens and decode time per target call. Best throughput is in bold.}
  \label{tab:2dsd_ablations_extended}
  \centering
  \small
  \setlength{\tabcolsep}{2pt}
  \begin{tabular*}{\textwidth}{@{\extracolsep{\fill}}lccccccccc@{}}
    \toprule
    \multirow{2}{*}[-2.4pt]{Variant} & & \multicolumn{4}{c}{Greedy} & \multicolumn{4}{c}{Sampling} \\
    \cmidrule(lr){3-6}\cmidrule(lr){7-10}
    & $r_1$, $(r_1,r_2)$ & tokens/s & Speedup & tokens/call & ms/call & tokens/s & Speedup & tokens/call & ms/call \\
    \midrule
    \multicolumn{10}{@{}l}{\textbf{Ouro-1.4B-Thinking}} \\
    \addlinespace[2pt]
    \multirow{3}{*}{Early} & $1$ & \mbox{601.7} & \mbox{$\times$4.90} & 2.45 & 4.08 & \mbox{489.2} & \mbox{$\times$4.13} & 2.16 & 4.41 \\
     & $2$ & \mbox{\textbf{818.8}} & \mbox{\textbf{$\times$6.67}} & 2.52 & 3.07 & \mbox{\textbf{634.5}} & \mbox{\textbf{$\times$5.35}} & 2.16 & 3.40 \\
     & $3$ & \mbox{701.5} & \mbox{$\times$5.72} & 1.98 & 2.83 & \mbox{568.5} & \mbox{$\times$4.80} & 1.71 & 3.01 \\
    \addlinespace[3pt]
    \multirow{3}{*}{Early + deeper branching} & $(1,2)$ & \mbox{745.4} & \mbox{$\times$6.07} & 3.40 & 4.56 & \mbox{584.4} & \mbox{$\times$4.93} & 3.12 & 5.33 \\
     & $(2,3)$ & \mbox{793.9} & \mbox{$\times$6.47} & 2.63 & 3.31 & \mbox{611.0} & \mbox{$\times$5.15} & 2.33 & 3.81 \\
     & $(1,3)$ & \mbox{649.0} & \mbox{$\times$5.29} & 2.81 & 4.33 & \mbox{523.7} & \mbox{$\times$4.42} & 2.55 & 4.87 \\
    \midrule
    \multicolumn{10}{@{}l}{\textbf{Ouro-2.6B-Thinking}} \\
    \addlinespace[2pt]
    \multirow{3}{*}{Early} & $1$ & \mbox{480.6} & \mbox{$\times$7.74} & 3.09 & 6.42 & \mbox{358.3} & \mbox{$\times$5.98} & 2.45 & 6.85 \\
     & $2$ & \mbox{515.2} & \mbox{$\times$8.30} & 2.68 & 5.20 & \mbox{\textbf{425.1}} & \mbox{\textbf{$\times$7.10}} & 2.35 & 5.52 \\
     & $3$ & \mbox{430.0} & \mbox{$\times$6.93} & 2.08 & 4.84 & \mbox{376.4} & \mbox{$\times$6.28} & 1.92 & 5.09 \\
    \addlinespace[3pt]
    \multirow{3}{*}{Early + deeper branching} & $(1,2)$ & \mbox{\textbf{582.8}} & \mbox{\textbf{$\times$9.39}} & 4.11 & 7.05 & \mbox{419.1} & \mbox{$\times$7.00} & 3.33 & 7.94 \\
     & $(2,3)$ & \mbox{541.5} & \mbox{$\times$8.72} & 2.95 & 5.44 & \mbox{423.5} & \mbox{$\times$7.07} & 2.55 & 6.01 \\
     & $(1,3)$ & \mbox{525.7} & \mbox{$\times$8.47} & 3.55 & 6.74 & \mbox{389.1} & \mbox{$\times$6.50} & 2.85 & 7.33 \\
    \midrule
    \multicolumn{10}{@{}l}{\textbf{Dory1.0-4B}} \\
    \addlinespace[2pt]
    \multirow{3}{*}{Early} & $1$ & \mbox{410.9} & \mbox{$\times$4.71} & 2.77 & 6.75 & \mbox{344.9} & \mbox{$\times$4.02} & 2.56 & 7.43 \\
     & $2$ & \mbox{441.3} & \mbox{$\times$5.06} & 2.13 & 4.82 & \mbox{368.3} & \mbox{$\times$4.30} & 1.94 & 5.28 \\
     & $3$ & \mbox{337.5} & \mbox{$\times$3.87} & 1.52 & 4.51 & \mbox{286.3} & \mbox{$\times$3.34} & 1.37 & 4.79 \\
    \addlinespace[3pt]
    \multirow{3}{*}{Early + deeper branching} & $(1,2)$ & \mbox{\textbf{488.3}} & \mbox{\textbf{$\times$5.59}} & 3.45 & 7.07 & \mbox{\textbf{369.9}} & \mbox{\textbf{$\times$4.31}} & 3.03 & 8.19 \\
     & $(2,3)$ & \mbox{388.0} & \mbox{$\times$4.45} & 2.16 & 5.56 & \mbox{306.5} & \mbox{$\times$3.58} & 1.98 & 6.45 \\
     & $(1,3)$ & \mbox{455.4} & \mbox{$\times$5.22} & 3.15 & 6.92 & \mbox{359.8} & \mbox{$\times$4.20} & 2.82 & 7.83 \\
    \bottomrule
  \end{tabular*}
\end{table}

Among early-only settings, $r_1=2$ achieves the highest throughput on all three models, suggesting a balance between readout quality and the depth available for overlap.
Under greedy decoding, early-only drafting at $r_1=2$ remains fastest for Ouro-1.4B-Thinking, whereas deeper branching at $(r_1,r_2)=(1,2)$ is fastest for Ouro-2.6B-Thinking and Dory1.0-4B.
Deeper branching processes more in-flight candidates and can improve throughput when the benefit of committing more tokens per call outweighs the extra decoding cost.
For example, on Ouro-2.6B-Thinking under greedy decoding, adding branching at $r_2=2$ to early drafting at $r_1=1$ raises tokens/call from 3.09 to 4.11 while increasing ms/call from 6.42 to 7.05, yielding a 21\% throughput gain.

\subsection{Variable-Loop Decoding on Inkling-2-Mini}
\label{app:inkling_variable_loop}

\Cref{tab:inkling_variable_loop_throughput} extends the variable-loop comparison in \cref{fig:inkling-variable-loop} with benchmark-level results for greedy decoding and sampling.
We measure standard AR and MTP using the official Inkling-2-Mini inference engine with H100 compatibility patches.
Using a single DFlash-2 drafter trained at $R=3$, \methodname{} achieves sampling speedups of $3.13\times$, $3.82\times$, and $3.64\times$ at $R=3,4,5$, respectively, over standard AR at the same $R$.
At $R=3$, \methodname{} also outperforms official MTP on all seven benchmarks in both decoding modes.

\begin{table}[!tbp]
  \caption{Decoding throughput (tok/s) on Inkling-2-Mini under greedy decoding and sampling at $R=3,4,5$. Avg.\ speedup reports the geometric mean across seven benchmarks, using standard AR at the same $R$ as the baseline. Highly repetitive responses are excluded.}
  \label{tab:inkling_variable_loop_throughput}
  \centering
  \small
  \definecolor{OursRowFill}{HTML}{EAF2F6}
  \setlength{\tabcolsep}{5.5pt}
  \begin{tabular}{cl*{8}{c}}
    \toprule
    $R$ & Method & GSM8K & MATH-500 & HumanEval+ & MBPP+ & AIME24/25 & GPQA-D & Olympiad & Avg.\ speedup \\
    \midrule
    \multicolumn{10}{@{}l}{\textbf{Greedy}} \\
    \addlinespace[2pt]
    & Standard AR & 93.1 & 92.8 & 93.0 & 93.0 & 91.8 & 91.8 & 91.5 & $1.00\times$ \\
    & Official MTP & 225.1 & 243.7 & 298.5 & 284.5 & 257.9 & 240.2 & 250.4 & $2.77\times$ \\
    \rowcolor{OursRowFill}
    \cellcolor{white}\multirow{-3}{*}{$3$} & \methodname{} & 318.5 & 377.7 & 407.9 & 355.1 & 344.8 & 286.6 & 322.5 & $3.71\times$ \\
    \midrule[0.3pt]
    & Standard AR & 73.6 & 73.3 & 73.4 & 73.4 & 72.6 & 72.6 & 72.4 & $1.00\times$ \\
    \rowcolor{OursRowFill}
    \cellcolor{white}\multirow{-2}{*}{$4$} & \methodname{} & 288.6 & 356.3 & 364.2 & 327.5 & 329.8 & 273.8 & 311.0 & $4.38\times$ \\
    \midrule[0.3pt]
    & Standard AR & 60.7 & 60.5 & 60.5 & 60.6 & 60.0 & 59.9 & 59.7 & $1.00\times$ \\
    \rowcolor{OursRowFill}
    \cellcolor{white}\multirow{-2}{*}{$5$} & \methodname{} & 234.0 & 283.0 & 263.4 & 267.1 & 271.9 & 213.0 & 246.4 & $4.20\times$ \\
    \midrule
    \multicolumn{10}{@{}l}{\textbf{Sampling}} \\
    \addlinespace[2pt]
    & Standard AR & 92.6 & 92.2 & 92.4 & 92.5 & 91.2 & 91.2 & 90.9 & $1.00\times$ \\
    & Official MTP & 220.5 & 236.6 & 278.6 & 273.4 & 236.6 & 224.6 & 234.3 & $2.64\times$ \\
    \rowcolor{OursRowFill}
    \cellcolor{white}\multirow{-3}{*}{$3$} & \methodname{} & 290.3 & 332.7 & 317.3 & 314.6 & 281.8 & 228.7 & 263.5 & $3.13\times$ \\
    \midrule[0.3pt]
    & Standard AR & 73.2 & 73.0 & 72.9 & 73.2 & 72.2 & 72.2 & 72.0 & $1.00\times$ \\
    \rowcolor{OursRowFill}
    \cellcolor{white}\multirow{-2}{*}{$4$} & \methodname{} & 266.3 & 322.4 & 287.8 & 287.6 & 292.5 & 227.0 & 267.8 & $3.82\times$ \\
    \midrule[0.3pt]
    & Standard AR & 60.4 & 60.2 & 60.2 & 60.4 & 59.6 & 59.6 & 59.4 & $1.00\times$ \\
    \rowcolor{OursRowFill}
    \cellcolor{white}\multirow{-2}{*}{$5$} & \methodname{} & 212.6 & 248.9 & 241.0 & 225.4 & 224.4 & 179.6 & 203.5 & $3.64\times$ \\
    \bottomrule
  \end{tabular}
\end{table}

\clearpage

\end{document}